\pdfoutput=1
\documentclass[10pt,twocolumn,letterpaper]{article}
\usepackage[pagenumbers]{cvpr}
\usepackage{multirow}
\usepackage{array}
\usepackage{colortbl}
\usepackage{placeins}
\usepackage{enumitem}
\usepackage{microtype}
\usepackage{subcaption}
\makeatletter
\@ifpackageloaded{lineno}{\@ifpackagelater{lineno}{2026/02/11}{%
  \RemoveFromHook{build/column/before}[lineno]%
  \AtBeginDocument{%
    \def\@LN@makecol{%
      \@LN@orig@makecol
      \setbox\@outputbox\vbox{%
        \boxmaxdepth\@maxdepth
        \protected@write\@auxout{}{\string\def\string\@LN@column{\if@firstcolumn1\else2\fi}}%
        \box\@outputbox}}}%
}{}}{}
\makeatother
\newcommand{\method}{PathoVERA\xspace}
\newcommand{\methodbi}{\textbf{\textit{PathoVERA}}\xspace}
\newcommand{\figpanel}[2]{\hyperref[#1]{Fig.~\ref*{#1}#2}}
\newcommand{\noscore}{\textemdash}
\definecolor{familygray}{gray}{0.92}
\definecolor{oursrow}{RGB}{236,230,247}
\definecolor{oursheader}{RGB}{222,212,240}
\newcolumntype{L}[1]{>{\raggedright\arraybackslash}p{#1}}
\newcolumntype{C}[1]{>{\centering\arraybackslash}p{#1}}
\providecommand{\res}[1]{\ifcsname res@#1\endcsname\csname res@#1\endcsname\else\textcolor{red}{\textbf{??#1}}\fi}
\providecommand{\resp}[1]{\ifcsname res@#1\endcsname\csname res@#1\endcsname\else\noscore\fi}
\expandafter\def\csname res@abl/g0/refpath/acc50S\endcsname{8.2}%
\expandafter\def\csname res@abl/g1-vlr/refpath/acc50\endcsname{51.6}%
\expandafter\def\csname res@abl/g2-dec16/refpath/acc50\endcsname{45.4}%
\expandafter\def\csname res@added/rl_final/internvl4b/bcss/acc50nwt\endcsname{9.1}
\expandafter\def\csname res@added/rl_final/internvl4b/bcss/nwt\endcsname{9.2}
\expandafter\def\csname res@added/rl_final/internvl4b/bcss/point\endcsname{35.3}
\expandafter\def\csname res@added/rl_final/internvl4b/option_all/mean\endcsname{41.5}
\expandafter\def\csname res@added/rl_final/internvl4b/option_all/worst\endcsname{39.8}
\expandafter\def\csname res@added/rl_final/internvl4b/pathcls/balacc\endcsname{39.7}
\expandafter\def\csname res@added/rl_final/internvl4b/pathcls/macrof1\endcsname{41.6}
\expandafter\def\csname res@added/rl_final/internvl4b/pathmmu/balacc\endcsname{42.1}
\expandafter\def\csname res@added/rl_final/internvl4b/pathmmu/macrof1\endcsname{45.0}
\expandafter\def\csname res@added/rl_final/internvl4b/refpath/acc50\endcsname{68.5}
\expandafter\def\csname res@added/rl_final/internvl4b/refpath/acc50L\endcsname{77.1}
\expandafter\def\csname res@added/rl_final/internvl4b/refpath/acc50M\endcsname{64.9}
\expandafter\def\csname res@added/rl_final/internvl4b/refpath/acc50S\endcsname{47.5}
\expandafter\def\csname res@added/rl_final/internvl4b/refpath/balacc50\endcsname{63.2}
\expandafter\def\csname res@added/rl_final/internvl4b/refpath/miou\endcsname{60.4}
\expandafter\def\csname res@added/sft_start/internvl4b/pathmmu/balacc\endcsname{35.3}
\expandafter\def\csname res@added/sft_start/internvl4b/pathmmu/macrof1\endcsname{36.7}
\expandafter\def\csname res@added/zero_shot/internvl4b/option_all/mean\endcsname{35.2}
\expandafter\def\csname res@added/zero_shot/internvl4b/option_all/worst\endcsname{34.4}
\expandafter\def\csname res@added/zero_shot/internvl4b/pathcls/balacc\endcsname{31.1}
\expandafter\def\csname res@added/zero_shot/internvl4b/pathcls/macrof1\endcsname{34.2}
\expandafter\def\csname res@added/zero_shot/internvl4b/pathmmu/balacc\endcsname{34.4}
\expandafter\def\csname res@added/zero_shot/internvl4b/pathmmu/macrof1\endcsname{38.1}
\expandafter\def\csname res@added/zs/adaptllm/bcss/acc50nwt\endcsname{0.1}
\expandafter\def\csname res@added/zs/adaptllm/bcss/nwt\endcsname{0.0}
\expandafter\def\csname res@added/zs/adaptllm/bcss/point\endcsname{0.7}
\expandafter\def\csname res@added/zs/adaptllm/option_all/mean\endcsname{15.7}
\expandafter\def\csname res@added/zs/adaptllm/option_all/worst\endcsname{12.9}
\expandafter\def\csname res@added/zs/adaptllm/pathcls/balacc\endcsname{10.6}
\expandafter\def\csname res@added/zs/adaptllm/pathcls/macrof1\endcsname{9.9}
\expandafter\def\csname res@added/zs/adaptllm/pathmmu/balacc\endcsname{13.9}
\expandafter\def\csname res@added/zs/adaptllm/pathmmu/macrof1\endcsname{13.4}
\expandafter\def\csname res@added/zs/adaptllm/refpath/acc50\endcsname{0.1}
\expandafter\def\csname res@added/zs/adaptllm/refpath/acc50L\endcsname{0.2}
\expandafter\def\csname res@added/zs/adaptllm/refpath/acc50M\endcsname{0.0}
\expandafter\def\csname res@added/zs/adaptllm/refpath/acc50S\endcsname{0.0}
\expandafter\def\csname res@added/zs/adaptllm/refpath/balacc50\endcsname{0.1}
\expandafter\def\csname res@added/zs/adaptllm/refpath/miou\endcsname{0.3}
\expandafter\def\csname res@added/zs/medix/bcss/acc50nwt\endcsname{9.3}
\expandafter\def\csname res@added/zs/medix/bcss/nwt\endcsname{77.0}
\expandafter\def\csname res@added/zs/medix/bcss/point\endcsname{30.1}
\expandafter\def\csname res@added/zs/medix/option_all/mean\endcsname{26.8}
\expandafter\def\csname res@added/zs/medix/option_all/worst\endcsname{21.3}
\expandafter\def\csname res@added/zs/medix/pathcls/balacc\endcsname{18.3}
\expandafter\def\csname res@added/zs/medix/pathcls/macrof1\endcsname{16.1}
\expandafter\def\csname res@added/zs/medix/pathmmu/balacc\endcsname{21.3}
\expandafter\def\csname res@added/zs/medix/pathmmu/macrof1\endcsname{20.6}
\expandafter\def\csname res@added/zs/medix/refpath/acc50\endcsname{19.5}
\expandafter\def\csname res@added/zs/medix/refpath/acc50L\endcsname{38.4}
\expandafter\def\csname res@added/zs/medix/refpath/acc50M\endcsname{8.8}
\expandafter\def\csname res@added/zs/medix/refpath/acc50S\endcsname{0.0}
\expandafter\def\csname res@added/zs/medix/refpath/balacc50\endcsname{15.7}
\expandafter\def\csname res@added/zs/medix/refpath/miou\endcsname{20.7}
\expandafter\def\csname res@best/sq-sft/pathmmu/balacc\endcsname{37.5}%
\expandafter\def\csname res@bt/ours/g1-d4/acc50nwt\endcsname{13.3}%
\expandafter\def\csname res@bt/ours/g1-d4/nwt\endcsname{9.7}%
\expandafter\def\csname res@bt/ours/g1-d4/point\endcsname{29.6}%
\expandafter\def\csname res@bt/ours/qvl2b-gs/acc50nwt\endcsname{16.3}%
\expandafter\def\csname res@bt/ours/qvl2b-gs/nwt\endcsname{26.3}%
\expandafter\def\csname res@bt/ours/qvl2b-gs/point\endcsname{36.2}%
\expandafter\def\csname res@bt/ref/full-tile/acc50nwt\endcsname{0.0}%
\expandafter\def\csname res@bt/ref/full-tile/nwt\endcsname{100.0}%
\expandafter\def\csname res@bt/ref/full-tile/point\endcsname{21.1}%
\expandafter\def\csname res@bt/zs/gdino/acc50nwt\endcsname{0.1}%
\expandafter\def\csname res@bt/zs/gdino/nwt\endcsname{99.8}%
\expandafter\def\csname res@bt/zs/gdino/point\endcsname{21.1}%
\expandafter\def\csname res@bt/zs/patho-r1-3b/acc50nwt\endcsname{0.1}%
\expandafter\def\csname res@bt/zs/patho-r1-3b/nwt\endcsname{0.0}%
\expandafter\def\csname res@bt/zs/patho-r1-3b/point\endcsname{13.8}%
\expandafter\def\csname res@bt/zs/qwen2.5-vl-3b/acc50nwt\endcsname{5.7}%
\expandafter\def\csname res@bt/zs/qwen2.5-vl-3b/nwt\endcsname{87.1}%
\expandafter\def\csname res@bt/zs/qwen2.5-vl-3b/point\endcsname{26.4}%
\expandafter\def\csname res@bt/zs/qwen3-vl-2b/acc50nwt\endcsname{6.8}%
\expandafter\def\csname res@bt/zs/qwen3-vl-2b/nwt\endcsname{66.5}%
\expandafter\def\csname res@bt/zs/qwen3-vl-2b/point\endcsname{27.6}%
\expandafter\def\csname res@bt/zs/qwen3-vl-4b/acc50nwt\endcsname{10.0}%
\expandafter\def\csname res@bt/zs/qwen3-vl-4b/nwt\endcsname{71.9}%
\expandafter\def\csname res@bt/zs/qwen3-vl-4b/point\endcsname{26.1}%
\expandafter\def\csname res@bt/zs/qwen3-vl-8b/nwt\endcsname{64.8}%
\expandafter\def\csname res@d0/chance\endcsname{24.2}%
\expandafter\def\csname res@dabs/abl-vis/refpath/acc50\endcsname{5.7}%
\expandafter\def\csname res@dabs/abl-vlr/refpath/acc50\endcsname{6.0}%
\expandafter\def\csname res@dabs/abl-vr-vs-vis/refpath/acc50\endcsname{3.6}%
\expandafter\def\csname res@dabs/decb-size/pathmmu/balacc\endcsname{5.6}%
\expandafter\def\csname res@dabs/decb-size/pathmmu/pathcls/balacc\endcsname{10.1}%
\expandafter\def\csname res@data/medgemma\endcsname{33.6M}%
\expandafter\def\csname res@data/medgemma15\endcsname{35.2M}%
\expandafter\def\csname res@data/ours-qa\endcsname{0.60M}%
\expandafter\def\csname res@data/ours-vqa\endcsname{0.62M}%
\expandafter\def\csname res@data/patho-r1\endcsname{4.0M}%
\expandafter\def\csname res@decb/q17b/pathmmu/balacc\endcsname{37.5}%
\expandafter\def\csname res@decb/q8b-enc/pathmmu/balacc\endcsname{38.2}%
\expandafter\def\csname res@decg/g0-1.7b/refpath/acc50\endcsname{45.6}%
\expandafter\def\csname res@decg/g0-8b/refpath/acc50\endcsname{43.4}%
\expandafter\def\csname res@decg/vr-1.7b/refpath/acc50\endcsname{67.1}%
\expandafter\def\csname res@dtxt/abl-d4/refpath/acc50\endcsname{+3.6}%
\expandafter\def\csname res@dtxt/abl-dec16/refpath/acc50\endcsname{$-$0.2}%
\expandafter\def\csname res@dtxt/abl-vlr/refpath/acc50\endcsname{+6.0}%
\expandafter\def\csname res@dtxt/g1-d4-vs-qwen2.5-vl-3b/refpath/acc50\endcsname{+55.1}%
\expandafter\def\csname res@dtxt/r2-perc-vs-patho-r1-3b/pathmmu/pathcls/balacc\endcsname{+14.4}%
\expandafter\def\csname res@fig1/patho-r1-3b/correctkept\endcsname{46}%
\expandafter\def\csname res@fig1/patho-r1-3b/gain\endcsname{18.4}%
\expandafter\def\csname res@fig1/qwen3-vl-2b/gain\endcsname{16.7}%
\expandafter\def\csname res@fig1/r2-perc/correctkept\endcsname{34}%
\expandafter\def\csname res@fig1/r2-perc/gain\endcsname{24.5}%
\expandafter\def\csname res@ft/qvl2b-std/pathmmu/balacc\endcsname{33.8}%
\expandafter\def\csname res@ft/qvl2b-std/pathmmu/macrof1\endcsname{25.0}%
\expandafter\def\csname res@ft/qvl2b-std/pathmmu/pathcls/balacc\endcsname{30.8}%
\expandafter\def\csname res@ft/qvl2b-std/pathmmu/pathcls/macrof1\endcsname{22.9}%
\expandafter\def\csname res@lb/patho-r1-3b/kept\endcsname{28}%
\expandafter\def\csname res@lb/r2-perc/kept\endcsname{77}%
\expandafter\def\csname res@localzs/internvl3.5-4b-instruct/bcss/acc50nwt\endcsname{3.2}
\expandafter\def\csname res@localzs/internvl3.5-4b-instruct/bcss/nwt\endcsname{0.0}
\expandafter\def\csname res@localzs/internvl3.5-4b-instruct/bcss/point\endcsname{23.3}
\expandafter\def\csname res@localzs/internvl3.5-4b-instruct/refpath/acc50\endcsname{1.5}
\expandafter\def\csname res@localzs/internvl3.5-4b-instruct/refpath/acc50L\endcsname{3.4}
\expandafter\def\csname res@localzs/internvl3.5-4b-instruct/refpath/acc50M\endcsname{0.5}
\expandafter\def\csname res@localzs/internvl3.5-4b-instruct/refpath/acc50S\endcsname{0.0}
\expandafter\def\csname res@localzs/internvl3.5-4b-instruct/refpath/balacc50\endcsname{1.3}
\expandafter\def\csname res@localzs/internvl3.5-4b-instruct/refpath/miou\endcsname{4.7}
\expandafter\def\csname res@localzs/medgemma-4b-it/bcss/acc50nwt\endcsname{6.3}
\expandafter\def\csname res@localzs/medgemma-4b-it/bcss/nwt\endcsname{0.0}
\expandafter\def\csname res@localzs/medgemma-4b-it/bcss/point\endcsname{21.1}
\expandafter\def\csname res@localzs/medgemma-4b-it/option_all/mean\endcsname{24.0}
\expandafter\def\csname res@localzs/medgemma-4b-it/option_all/worst\endcsname{19.5}
\expandafter\def\csname res@localzs/medgemma-4b-it/pathcls/balacc\endcsname{20.8}
\expandafter\def\csname res@localzs/medgemma-4b-it/pathcls/macrof1\endcsname{19.6}
\expandafter\def\csname res@localzs/medgemma-4b-it/pathmmu/balacc\endcsname{21.2}
\expandafter\def\csname res@localzs/medgemma-4b-it/pathmmu/macrof1\endcsname{20.7}
\expandafter\def\csname res@localzs/medgemma-4b-it/refpath/acc50\endcsname{1.0}
\expandafter\def\csname res@localzs/medgemma-4b-it/refpath/acc50L\endcsname{2.5}
\expandafter\def\csname res@localzs/medgemma-4b-it/refpath/acc50M\endcsname{0.1}
\expandafter\def\csname res@localzs/medgemma-4b-it/refpath/acc50S\endcsname{0.0}
\expandafter\def\csname res@localzs/medgemma-4b-it/refpath/balacc50\endcsname{0.9}
\expandafter\def\csname res@localzs/medgemma-4b-it/refpath/miou\endcsname{4.9}
\expandafter\def\csname res@localzs/qwen2.5-vl-3b/option_all/mean\endcsname{24.1}
\expandafter\def\csname res@localzs/qwen2.5-vl-3b/option_all/worst\endcsname{22.2}
\expandafter\def\csname res@localzs/qwen2.5-vl-3b/pathcls/balacc\endcsname{19.7}
\expandafter\def\csname res@localzs/qwen2.5-vl-3b/pathcls/macrof1\endcsname{16.9}
\expandafter\def\csname res@localzs/qwen2.5-vl-3b/pathmmu/balacc\endcsname{23.9}
\expandafter\def\csname res@localzs/qwen2.5-vl-3b/pathmmu/macrof1\endcsname{21.5}
\expandafter\def\csname res@lp/chance\endcsname{24.0}%
\expandafter\def\csname res@lp/ours/r2-perc/blank/acc\endcsname{31.5}%
\expandafter\def\csname res@lp/ours/r2-perc/blank/clsbal\endcsname{9.8}%
\expandafter\def\csname res@lp/ours/r2-perc/kept\endcsname{52.2}%
\expandafter\def\csname res@lp/ours/r2-perc/real/acc\endcsname{45.4}%
\expandafter\def\csname res@lp/zs/patho-r1-3b/blank/acc\endcsname{46.1}%
\expandafter\def\csname res@lp/zs/patho-r1-3b/blank/clsbal\endcsname{9.5}%
\expandafter\def\csname res@lp/zs/patho-r1-3b/kept\endcsname{71.5}%
\expandafter\def\csname res@lp/zs/patho-r1-3b/real/acc\endcsname{57.3}%
\expandafter\def\csname res@oo/ft/qvl2b-std/mean\endcsname{30.3}%
\expandafter\def\csname res@oo/ft/qvl2b-std/worst\endcsname{26.4}%
\expandafter\def\csname res@oo/ours/r2-perc/mean\endcsname{35.1}%
\expandafter\def\csname res@oo/ours/r2-perc/worst\endcsname{30.4}%
\expandafter\def\csname res@oo/zs/medgemma-1.5-4b/mean\endcsname{27.2}%
\expandafter\def\csname res@oo/zs/medgemma-1.5-4b/worst\endcsname{23.1}%
\expandafter\def\csname res@oo/zs/patho-r1-3b/mean\endcsname{30.8}%
\expandafter\def\csname res@oo/zs/patho-r1-3b/worst\endcsname{21.9}%
\expandafter\def\csname res@oo/zs/qwen3-vl-2b/mean\endcsname{27.7}%
\expandafter\def\csname res@oo/zs/qwen3-vl-2b/worst\endcsname{22.6}%
\expandafter\def\csname res@ours/g1-d4/refpath/acc50\endcsname{70.3}%
\expandafter\def\csname res@ours/g1-d4/refpath/acc50L\endcsname{79.9}%
\expandafter\def\csname res@ours/g1-d4/refpath/acc50M\endcsname{65.5}%
\expandafter\def\csname res@ours/g1-d4/refpath/acc50S\endcsname{54.6}%
\expandafter\def\csname res@ours/g1-d4/refpath/balacc50\endcsname{66.7}%
\expandafter\def\csname res@ours/g1-d4/refpath/miou\endcsname{62.1}%
\expandafter\def\csname res@ours/g2-d4/refpath/acc50\endcsname{67.8}%
\expandafter\def\csname res@ours/g2-d4/refpath/acc50L\endcsname{79.0}%
\expandafter\def\csname res@ours/g2-d4/refpath/acc50M\endcsname{63.2}%
\expandafter\def\csname res@ours/g2-d4/refpath/acc50S\endcsname{40.4}%
\expandafter\def\csname res@ours/novis/pathmmu/balacc\endcsname{23.3}%
\expandafter\def\csname res@ours/qvl2b-gs/refpath/acc50\endcsname{55.1}%
\expandafter\def\csname res@ours/qvl2b-gs/refpath/acc50L\endcsname{67.4}%
\expandafter\def\csname res@ours/qvl2b-gs/refpath/acc50M\endcsname{50.7}%
\expandafter\def\csname res@ours/qvl2b-gs/refpath/acc50S\endcsname{17.5}%
\expandafter\def\csname res@ours/qvl2b-gs/refpath/balacc50\endcsname{45.2}%
\expandafter\def\csname res@ours/qvl2b-gs/refpath/miou\endcsname{47.7}%
\expandafter\def\csname res@ours/r2-perc/pathmmu/balacc\endcsname{37.9}%
\expandafter\def\csname res@ours/r2-perc/pathmmu/macrof1\endcsname{36.1}%
\expandafter\def\csname res@ours/r2-perc/pathmmu/pathcls/balacc\endcsname{35.6}%
\expandafter\def\csname res@ours/r2-perc/pathmmu/pathcls/macrof1\endcsname{34.3}%
\expandafter\def\csname res@ours/vmed/d0/blindshare\endcsname{69.4}%
\expandafter\def\csname res@rc/medgemma-4b/pathcls/gray\endcsname{0.00}%
\expandafter\def\csname res@rc/medgemma-4b/pathcls/textonly\endcsname{+8.00}%
\expandafter\def\csname res@rc/medgemma-4b/pathcls/wholeblur\endcsname{+4.39}%
\expandafter\def\csname res@rc/medgemma-4b/pathvg/gray\endcsname{0.00}%
\expandafter\def\csname res@rc/medgemma-4b/pathvg/gtblur\endcsname{+0.01}%
\expandafter\def\csname res@rc/medgemma-4b/pathvg/gtmean\endcsname{+0.05}%
\expandafter\def\csname res@rc/medgemma-4b/pathvg/textonly\endcsname{$-$0.19}%
\expandafter\def\csname res@rc/medgemma-4b/pathvg/wholeblur\endcsname{$-$0.06}%
\expandafter\def\csname res@rc/ours4b/pathcls/gray\endcsname{$-$6.98}%
\expandafter\def\csname res@rc/ours4b/pathcls/textonly\endcsname{$-$6.45}%
\expandafter\def\csname res@rc/ours4b/pathcls/wholeblur\endcsname{$-$6.60}%
\expandafter\def\csname res@rc/ours4b/pathvg/gray\endcsname{+0.28}%
\expandafter\def\csname res@rc/ours4b/pathvg/gtblur\endcsname{+0.62}%
\expandafter\def\csname res@rc/ours4b/pathvg/gtmean\endcsname{+0.67}%
\expandafter\def\csname res@rc/ours4b/pathvg/textonly\endcsname{$-$0.60}%
\expandafter\def\csname res@rc/ours4b/pathvg/wholeblur\endcsname{+0.16}%
\expandafter\def\csname res@rc/patho-r1-3b/pathcls/gray\endcsname{+7.54}%
\expandafter\def\csname res@rc/patho-r1-3b/pathcls/textonly\endcsname{+8.01}%
\expandafter\def\csname res@rc/patho-r1-3b/pathcls/wholeblur\endcsname{+3.43}%
\expandafter\def\csname res@rc/patho-r1-3b/pathvg/gray\endcsname{+0.03}%
\expandafter\def\csname res@rc/patho-r1-3b/pathvg/gtblur\endcsname{$-$0.01}%
\expandafter\def\csname res@rc/patho-r1-3b/pathvg/gtmean\endcsname{$-$0.01}%
\expandafter\def\csname res@rc/patho-r1-3b/pathvg/textonly\endcsname{$-$0.03}%
\expandafter\def\csname res@rc/patho-r1-3b/pathvg/wholeblur\endcsname{$-$0.01}%
\expandafter\def\csname res@rc/qwen3-vl-2b/pathcls/gray\endcsname{$-$2.37}%
\expandafter\def\csname res@rc/qwen3-vl-2b/pathcls/textonly\endcsname{+5.75}%
\expandafter\def\csname res@rc/qwen3-vl-2b/pathcls/wholeblur\endcsname{$-$2.61}%
\expandafter\def\csname res@rc/qwen3-vl-2b/pathvg/gray\endcsname{+0.20}%
\expandafter\def\csname res@rc/qwen3-vl-2b/pathvg/gtblur\endcsname{$-$0.03}%
\expandafter\def\csname res@rc/qwen3-vl-2b/pathvg/gtmean\endcsname{$-$0.06}%
\expandafter\def\csname res@rc/qwen3-vl-2b/pathvg/textonly\endcsname{+0.20}%
\expandafter\def\csname res@rc/qwen3-vl-2b/pathvg/wholeblur\endcsname{+0.15}%
\expandafter\def\csname res@rs/all/hit\endcsname{37.2}%
\expandafter\def\csname res@rs/all/iou\endcsname{86.3}%
\expandafter\def\csname res@share/total/pts\endcsname{21.5}%
\expandafter\def\csname res@share/vision+aug/pct\endcsname{87.9}%
\expandafter\def\csname res@share/vision/pct\endcsname{71.2}%
\expandafter\def\csname res@zs/gdino/refpath/acc50\endcsname{5.2}%
\expandafter\def\csname res@zs/gdino/refpath/acc50L\endcsname{11.4}%
\expandafter\def\csname res@zs/gdino/refpath/acc50M\endcsname{1.6}%
\expandafter\def\csname res@zs/gdino/refpath/acc50S\endcsname{0.0}%
\expandafter\def\csname res@zs/gdino/refpath/balacc50\endcsname{4.3}%
\expandafter\def\csname res@zs/gdino/refpath/miou\endcsname{8.8}%
\expandafter\def\csname res@zs/medgemma-1.5-4b/pathmmu/balacc\endcsname{23.1}%
\expandafter\def\csname res@zs/medgemma-1.5-4b/pathmmu/macrof1\endcsname{21.3}%
\expandafter\def\csname res@zs/medgemma-1.5-4b/pathmmu/pathcls/balacc\endcsname{19.7}%
\expandafter\def\csname res@zs/medgemma-1.5-4b/pathmmu/pathcls/macrof1\endcsname{17.7}%
\expandafter\def\csname res@zs/patho-r1-3b/d0/acc\endcsname{62.1}%
\expandafter\def\csname res@zs/patho-r1-3b/d0/blindacc\endcsname{46.7}%
\expandafter\def\csname res@zs/patho-r1-3b/d0/blindshare\endcsname{75.2}%
\expandafter\def\csname res@zs/patho-r1-3b/pathmmu/balacc\endcsname{28.0}%
\expandafter\def\csname res@zs/patho-r1-3b/pathmmu/macrof1\endcsname{24.5}%
\expandafter\def\csname res@zs/patho-r1-3b/pathmmu/pathcls/balacc\endcsname{21.2}%
\expandafter\def\csname res@zs/patho-r1-3b/pathmmu/pathcls/macrof1\endcsname{16.9}%
\expandafter\def\csname res@zs/patho-r1-3b/refpath/acc50\endcsname{0.1}%
\expandafter\def\csname res@zs/patho-r1-3b/refpath/acc50L\endcsname{0.1}%
\expandafter\def\csname res@zs/patho-r1-3b/refpath/acc50M\endcsname{0.1}%
\expandafter\def\csname res@zs/patho-r1-3b/refpath/acc50S\endcsname{0.0}%
\expandafter\def\csname res@zs/patho-r1-3b/refpath/balacc50\endcsname{0.0}%
\expandafter\def\csname res@zs/patho-r1-3b/refpath/miou\endcsname{0.4}%
\expandafter\def\csname res@zs/qwen2.5-vl-3b/pathmmu/balacc\endcsname{24.0}%
\expandafter\def\csname res@zs/qwen2.5-vl-3b/pathmmu/macrof1\endcsname{21.5}%
\expandafter\def\csname res@zs/qwen2.5-vl-3b/pathmmu/pathcls/balacc\endcsname{19.4}%
\expandafter\def\csname res@zs/qwen2.5-vl-3b/pathmmu/pathcls/macrof1\endcsname{16.2}%
\expandafter\def\csname res@zs/qwen2.5-vl-3b/refpath/acc50\endcsname{15.2}%
\expandafter\def\csname res@zs/qwen2.5-vl-3b/refpath/acc50L\endcsname{29.3}%
\expandafter\def\csname res@zs/qwen2.5-vl-3b/refpath/acc50M\endcsname{7.2}%
\expandafter\def\csname res@zs/qwen2.5-vl-3b/refpath/acc50S\endcsname{1.1}%
\expandafter\def\csname res@zs/qwen2.5-vl-3b/refpath/balacc50\endcsname{12.5}%
\expandafter\def\csname res@zs/qwen2.5-vl-3b/refpath/miou\endcsname{18.5}%
\expandafter\def\csname res@zs/qwen3-vl-2b/pathmmu/balacc\endcsname{29.5}%
\expandafter\def\csname res@zs/qwen3-vl-2b/pathmmu/macrof1\endcsname{21.4}%
\expandafter\def\csname res@zs/qwen3-vl-2b/pathmmu/pathcls/balacc\endcsname{26.6}%
\expandafter\def\csname res@zs/qwen3-vl-2b/pathmmu/pathcls/macrof1\endcsname{18.3}%
\expandafter\def\csname res@zs/qwen3-vl-2b/refpath/acc50\endcsname{5.5}%
\expandafter\def\csname res@zs/qwen3-vl-2b/refpath/acc50L\endcsname{13.8}%
\expandafter\def\csname res@zs/qwen3-vl-2b/refpath/acc50M\endcsname{0.5}%
\expandafter\def\csname res@zs/qwen3-vl-2b/refpath/acc50S\endcsname{0.0}%
\expandafter\def\csname res@zs/qwen3-vl-2b/refpath/balacc50\endcsname{4.8}%
\expandafter\def\csname res@zs/qwen3-vl-2b/refpath/miou\endcsname{10.1}%
\expandafter\def\csname res@zs/qwen3-vl-4b/refpath/acc50\endcsname{7.9}%
\expandafter\def\csname res@zs/qwen3-vl-4b/refpath/acc50L\endcsname{20.0}%
\expandafter\def\csname res@zs/qwen3-vl-4b/refpath/acc50M\endcsname{0.6}%
\expandafter\def\csname res@zs/qwen3-vl-4b/refpath/acc50S\endcsname{0.0}%
\expandafter\def\csname res@zs/qwen3-vl-4b/refpath/balacc50\endcsname{6.9}%
\expandafter\def\csname res@zs/qwen3-vl-4b/refpath/miou\endcsname{14.0}%

\usepackage{algorithm}
\usepackage{algorithmic}

\definecolor{cvprblue}{rgb}{0.21,0.49,0.74}
\usepackage[pagebackref,breaklinks,colorlinks,allcolors=cvprblue]{hyperref}
\def\confName{CVPR}
\def\confYear{2027}

\usepackage{color}
\usepackage{multicol}

\makeatletter\renewcommand*\l@section{\@dottedtocline{1}{0em}{1.6em}}\renewcommand*\l@subsection{\@dottedtocline{2}{1.6em}{2.4em}}\makeatother
\makeatletter\def\numberline#1\hskip#2.{\hb@xt@\@tempdima{#1.\hfil}}\makeatother

\title{\method: Learning and Using Visual Evidence\\
for Generalizable Pathology Reasoning}
\author{
Sameer Ambekar\textsuperscript{1,2,3,4} \quad
Gexin Huang\textsuperscript{5,6} \quad
Myeongkyun Kang\textsuperscript{5} \quad
Beidi Zhao\textsuperscript{5,6} \quad
Zu-hua Gao\textsuperscript{5} \\
Daniel M. Lang\textsuperscript{1,2} \quad
Julia A. Schnabel\textsuperscript{1,2,3,4,7}\textsuperscript{\#} \quad
Xiaoxiao Li\textsuperscript{5,6}\textsuperscript{\#} \\[4pt]
\small \textsuperscript{1}School of Computation, Information and Technology, Technical University of Munich, Germany \\
\small \textsuperscript{2}Institute of Machine Learning in Biomedical Imaging, Helmholtz Munich, Germany \\
\small \textsuperscript{3}Munich Center for Machine Learning (MCML), Germany \\
\small \textsuperscript{4}relAI -- Konrad Zuse School of Excellence in Reliable AI, Germany \\
\small \textsuperscript{5}University of British Columbia, Canada \quad \textsuperscript{6}Vector Institute, Canada \\
\small \textsuperscript{7}School of Biomedical Engineering and Imaging Sciences, King's College London, UK
}
\date{}

\pdftrailerid{}
\hypersetup{pdftitle={PathoVERA: Learning and Using Visual Evidence for Generalizable Pathology Reasoning}, pdfauthor={Sameer Ambekar, Gexin Huang, Myeongkyun Kang, Beidi Zhao, Zu-hua Gao, Daniel M. Lang, Julia A. Schnabel, Xiaoxiao Li}, pdfsubject={}, pdfkeywords={}, pdfcreator={}, pdfproducer={}}

\begin{document}
\addtocontents{toc}{\protect\setcounter{tocdepth}{-1}}
\raggedbottom
\maketitle
{\renewcommand{\thefootnote}{}\footnotetext{\textsuperscript{\#}Shared last-authorship}}
\begin{abstract}

Pathology vision-language models (VLMs) can answer diagnostic questions accurately while failing to recognize the visual evidence needed to support their predictions. We study this gap through two complementary tasks: localizing tissue regions described in text and recognizing fine-grained morphology in visual question answering. We find that existing models often mislocalize relevant regions and retain substantial question-answering performance even without the image. Increasing decoder capacity offers limited improvement, suggesting that visual learning remains an important bottleneck. To address both failures, we propose \method, a perception-centered approach to learning and using visual evidence in pathology. First, we adapt the vision encoder with region-level supervised fine-tuning, so that its representations capture both the morphology and the location of the evidence a query refers to. Second, we introduce perception-based reinforcement learning with pathology-specific rewards that also shape how the model reasons about the evidence before answering. Finally, at inference, \method selects a consensus box across rotated and reflected views for grounding and reasons before answering for VQA, with no labels or parameter updates. Across public pathology grounding and question-answering benchmarks, PathoVERA improves grounding over baselines and shows greater performance gains from the presence of the image in our image-dependence comparisons. Extensive comparisons show that strengthening visual learning improves grounding more than increasing the decoder's capacity. The improvements also transfer to out-of-distribution datasets, supporting the value of learning visual evidence for generalizable pathology reasoning.
\end{abstract}

\begin{figure}[t]
\centering
\includegraphics[width=0.48\textwidth]{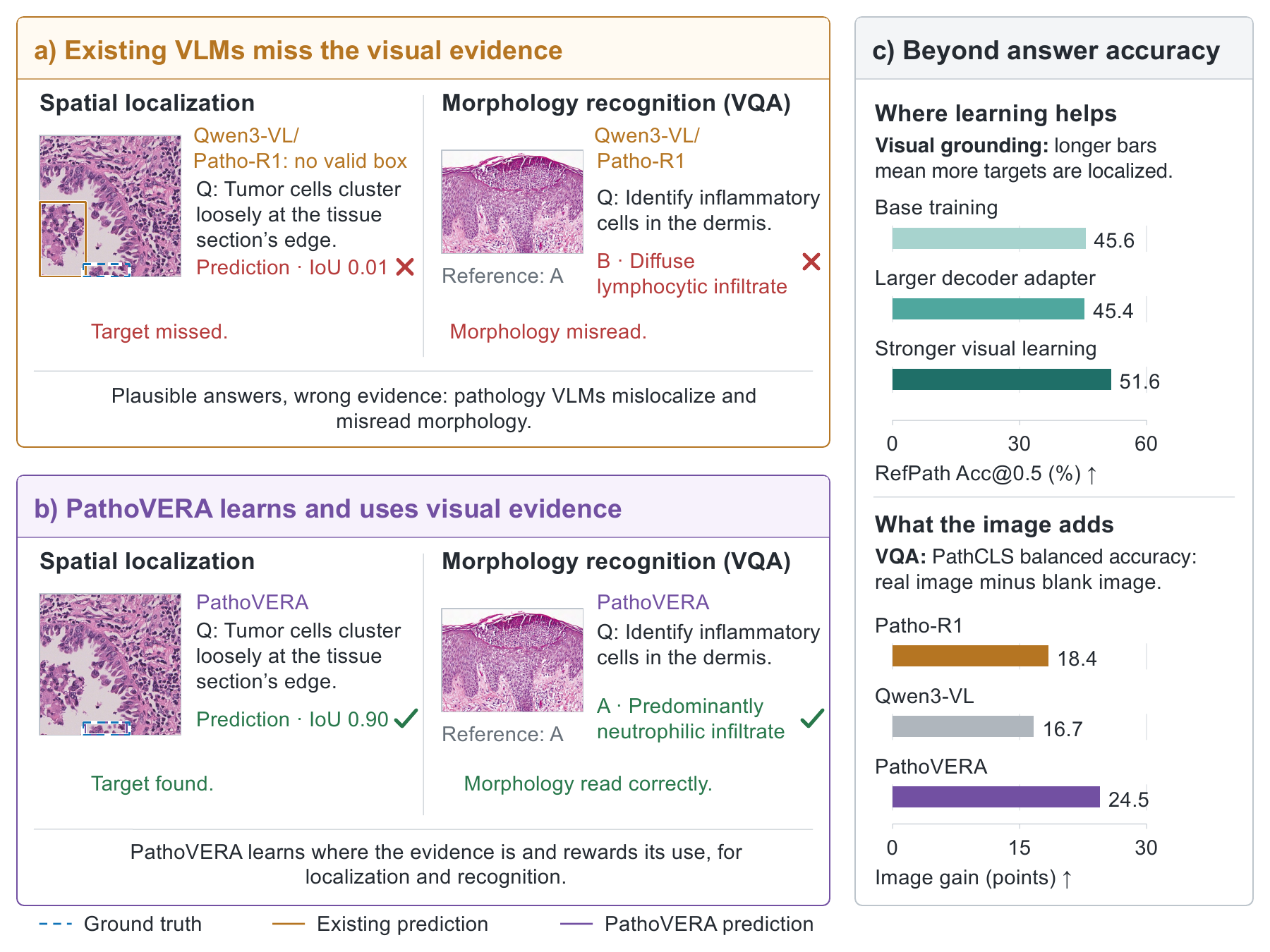}
\caption{\textbf{Learning and using visual evidence for pathology understanding} on PathVG~\cite{pathvg} and PathCLS~\cite{pathmmu}.
\textbf{(a)} Existing VLMs can generate plausible responses despite errors in morphological recognition and spatial grounding
\textbf{(b)} \method leverages visual representations and strengthens visual evidence use for morphological recognition and spatial grounding
\textbf{(c)} Visual learning, not decoder capacity, improves localization (\res{dtxt/abl-vlr/refpath/acc50} vs.\ \res{dtxt/abl-dec16/refpath/acc50} pts,  Sec.~\ref{sec:grounding_results}). On PathCLS~\cite{pathmmu}, where only the image can answer, \method relies more strongly on visual evidence than existing VLMs.
}

\label{fig:teaser}
\end{figure}

\section{Introduction}
\label{sec:introduction}

Vision--language models (VLMs) now serve as general-purpose visual assistants that answer open-ended questions about
images, read documents and charts, and localize the objects a phrase refers to~\cite{qwen25vl,qwen3vl}. Pathology VLMs use
these abilities for image captioning~\cite{pathinstruct,quiltllava}, visual question answering~\cite{ pathor1,pathreasoner}, slide-level diagnosis~\cite{pathchat, slidechat} and region grounding~\cite{pathvg,aspect}. Despite this, their value for pathological assessment hinges on two steps
that remain difficult: (i) recognizing subtle morphological evidence, namely cellular features, their spatial arrangement and their
relationship to the surrounding tissue, and (ii) using this visual evidence for reasoning towards making a decision. A correct answer, however, is useful to a pathologist only if it can be traced back to the histomorphologic findings that support it~\cite{zhang2019pathologist,rudin2019stop}. To assess those findings, pathologists interpret cellular morphology in the context of tissue architecture and evaluate the lesion's relationship to adjacent structures~\cite{song2023ai}.

Current VLMs fall short of this standard. As illustrated in \figpanel{fig:teaser}{a}, they can miss a clearly specified tissue region or misidentify the cellular composition of an inflammatory infiltrate, failures that undermine diagnostic reliability. Moreover, models retain substantial question-answering accuracy when the input is replaced with a blank image, particularly on questions answerable from textual priors (\figpanel{fig:teaser}{c}). Correct answers alone therefore do not show that a model uses visual evidence, since question wording and answer statistics can suffice on benchmark questions~\cite{goyal2017making,chen2024rightway,asadi2026mirage,zafar2026beyond,zafar2026medical}.

Recent pathology VLMs have advanced through domain-specific image--text pretraining~\cite{quiltllava,pathchat}, instruction tuning~\cite{pathinstruct}, and reasoning-oriented training ~\cite{pathor1,pathreasoner}. These advances have expanded the range of diagnostic questions that models can answer. However, supervision based on image--text correspondence or generated responses provides only indirect constraints on the local morphological evidence or spatial relationships required by a particular question.
This leaves a key bottleneck underaddressed: \emph{How to strengthen visual learning so that pathology VLMs recognize and use fine-grained, task-relevant evidence.}

Our experiments suggest a practical direction: strengthening visual learning yields larger gains than increasing decoder-adapter capacity (\figpanel{fig:teaser}{c}). This observation points to the visual pathway as an important target for improvement, because grounding depends on representations that resolve the morphology and location described by the query. It motivates treating the learning of task-relevant visual evidence as an explicit training objective, rather than assuming that this capability improves alongside answer performance. We therefore focus on two complementary goals: improving the visual representations available to the model and encouraging predictions that depend on the evidence they contain.

Guided by this insight, we propose \method, a perception-centered training approach for pathology VLMs. We begin by
focusing supervised fine-tuning (SFT) on the vision encoder, so that its representations capture the evidence a question refers to. We then reinforce the use of that evidence with perception-based rewards: for grounding, the overlap of the predicted box with the target, and for question answering, correctness balanced across answer letters together with verifiable perception queries that are built from the image itself and cannot be answered from text. Finally, at inference time and without labels or parameter updates, we refine grounding across views of the tissue and let the model reason before it answers. Rather than adding parameters or data, \method targets perception errors directly, which makes it complementary to scaling. Our focus on morphological recognition and spatial grounding is illustrated in \figpanel{fig:teaser}{b}, and our models improve both question answering and grounding, in distribution and on held-out datasets.

{To improve perception for pathology, we make three contributions:}
\begin{itemize}[leftmargin=*,itemsep=2pt,topsep=3pt]
    \item \textbf{Characterizing incomplete use of visual evidence in pathology VLMs.} We combine blank-image evaluation with regional interventions and visual-feature analysis to examine limitations obscured by answer accuracy. Substantial VQA accuracy persists without visual input, while case-level analyses reveal uneven support from task-relevant regions, motivating explicit training of visual evidence use.
    \item \textbf{A perception-centered training approach with SFT and RL.} For perception, we first emphasize training the vision encoder more than the language decoder with SFT. Next, we propose perception-based RL for pathology tasks. During inference, we select a consensus box across rotated and reflected views for grounding, and perform reasoning over the input image to answer VQA queries, without labels or parameter updates.
    \item \textbf{Extensive evaluation across tasks and data distributions.}
    For perception-based evaluation, we design and evaluate our method and baselines for visual question answering and visual grounding, both in-domain and out-of-distribution, using public pathology datasets. Moreover, we design and use metrics that go beyond accuracy, including balanced accuracy, image dependence, robustness, and size-stratified localization, with qualitative comparisons.
\end{itemize}

\section{Related Work}
\label{sec:related}

\textbf{Medical and Pathology VLMs.}
Pathology assistants adapt image--language models with caption and instruction data~\cite{pathinstruct,quiltllava,pallava,pathgen,pathchat}, build on encoders pretrained on ever larger collections~\cite{conch,uni,virchow,gigapath}, and extend to whole slides~\cite{wsi_llava,slidechat}. Broader medical models span biomedical and clinical imaging~\cite{llavamed,lingshu,medgemma}, and MedMO adds box-level grounding with verifiable rewards~\cite{medmo}. Post-training targets reasoning: Patho-R1, PathVLM-R1, and PathReasoner-R1 use RL with rewards on answers, reasoning, or knowledge-aligned entities~\cite{pathor1,wu2025pathvlm,pathreasoner}, MedVR rewards visual exploration via a consensus-based tool reward~\cite{jiang2026medvr}, ASPECT couples pathology-encoder-distilled visual supervision with pathology reasoning~\cite{aspect}, CGPO rewards sensitivity to localized evidence via counterfactual masking~\cite{cgpo}, and PathBind examines whether answers are bound to visual evidence~\cite{pathbind}.

Visual question answering (VQA)~\cite{wu2017vqa} revealed reliance on language priors~\cite{goyal2017making} and still questions how much instruction-tuned VLMs~\cite{llava15,qwen25vl,qwen3vl,internvl35} see~\cite{tong2024eyes,chen2024rightway,asadi2026mirage}; medical and pathology VQA~\cite{nguyen2025localizing,zafar2026beyond,zafar2026medical,pathvqa,pathmmu,pathbind,gilal2025pathvlm} rarely trains the encoder on where the evidence lies. Referring-expression grounding~\cite{xiao2025grounding,pantazopoulos2025towards} on natural images uses transformer regressors~\cite{transvg,dmdetr,simvg}, sequence prediction~\cite{seqtr}, CLIP adaptation~\cite{clipvg}, context disentangling~\cite{transcp}, open-set detectors~\cite{groundingdino}, and VLMs that ground natively~\cite{qwen25vl,qwen3vl} or via IoU rewards and test-time compute~\cite{zhan2026egm}. In medical imaging, it began with chest radiographs~\cite{mscxr} and reached medical VLMs~\cite{medmo}, location-aware pretraining~\cite{kang2026location}, PathVG~\cite{pathvg}, and grounded pathology reasoning~\cite{aspect}, yet always as the end task rather than a training signal. These methods mainly reward or regularize the answer, the reasoning, or the visual actions, in addition to the visual representation. Despite these advances, different from them, we use explicit region-level supervision to improve visual representations and reason with evidence for diverse pathology tasks using smaller VLMs.

\textbf{Perception-centric VLMs and verifiable rewards.}
In natural vision, recent work treats perception as a training target of its own~\cite{seeing_to_thinking,perceval,guan2026perceptrl}. Some
methods separate perception from reasoning as an earlier post-training stage~\cite{seeing_to_thinking,chen2025pebrr1,li2026p2r,wang2026vigos}. Others reward
it directly with perception rewards~\cite{xiao2025perceptionr1,wang2026moca,li2025visionsr1}, shift the policy gradient toward perception-relevant
tokens~\cite{wang2025papo,huang2025vppo,lu2026tor,ye2026notall,zhang2026tpae}, penalize image-contradicted claims at the token level~\cite{perceval}, or use counterfactual and
evidence-based signals~\cite{yu2026cfpo,huang2026evidencerl,xu2025defacto}. Grounded-reasoning models interleave boxes, crops, or tool calls with their
reasoning~\cite{fan2025grit,zheng2025deepeyes,cao2025groundr1,sarch2025vigorl,huang2025mgpo}, and VLMs are pretrained with grounding data~\cite{qwen25vl,qwen3vl}.
Reinforcement learning with verifiable rewards~\cite{deepseekr1,grpo,dapo} has been carried to perception as well, with box-overlap rewards for grounding and
detection~\cite{vlmr1,visualrft,perceptionr1,xie2026ssl}. These RL methods act on the policy or the reward and largely leave the encoder unchanged, especially for medical or pathology tasks. We first adapt the encoder to pathology, then reward perception queries that promote the policy to rely on visual representations rather than text shortcuts.

\begin{figure*}[t]
\centering
\includegraphics[width=\textwidth]{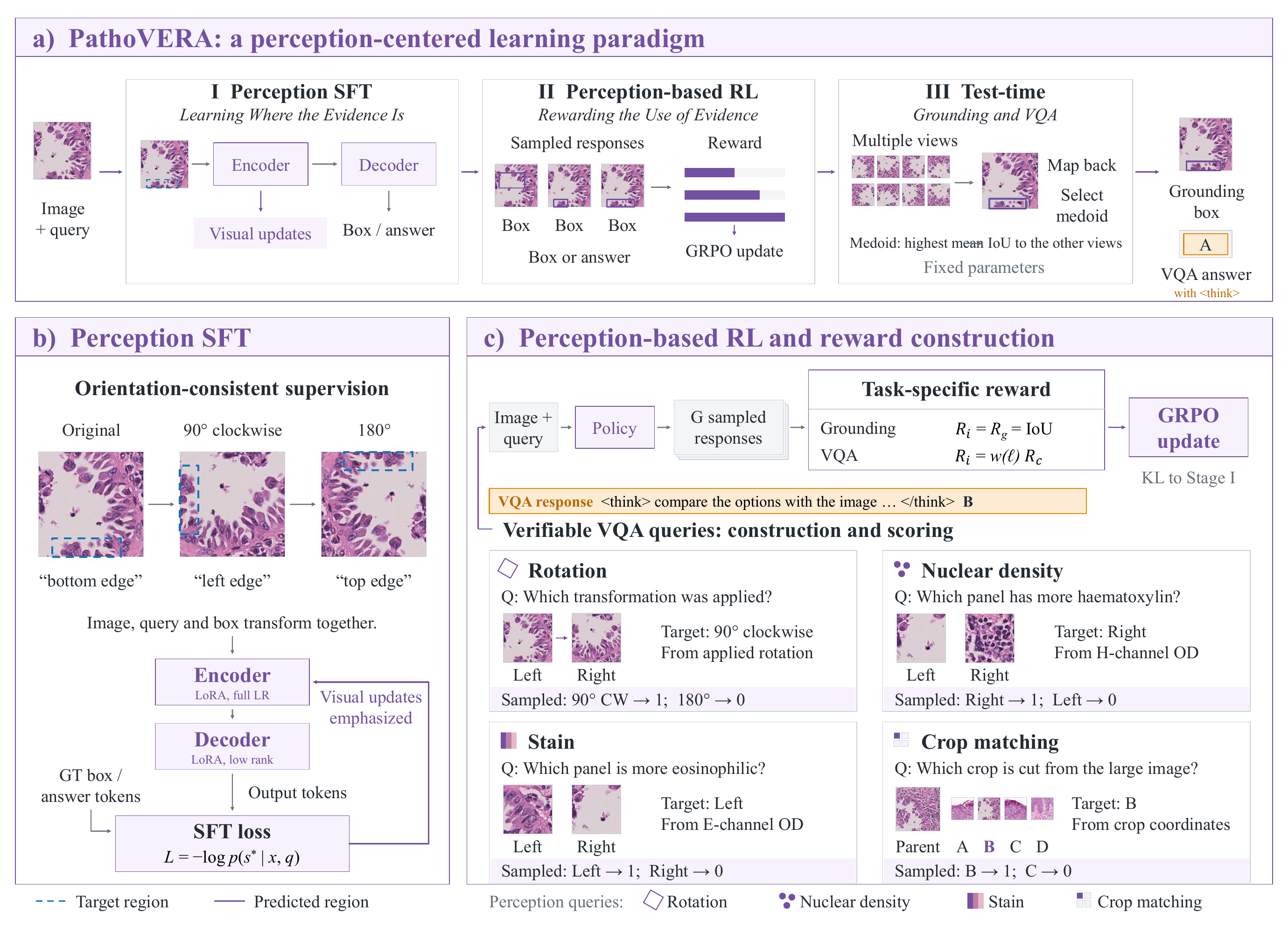}
\caption{\textbf{Overview of \method.}
\textbf{(a)} The three stages: perception SFT, perception-based RL and test-time grounding and VQA, applied separately to grounding and to VQA
\textbf{(b)} orientation-consistent grounding supervision transforms image, expression and box together, with the update placed on the vision side
\textbf{(c)} Stage~II rewards: box IoU for grounding; for VQA, letter-balanced correctness, with verifiable perception queries mixed into the training questions.}
\vspace{-4pt}
\label{fig:method}
\end{figure*}

\section{Method}
\label{sec:method}

\subsection{Problem Setting}
\label{sec:setting}
\noindent\textbf{Model.} A VLM maps an image $x$ and a text query $q$ to a token sequence $s$. It is the composition of three
modules,
\begin{equation}\label{eq:model}
  p_{\Theta}(s \mid x, q) \;=\; D_{\psi}\!\big(C_{\phi}(E_{\theta}(x)),\, q\big),
  \qquad \Theta=(\theta,\phi,\psi),
\end{equation}
where the vision encoder $E_{\theta}$ extracts visual tokens from $x$, the connector $C_{\phi}$ projects them into the embedding space of
the language decoder, and the decoder $D_{\psi}$ generates $s$ autoregressively.

\noindent {\textbf{Tasks.} We consider two standard VLM tasks~\cite{zhang2024vlmsurvey}. In \emph{referring-expression
grounding}~\cite{xiao2025grounding}, the query $q$ is an expression $r$, and the model writes the box $\hat{\mathbf{b}}$ of the region it
refers to, scored by $\mathrm{IoU}(\hat{\mathbf{b}},\mathbf{b}^{\star})$ with the target $\mathbf{b}^{\star}\in[0,1]^4$. In
\emph{multiple-choice question answering}~\cite{wu2017vqa}, the query holds a question and $K$ options, and the model selects an index
$\hat{y}$ against the answer $y^{\star}\in\{1,\dots,K\}$. Grounding cannot be solved from the text alone, whereas question answering, in
principle, can. The training sets are $\mathcal{D}_{\mathrm{g}}$ and $\mathcal{D}_{\mathrm{qa}}$.}
\newline
\noindent{\textbf{VLM Training.} The standard way to train such a VLM, for either task, is to minimize the empirical
risk over the given targets,
\begin{equation}\label{eq:erm}
\begin{aligned}
  \min_{\Theta}\;\hat{\mathcal{R}}(\Theta)\;&=\;\mathbb{E}_{(x,q,s^{\star})\sim\mathcal{D}}\Big[-\log p_{\Theta}\big(s^{\star}\mid x,q\big)\Big],\\
  &\qquad \mathcal{D}\in\{\mathcal{D}_{\mathrm{g}},\mathcal{D}_{\mathrm{qa}}\},
\end{aligned}
\end{equation}
where $s^{\star}$ is the target text, a box or an answer. Eq.~\eqref{eq:erm} fits the targets, but it does not require a prediction to
depend on the visual evidence.}

In contrast, we now detail how we train for perception in pathology, using SFT and RL for both grounding and VQA, without adding
parameters (Fig.~\ref{fig:method}a). Perception SFT adapts the vision encoder to the evidence a query refers to (Section~\ref{sec:stage1}),
perception-based RL additionally rewards answers that use it (Section~\ref{sec:stage2}), and test-time inference uses it (Section~\ref{sec:stage3}):
view consensus over transformed views of the tissue for grounding, thinking tokens for VQA.

\subsection{Perception SFT: Learning Where the Evidence Is}
\label{sec:stage1}
In this stage, we learn under supervision for the respective grounding or visual question answering task, with greater emphasis on the vision encoder. For grounding,
this stage (Fig.~\ref{fig:method}a,b) adapts the vision pathway so that the visual tokens retain the morphology and location a query refers
to. Each box is serialized as text, $s^{\star}=\mathrm{ser}(\mathbf{b}^{\star})$, and the model is trained with the
token-level negative log-likelihood
\begin{equation}\label{eq:stage1}
  \mathcal{L}_{\mathrm{I}}(\Theta) \;=\; -\,\mathbb{E}_{(x,r,\mathbf{b}^{\star})\sim\mathcal{D}_{\mathrm{g}}}
  \sum_{t=1}^{|s^{\star}|}\log p_{\Theta}\!\big(s^{\star}_t \mid s^{\star}_{<t},\, x,\, r\big).
\end{equation}
Most of the update is placed on the vision side: the encoder receives low-rank updates
$\theta=\theta_0+\mathbf{B}_E\mathbf{A}_E$ of rank $r_E$ at the full learning rate, the number of visual tokens is raised
so that small structures remain resolvable, and the decoder receives at most a small low-rank update of rank
$r_D\ll r_E$.

\noindent {\textbf{Orientation-consistent augmentation.} Tissue has no canonical orientation, but expressions often contain
spatial words. As shown in Fig.~\ref{fig:method}b, we apply each element $g$ of the dihedral group $\mathcal{G}=D_4$ (four rotations and four reflections) jointly to the image, the target and the text,
\begin{equation}\label{eq:d4aug}
  (x,\,r,\,\mathbf{b}^{\star}) \;\mapsto\; \big(g\cdot x,\; \pi_g(r),\; g\cdot\mathbf{b}^{\star}\big),
\end{equation}
where $\pi_g$ rewrites image-frame words (\eg, ``upper left'') to their image under $g$. Expressions whose spatial words have no
safe rewrite (\eg, ``above'') are left unaugmented. Equation~\eqref{eq:d4aug} makes the training signal depend on where the
structure is in the transformed image rather than on a memorized position (Fig.~\ref{fig:method}b, ``bottom edge'' becomes ``left edge'' under a $90^{\circ}$ rotation).}

\noindent {\textbf{Question answering.} For question answering (Fig.~\ref{fig:method}a), the same objective (Eq.~\eqref{eq:stage1}) is applied on
$\mathcal{D}_{\mathrm{qa}}$, with $s^{\star}$ the answer text. Some free-text answers are re-asked as multiple-choice questions, so that the training format matches the evaluation, and 20\% medical
reasoning traces~\cite{m1} are added. The encoder is updated at a reduced learning rate here, since question answering also draws on
knowledge held in the decoder.}

\subsection{Perception-based RL: Rewarding the Use of Evidence}
\label{sec:stage2}
Supervised training teaches what to output, but not that the output must follow the image. The second stage (Fig.~\ref{fig:method}a,c) therefore optimizes
the Stage~I model with Group Relative Policy Optimization (GRPO)~\cite{grpo} and keeps it close to its starting point through a
KL term; all parameters are updated. For
each query, $G$ responses $\{s_i\}_{i=1}^{G}$ are sampled from the current policy $p_{\Theta_{\mathrm{old}}}$ and scored by a
reward $R_i$. With the group-centred advantage $A_i=R_i-\bar{R}$, where $\bar{R}$ is the mean reward of the group and the advantage is not divided by the group standard deviation $\sigma_R$, and the probability ratio
$\rho_{i,t}=p_{\Theta}(s_{i,t}\mid s_{i,<t},x,q)/p_{\Theta_{\mathrm{old}}}(s_{i,t}\mid s_{i,<t},x,q)$, the objective is
\predisplaypenalty=0
\abovedisplayskip=4pt\belowdisplayskip=4pt
\begin{equation}\label{eq:grpo}
\begin{aligned}
  \mathcal{J}(\Theta) = {} & \mathbb{E}\Big[\tfrac{1}{G}{\textstyle\sum_{i=1}^{G}}\tfrac{1}{|s_i|}{\textstyle\sum_{t=1}^{|s_i|}}
  \min\!\big(\rho_{i,t}A_i,\; \bar{\rho}_{i,t}A_i\big)\Big] \\
  & -\,\beta\, \mathrm{KL}\big(p_{\Theta}\,\|\,p_{\Theta_{\mathrm{ref}}}\big),
\end{aligned}
\end{equation}
where $\bar{\rho}_{i,t}=\mathrm{clip}(\rho_{i,t},1-\epsilon,1+\epsilon)$ and $p_{\Theta_{\mathrm{ref}}}$ is the Stage~I model. The stage is defined by its reward, which depends on the evidence and not only on the answer text: for grounding, on where the
predicted box lies (Fig.~\ref{fig:method}c), and for question answering, on verifiable perception queries and a balance across answer letters.

\noindent{\textbf{Grounding reward.} For grounding, the reward is the overlap of the first predicted box with the target (Fig.~\ref{fig:method}c, $R_i=R_{\mathrm{g}}$),
\begin{equation}\label{eq:r_ground}
  R_{\mathrm{g}}(s) \;=\; \mathrm{IoU}\big(\hat{\mathbf{b}}(s),\, \mathbf{b}^{\star}\big),
\end{equation}
with $R_{\mathrm{g}}=0$ when no box can be parsed. Unlike a binary hit at a fixed threshold, Eq.~\eqref{eq:r_ground} rewards every
improvement in localization, which matters most for small structures.}

\noindent{\textbf{Question-answering reward.} For multiple-choice questions, the policy generates its reasoning between
\texttt{<think> </think>} tags and then the option letter. The task reward is correctness, $R_{\mathrm{c}}(s)=\mathbf{1}[\hat{y}(s)=y^{\star}]$, granted only to
well-formatted responses, with $R_{\mathrm{c}}=-\tfrac14$ when no listed option is selected. As correctness alone
can reinforce answer priors, we add two perception-aware terms. First, to remove the incentive to favour frequent answer
positions, a correct answer on option letter $\ell$ is reweighted by
\begin{equation}\label{eq:r_balance}
  w(\ell) \;=\; \mathrm{clip}\!\left(\frac{\tfrac{1}{K}\sum_{k}m_k}{m_{\ell}},\; \tfrac12,\; 2\right),
\end{equation}
where $m_k$ is an exponential moving average of the selection frequency of letter $k$, and $R_i=w(\ell)\,R_{\mathrm{c}}$
(Fig.~\ref{fig:method}c). Without the $\sigma_R$ division, the letter weight rescales each question's advantage and is not cancelled; with a standard-deviation normalization, the common factor $w(\ell)$ of all correct responses would divide out. Second, we incorporate verifiable perception queries on synthetically constructed images, whose answers are determined by the design we create. In the rotation query, the right view is the left view under a sampled rotation or mirroring, and the model must identify the transformation. The reward compares the chosen option with this known label, requiring no judge or annotation. Since the question text reveals nothing, above-chance accuracy requires perceiving the image. The other queries follow the similar construction.}

\subsection{Test-time Grounding and VQA}
\label{sec:stage3}
The last stage (Fig.~\ref{fig:method}a) uses the learned perception at inference, without labels or parameter updates. \emph{For grounding}, we use view
consensus (Fig.~\ref{fig:method}a, third box). Tissue has no canonical orientation, so every $g\in\mathcal{G}$ yields a valid view of the same evidence, and a model
that perceives it should agree with itself across views. Each view's box is mapped back to the original frame, $\hat{\mathbf{b}}_g=g^{-1}\!\cdot\hat{\mathbf{b}}(g\cdot x,\pi_g(r))$,
and we keep the medoid, the box that agrees most with the others,
$\hat{\mathbf{b}}=\operatorname{arg\,max}_{\hat{\mathbf{b}}_g}\tfrac{1}{|\mathcal{G}|-1}\sum_{g'\neq g}\mathrm{IoU}(\hat{\mathbf{b}}_g,\hat{\mathbf{b}}_{g'})$,
a box that some view actually predicted, so only the model's own predictions are used. MedVR uses rollout consensus at training time to reward zoom-in
actions~\cite{jiang2026medvr}; we instead fuse views of one image at inference, with no labels or updates. \emph{For question answering}, we use no view consensus: the model
writes its reasoning between \texttt{<think>}~and~\texttt{</think>}~ tags and then the option letter (Fig.~\ref{fig:method}a), as in Stage~II, and the answer is read after the closing tag.
Grounding is answered with the box alone, without thinking tokens.

\section{Experiments}
\label{sec:experiments}

Perceiving pathology images for reliable outcomes is the capability we aim to build and measure. We therefore evaluate \method and baseline pathology
VLMs on grounding, which requires localizing a precise region within a large field of tissue, and on VQA datasets chosen to require
evidence that only the image contains.
\begin{table*}[t]
\centering
\caption{\textbf{VQA with Balanced accuracy (letter-balanced) and macro F1 (\%) on PathCLS and PathMMU} also under six challenging option orders using PathMMU~\cite{pathmmu}.  PathCLS can only be answered from the image. Medical train.\ data counts pathology samples after general pretraining (green: ours), Qwen3-VL-2B~\cite{qwen3vl} is fine-tuned by us on our VQA data. PathoVERA performs best \textbf{(bold)} across size-matching comparisons 2B/4B, despite using fewer pathology training samples. (See \figpanel{fig:qual_side}{a} and the appendix for qualitative comparisons.)}
\label{tab:fixed_encoder_rl}
\footnotesize
\definecolor{controlledblue}{RGB}{234,241,248}
\definecolor{zeroshotpeach}{RGB}{255,237,219}
\definecolor{grpgeneral}{RGB}{219,230,243}
\definecolor{grppatho}{RGB}{221,243,222}
\definecolor{grpft}{RGB}{250,224,220}
\setlength{\tabcolsep}{3.0pt}
\renewcommand{\arraystretch}{1.08}
{\let\method\methodbi\begin{tabular}{lcc*{6}{c}}
\toprule
\multirow{2}{*}[-3pt]{\textbf{Methods}} & \multirow{2}{*}[-3pt]{\textbf{Size}} & \multirow{2}{*}[-3pt]{\textbf{\shortstack{Medical\\train. data}}}
& \multicolumn{2}{c}{\textbf{PathCLS}~\cite{pathmmu}} & \multicolumn{2}{c}{\textbf{PathMMU-All}~\cite{pathmmu}} & \multicolumn{2}{c}{\textbf{Option order (Bal.\ Acc.)}} \\
\cmidrule(lr){4-5}\cmidrule(lr){6-7}\cmidrule(lr){8-9}
& & & \textbf{Bal.\ Acc.\ $\uparrow$} & \textbf{Macro F1 $\uparrow$} & \textbf{Bal.\ Acc.\ $\uparrow$} & \textbf{Macro F1 $\uparrow$} & \textbf{Worst $\uparrow$} & \textbf{Mean $\uparrow$} \\
\midrule
\rowcolor{grpgeneral}
\multicolumn{9}{l}{\textbf{\textit{(a) General-purpose VLMs, zero-shot}}} \\
\ifcsname res@localzs/qwen2.5-vl-3b/option_all/mean\endcsname
Qwen2.5-VL-3B~\cite{qwen25vl} & 3B & -- & \resp{localzs/qwen2.5-vl-3b/pathcls/balacc} & \resp{localzs/qwen2.5-vl-3b/pathcls/macrof1} & \resp{localzs/qwen2.5-vl-3b/pathmmu/balacc} & \resp{localzs/qwen2.5-vl-3b/pathmmu/macrof1} & \resp{localzs/qwen2.5-vl-3b/option_all/worst} & \resp{localzs/qwen2.5-vl-3b/option_all/mean} \\
\else
Qwen2.5-VL-3B~\cite{qwen25vl} & 3B & -- & \res{zs/qwen2.5-vl-3b/pathmmu/pathcls/balacc} & \res{zs/qwen2.5-vl-3b/pathmmu/pathcls/macrof1} & \res{zs/qwen2.5-vl-3b/pathmmu/balacc} & \res{zs/qwen2.5-vl-3b/pathmmu/macrof1} & \noscore & \noscore \\
\fi
Qwen3-VL-2B~\cite{qwen3vl} & 2B & -- & \res{zs/qwen3-vl-2b/pathmmu/pathcls/balacc} & \res{zs/qwen3-vl-2b/pathmmu/pathcls/macrof1} & \res{zs/qwen3-vl-2b/pathmmu/balacc} & \res{zs/qwen3-vl-2b/pathmmu/macrof1} & \res{oo/zs/qwen3-vl-2b/worst} & \res{oo/zs/qwen3-vl-2b/mean} \\
InternVL3.5-4B-Instruct~\cite{internvl35} & 4B & -- & \resp{added/zero_shot/internvl4b/pathcls/balacc} & \resp{added/zero_shot/internvl4b/pathcls/macrof1} & \resp{added/zero_shot/internvl4b/pathmmu/balacc} & \underline{\resp{added/zero_shot/internvl4b/pathmmu/macrof1}} & \underline{\resp{added/zero_shot/internvl4b/option_all/worst}} & \underline{\resp{added/zero_shot/internvl4b/option_all/mean}} \\
\rowcolor{familygray}
\addlinespace[2pt]
\rowcolor{grppatho}
\multicolumn{9}{l}{\textbf{\textit{(b) Pathology and Medical VLMs, zero-shot}}} \\
Patho-R1-3B~\cite{pathor1} & 3B & \res{data/patho-r1} & \res{zs/patho-r1-3b/pathmmu/pathcls/balacc} & \res{zs/patho-r1-3b/pathmmu/pathcls/macrof1} & \res{zs/patho-r1-3b/pathmmu/balacc} & \res{zs/patho-r1-3b/pathmmu/macrof1} & \res{oo/zs/patho-r1-3b/worst} & \res{oo/zs/patho-r1-3b/mean} \\
MedGemma-4B-it~\cite{medgemma} & 4B & \res{data/medgemma} & \resp{localzs/medgemma-4b-it/pathcls/balacc} & \resp{localzs/medgemma-4b-it/pathcls/macrof1} & \resp{localzs/medgemma-4b-it/pathmmu/balacc} & \resp{localzs/medgemma-4b-it/pathmmu/macrof1} & \resp{localzs/medgemma-4b-it/option_all/worst} & \resp{localzs/medgemma-4b-it/option_all/mean} \\
MedGemma-1.5-4B-it~\cite{medgemma15} & 4B & \res{data/medgemma15} & \res{zs/medgemma-1.5-4b/pathmmu/pathcls/balacc} & \res{zs/medgemma-1.5-4b/pathmmu/pathcls/macrof1} & \res{zs/medgemma-1.5-4b/pathmmu/balacc} & \res{zs/medgemma-1.5-4b/pathmmu/macrof1} & \res{oo/zs/medgemma-1.5-4b/worst} & \res{oo/zs/medgemma-1.5-4b/mean} \\
MediX-R1-2B~\cite{medixr1} & 2.1B & -- & \resp{added/zs/medix/pathcls/balacc} & \resp{added/zs/medix/pathcls/macrof1} & \resp{added/zs/medix/pathmmu/balacc} & \resp{added/zs/medix/pathmmu/macrof1} & \resp{added/zs/medix/option_all/worst} & \resp{added/zs/medix/option_all/mean} \\
AdaptLLM BioMed-Qwen2-VL-2B~\cite{adaptllm} & 2.2B & -- & \resp{added/zs/adaptllm/pathcls/balacc} & \resp{added/zs/adaptllm/pathcls/macrof1} & \resp{added/zs/adaptllm/pathmmu/balacc} & \resp{added/zs/adaptllm/pathmmu/macrof1} & \resp{added/zs/adaptllm/option_all/worst} & \resp{added/zs/adaptllm/option_all/mean} \\
\addlinespace[2pt]
\rowcolor{grpft}
\multicolumn{9}{l}{\textbf{\textit{(c) Finetuned VLM by us on public pathology data}}} \\
Qwen3-VL-2B~\cite{qwen3vl}, finetuned & 2B & \res{data/ours-qa} & \res{ft/qvl2b-std/pathmmu/pathcls/balacc} & \res{ft/qvl2b-std/pathmmu/pathcls/macrof1} & \res{ft/qvl2b-std/pathmmu/balacc} & \res{ft/qvl2b-std/pathmmu/macrof1} & \resp{oo/ft/qvl2b-std/worst} & \resp{oo/ft/qvl2b-std/mean} \\
\addlinespace[2pt]
\addlinespace[2pt]
\rowcolor{oursheader}
\multicolumn{9}{l}{\textbf{\textit{(d) Ours, trained on public pathology data}}} \\
\rowcolor{oursrow}\textbf{\method (w/ default Siglip and Qwen1.7B)} & 2.1B & \textbf{\res{data/ours-vqa}} & \textbf{\res{ours/r2-perc/pathmmu/pathcls/balacc}} & \textbf{\res{ours/r2-perc/pathmmu/pathcls/macrof1}} & \textbf{\res{ours/r2-perc/pathmmu/balacc}} & \textbf{\res{ours/r2-perc/pathmmu/macrof1}} & \textbf{\resp{oo/ours/r2-perc/worst}} & \textbf{\resp{oo/ours/r2-perc/mean}} \\
\rowcolor{oursrow}\textbf{\textit{PathoVERA} (w/ InternVL3.5 Instruct 4B)} & 4B & \textbf{0.62M} & \textbf{\resp{added/rl_final/internvl4b/pathcls/balacc}} & \textbf{\resp{added/rl_final/internvl4b/pathcls/macrof1}} & \textbf{\resp{added/rl_final/internvl4b/pathmmu/balacc}} & \textbf{\resp{added/rl_final/internvl4b/pathmmu/macrof1}} & \textbf{\resp{added/rl_final/internvl4b/option_all/worst}} & \textbf{\resp{added/rl_final/internvl4b/option_all/mean}} \\
\bottomrule
\end{tabular}}
\end{table*}

\textbf{Datasets.}
We use public pathology data only, with an out-of-distribution test per task. \emph{Visual Question Answering.} We train on \textit{PathInstruct}~\cite{pathinstruct} and
\textit{Quilt-LLaVA-Instruct-107K}~\cite{quiltllava} (records overlapping PathMMU removed) and on \textit{Scale-VQA}~\cite{scalevqa} (3,230 pathologist-checked multi-view questions),
and test on \textit{PathMMU}~\cite{pathmmu} consisting of 8,237 questions (1,428 PathCLS). \emph{Grounding.} \textit{PathVG}~\cite{pathvg} provides 24,757 training images with 30,452 boxes and 3,048 test expressions at 40$\times$ and 20$\times$;
\textit{BCSS}~\cite{bcss} adds 1,324 out-of-distribution expressions on held-out TCGA cases.

\subsection{Baselines and Metrics} We compare with both public zero-shot VLMs and also fine-tuned VLMs by us: Qwen2.5-VL-3B~\cite{qwen25vl}, Qwen3-VL-2B (4B for grounding)~\cite{qwen3vl}, InternVL3.5-4B-Instruct~\cite{internvl35}, Patho-R1-3B~\cite{pathor1}, MedGemma-4B-it~\cite{medgemma}, MediX-R1-2B~\cite{medixr1}, and AdaptLLM BioMed-Qwen2-VL-2B-Instruct~\cite{adaptllm}. We also include MedGemma-1.5-4B-it~\cite{medgemma15} for VQA and Grounding DINO~\cite{groundingdino} for grounding. For VQA, we report balanced accuracy (letter-balanced accuracy: the mean recall over ground-truth answer letters) and macro F1, robustness to re-ordered options, and image dependence, i.e., the same questions with a uniform grey image (blank) or another question's image (shuffled). Grounding reports Acc@0.5 (IoU $\geq$ 0.5) and mIoU, over all expressions (All) and by target size, where Avg.\ is the unweighted mean over small, medium and large targets. On BCSS, boxes covering at least 80\% of the image count as misses; pointing is the share of boxes whose center lies on the asked tissue. We do not compare with the original PathVG method~\cite{pathvg} or the methods reported in its paper. These are detector-based models rather than LLM-decoder models like ours and the baselines in this work, hence their metrics are not directly comparable to ours.

\begin{table*}[t]
\centering
\caption{\textbf{Grounding on PathVG~\cite{pathvg} and out-of-distribution BCSS~\cite{bcss}.} PathVG: Acc@0.5 for small, medium and large targets, all expressions (All), their mean (Avg.), and mIoU. PathoVERA performs best on PathVG and is competitive on BCSS while returning fewer whole-image boxes  (See \figpanel{fig:qual_side}{b} and the appendix for qualitative comparisons.)}
\label{tab:main_grounding}
\footnotesize
\setlength{\tabcolsep}{2.6pt}
\definecolor{controlledblue}{RGB}{234,241,248}
\definecolor{zeroshotpeach}{RGB}{255,237,219}
\definecolor{grpgeneral}{RGB}{219,230,243}
\definecolor{grppatho}{RGB}{221,243,222}
\definecolor{grpft}{RGB}{250,224,220}
{\let\method\methodbi\begin{tabular}{@{}lcccccccccc@{}}
\toprule
& & \multicolumn{6}{c}{\textbf{PathVG test}~\cite{pathvg}} & \multicolumn{3}{c}{\textbf{BCSS test}~\cite{bcss}\textbf{, out of distribution}} \\
\cmidrule(lr){3-8}\cmidrule(lr){9-11}
\textbf{Methods} & \textbf{Size} & \textbf{S $\uparrow$} & \textbf{M $\uparrow$} & \textbf{L $\uparrow$} & \textbf{All $\uparrow$} & \textbf{Avg. $\uparrow$} & \textbf{mIoU $\uparrow$} & \textbf{\shortstack{Whole-image\\box $\downarrow$}} & \textbf{Acc@0.5 $\uparrow$} & \textbf{Pointing $\uparrow$} \\
\midrule
\rowcolor{black!5}\color{black!35}Whole image as box (without any model) & -- & \noscore & \noscore & \noscore & \noscore & \noscore & \noscore & \res{bt/ref/full-tile/nwt} & \res{bt/ref/full-tile/acc50nwt} & \res{bt/ref/full-tile/point} \\
\addlinespace[2pt]
\rowcolor{grpgeneral}
\multicolumn{11}{@{}l}{\textbf{\textit{(a) General-purpose VLMs and detectors, zero-shot}}} \\
Grounding DINO~\cite{groundingdino} & 0.2B & \res{zs/gdino/refpath/acc50S} & \res{zs/gdino/refpath/acc50M} & \res{zs/gdino/refpath/acc50L} & \res{zs/gdino/refpath/acc50} & \res{zs/gdino/refpath/balacc50} & \res{zs/gdino/refpath/miou} & \resp{bt/zs/gdino/nwt} & \resp{bt/zs/gdino/acc50nwt} & \resp{bt/zs/gdino/point} \\
Qwen3-VL-2B~\cite{qwen3vl} & 2B & \res{zs/qwen3-vl-2b/refpath/acc50S} & \res{zs/qwen3-vl-2b/refpath/acc50M} & \res{zs/qwen3-vl-2b/refpath/acc50L} & \res{zs/qwen3-vl-2b/refpath/acc50} & \res{zs/qwen3-vl-2b/refpath/balacc50} & \res{zs/qwen3-vl-2b/refpath/miou} & \resp{bt/zs/qwen3-vl-2b/nwt} & \resp{bt/zs/qwen3-vl-2b/acc50nwt} & \resp{bt/zs/qwen3-vl-2b/point} \\
Qwen2.5-VL-3B~\cite{qwen25vl} & 3B & \res{zs/qwen2.5-vl-3b/refpath/acc50S} & \res{zs/qwen2.5-vl-3b/refpath/acc50M} & \res{zs/qwen2.5-vl-3b/refpath/acc50L} & \res{zs/qwen2.5-vl-3b/refpath/acc50} & \res{zs/qwen2.5-vl-3b/refpath/balacc50} & \res{zs/qwen2.5-vl-3b/refpath/miou} & \resp{bt/zs/qwen2.5-vl-3b/nwt} & \resp{bt/zs/qwen2.5-vl-3b/acc50nwt} & \resp{bt/zs/qwen2.5-vl-3b/point} \\
Qwen3-VL-4B~\cite{qwen3vl} & 4B & \res{zs/qwen3-vl-4b/refpath/acc50S} & \res{zs/qwen3-vl-4b/refpath/acc50M} & \res{zs/qwen3-vl-4b/refpath/acc50L} & \res{zs/qwen3-vl-4b/refpath/acc50} & \res{zs/qwen3-vl-4b/refpath/balacc50} & \res{zs/qwen3-vl-4b/refpath/miou} & \resp{bt/zs/qwen3-vl-4b/nwt} & \resp{bt/zs/qwen3-vl-4b/acc50nwt} & \resp{bt/zs/qwen3-vl-4b/point} \\
InternVL3.5-4B-Instruct~\cite{internvl35} & 4B & \resp{localzs/internvl3.5-4b-instruct/refpath/acc50S} & \resp{localzs/internvl3.5-4b-instruct/refpath/acc50M} & \resp{localzs/internvl3.5-4b-instruct/refpath/acc50L} & \resp{localzs/internvl3.5-4b-instruct/refpath/acc50} & \resp{localzs/internvl3.5-4b-instruct/refpath/balacc50} & \resp{localzs/internvl3.5-4b-instruct/refpath/miou} & {\resp{localzs/internvl3.5-4b-instruct/bcss/nwt}} & \resp{localzs/internvl3.5-4b-instruct/bcss/acc50nwt} & \resp{localzs/internvl3.5-4b-instruct/bcss/point} \\
\addlinespace[2pt]
\rowcolor{grppatho}
\multicolumn{11}{@{}l}{\textbf{\textit{(b) Pathology and medical VLMs, zero-shot}}} \\
Patho-R1-3B~\cite{pathor1} & 3B & \res{zs/patho-r1-3b/refpath/acc50S} & \res{zs/patho-r1-3b/refpath/acc50M} & \res{zs/patho-r1-3b/refpath/acc50L} & \res{zs/patho-r1-3b/refpath/acc50} & \res{zs/patho-r1-3b/refpath/balacc50} & \res{zs/patho-r1-3b/refpath/miou} & {\resp{bt/zs/patho-r1-3b/nwt}} & \resp{bt/zs/patho-r1-3b/acc50nwt} & \resp{bt/zs/patho-r1-3b/point} \\
MedGemma-4B-it~\cite{medgemma} & 4B & \resp{localzs/medgemma-4b-it/refpath/acc50S} & \resp{localzs/medgemma-4b-it/refpath/acc50M} & \resp{localzs/medgemma-4b-it/refpath/acc50L} & \resp{localzs/medgemma-4b-it/refpath/acc50} & \resp{localzs/medgemma-4b-it/refpath/balacc50} & \resp{localzs/medgemma-4b-it/refpath/miou} & {\resp{localzs/medgemma-4b-it/bcss/nwt}} & \resp{localzs/medgemma-4b-it/bcss/acc50nwt} & \resp{localzs/medgemma-4b-it/bcss/point} \\
MediX-R1-2B~\cite{medixr1} & 2.1B & \resp{added/zs/medix/refpath/acc50S} & \resp{added/zs/medix/refpath/acc50M} & \resp{added/zs/medix/refpath/acc50L} & \resp{added/zs/medix/refpath/acc50} & \resp{added/zs/medix/refpath/balacc50} & \resp{added/zs/medix/refpath/miou} & \resp{added/zs/medix/bcss/nwt} & \resp{added/zs/medix/bcss/acc50nwt} & \resp{added/zs/medix/bcss/point} \\
AdaptLLM BioMed-Qwen2-VL-2B~\cite{adaptllm} & 2.21B & \resp{added/zs/adaptllm/refpath/acc50S} & \resp{added/zs/adaptllm/refpath/acc50M} & \resp{added/zs/adaptllm/refpath/acc50L} & \resp{added/zs/adaptllm/refpath/acc50} & \resp{added/zs/adaptllm/refpath/balacc50} & \resp{added/zs/adaptllm/refpath/miou} & {\resp{added/zs/adaptllm/bcss/nwt}} & \resp{added/zs/adaptllm/bcss/acc50nwt} & \resp{added/zs/adaptllm/bcss/point} \\
\addlinespace[2pt]
\rowcolor{grpft}
\multicolumn{11}{@{}l}{\textbf{\textit{(c) Finetuned VLM by us on public pathology data}}} \\

Qwen3-VL-2B~\cite{qwen3vl}, finetuned & 2B & \res{ours/qvl2b-gs/refpath/acc50S} & \res{ours/qvl2b-gs/refpath/acc50M} & \res{ours/qvl2b-gs/refpath/acc50L} & \res{ours/qvl2b-gs/refpath/acc50} & \res{ours/qvl2b-gs/refpath/balacc50} & \res{ours/qvl2b-gs/refpath/miou} & \resp{bt/ours/qvl2b-gs/nwt} & \textbf{\resp{bt/ours/qvl2b-gs/acc50nwt}} & \textbf{\resp{bt/ours/qvl2b-gs/point}} \\
\addlinespace[2pt]
\rowcolor{oursheader}
\multicolumn{11}{@{}l}{\textbf{\textit{(d) Ours, trained on public pathology data}}} \\
\rowcolor{oursrow}\textbf{\method (w/ default Siglip and Qwen1.7B)} & 2.1B & \textbf{\res{ours/g1-d4/refpath/acc50S}} & \textbf{\res{ours/g1-d4/refpath/acc50M}} & \textbf{\res{ours/g1-d4/refpath/acc50L}} & \textbf{\res{ours/g1-d4/refpath/acc50}} & \textbf{\res{ours/g1-d4/refpath/balacc50}} & \textbf{\res{ours/g1-d4/refpath/miou}} & \underline{\resp{bt/ours/g1-d4/nwt}} & \underline{\resp{bt/ours/g1-d4/acc50nwt}} & \resp{bt/ours/g1-d4/point} \\
\rowcolor{oursrow}\textbf{\textit{PathoVERA} (w/ InternVL3.5-4B-Instruct)} & 4B & \underline{\resp{added/rl_final/internvl4b/refpath/acc50S}} & \underline{\resp{added/rl_final/internvl4b/refpath/acc50M}} & \underline{\resp{added/rl_final/internvl4b/refpath/acc50L}} & \underline{\resp{added/rl_final/internvl4b/refpath/acc50}} & \underline{\resp{added/rl_final/internvl4b/refpath/balacc50}} & \underline{\resp{added/rl_final/internvl4b/refpath/miou}} & \textbf{\resp{added/rl_final/internvl4b/bcss/nwt}} & \resp{added/rl_final/internvl4b/bcss/acc50nwt} & \underline{\resp{added/rl_final/internvl4b/bcss/point}} \\
\bottomrule
\end{tabular}}
\end{table*}

\begin{figure*}[t]
\centering
\captionsetup{skip=1pt}
\begin{subfigure}[t]{0.36\textwidth}
\raggedright
\noindent{\fontsize{6}{6}\selectfont\textbf{a)}}\par\nointerlineskip\vspace{1pt}
\includegraphics[width=\linewidth]{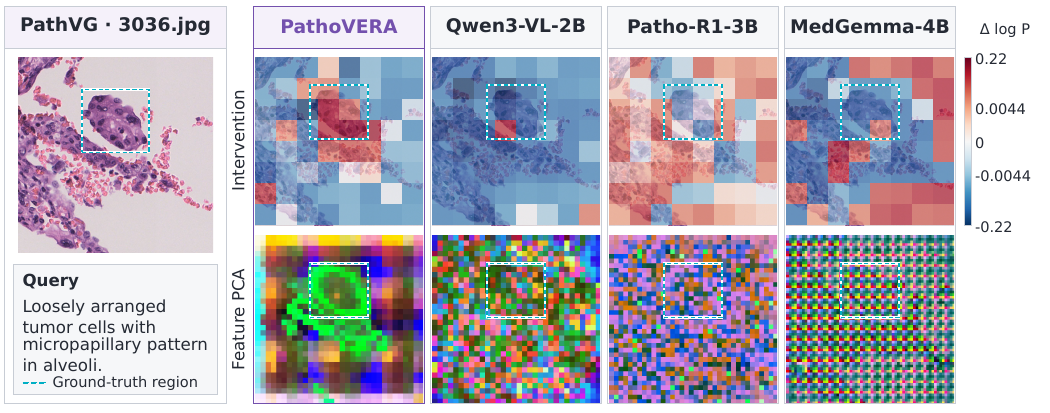}
\phantomsubcaption\label{fig:visual_evidence}
\end{subfigure}\hfill
\begin{subfigure}[t]{0.63\textwidth}
\centering
\raisebox{-\height}{\includegraphics[width=\linewidth,trim=0 3bp 0 0,clip]{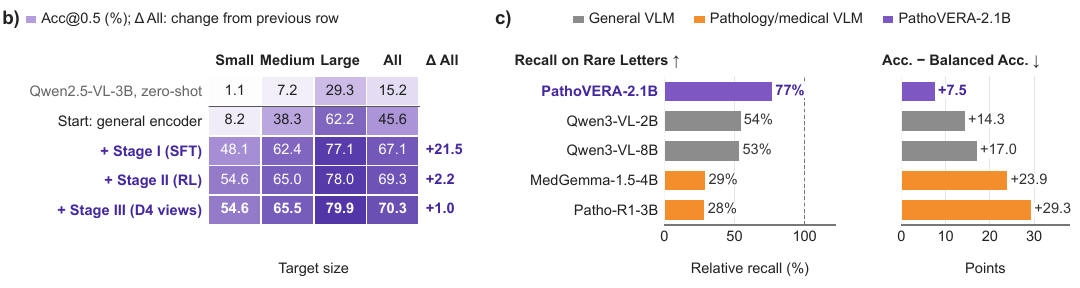}}
\phantomsubcaption\label{fig:insights_grounding}\phantomsubcaption\label{fig:insights_c}
\end{subfigure}
\caption{\textbf{(a) Visual evidence use under regional intervention and feature PCA} on PathVG~\cite{pathvg}. Top: signed change in mean ground-truth coordinate-token log probability under regional blur (red: reduced target support; blue: increased support). Bottom: three-component vision-feature PCA, fitted separately per model. Cyan boxes: ground truth.
\textbf{The gain of \method{} originates in the vision encoder, recovers small structures, and is independent of answer position.}
\textbf{(b)} Stage-wise grounding accuracy across target sizes.
\textbf{(c)} Answer-position sensitivity: rare option recall (left) and the gap between accuracy and balanced accuracy (right).}
\label{fig:combined_evidence}
\end{figure*}

\textbf{Implementation details.}
\method default variant uses a SigLIP2-400M encoder~\cite{siglip2} with a Qwen3-1.7B decoder~\cite{qwen3} (2.1B parameters); similar training also applies to InternVL3.5-4B-Instruct~\cite{internvl35}. Both are
adapted with LoRA~\cite{hu2021lora} (for grounding, the encoder gets the larger rank and the full learning rate). Grounding and question answering are separate models, each trained with Stages~I and II on its own data; the regional diagnostic in Sec.~\ref{sec:visual_evidence} also probes the grounding-trained InternVL model on PathCLS. Stage~I runs 50 epochs on PathVG and 15 on the question-answering
mixture, which includes 20\% medical reasoning traces~\cite{m1}, with AdamW, cosine decay. Stage~II uses GRPO~\cite{grpo} in verl~\cite{verl} with vLLM~\cite{vllm} rollouts (8 responses per
query, KL weight 0.01, learning rate $10^{-6}$). For VQA, the policy reasons in \texttt{<think>} tags before
the option letter and the reward is letter-balanced correctness, with perception queries making up 25\% of the questions. Ablations use the 2.1B model unless specified. Each model trains on a single GPU. We will release the code and models. We have included more implementation details in the appendix.

\subsection{Diagnosing Visual Evidence Use in Pathology VLMs}
\label{sec:visual_evidence}
We examine whether answering pathology questions is accompanied by effective use of the image, first by removing visual content and then by perturbing individual regions.

\noindent\textbf{Substantial accuracy persists without the image.}
On 1,000 seeded PathMMU test questions, we replace each image with a uniform grey input and keep the question and decoding fixed. Patho-R1-3B retains \res{zs/patho-r1-3b/d0/blindacc}\% accuracy (\res{zs/patho-r1-3b/d0/acc}\% with real images; \res{d0/chance}\% chance), i.e.\ \res{zs/patho-r1-3b/d0/blindshare}\% of its original accuracy, and our Stage-I VQA model retains \res{ours/vmed/d0/blindshare}\%. Question--answer supervision alone thus does not remove reliance on non-visual cues.
\begin{figure*}[t]
\centering
\includegraphics[width=0.82\textwidth]{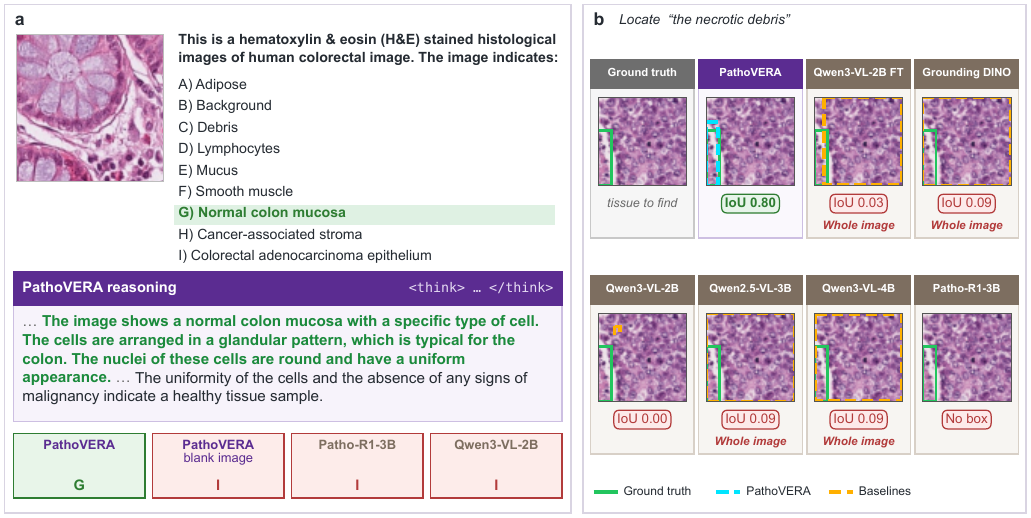}

\caption{\textbf{\method{} answers from the image and boxes the tissue.} \textbf{(a)}~A PathMMU~\cite{pathmmu} question that only \method{} answers correctly, with reasoning grounded in visible image content in green; \textbf{(b)}~On BCSS~\cite{bcss}, the baselines of Table~\ref{tab:main_grounding}, including Qwen3-VL-2B finetuned on PathVG (FT), return the whole image or miss (amber), whereas \method{} (cyan) localizes the referred tissue.}
\label{fig:qual_side}
\end{figure*}

\noindent \textbf{Regional sensitivity: \method concentrates support on the annotated region.}
Figure~\ref{fig:visual_evidence} blurs each cell of an $8\!\times\!8$ grid on PathVG~\cite{pathvg} and measures the change in teacher-forced log probability of the reference box coordinates. In the baselines, effects are weak or spill onto surrounding tissue and background, and spatially smooth PCA features~\cite{pedregosa2011scikit} alone do not establish recognition. For \method, blurring the whole annotated region lowers support for the reference box far more than for any baseline, and its effects stay centered on the target. This is one illustrative case, and individual cells inside the region still vary in sign. Together with the accuracy that persists without images, it shows that answer-level success does not ensure use of task-relevant evidence, and that \method's explicit evidence learning changes this. Full-region controls and a PathCLS diagnostic are in the appendix.

\subsection{Reliable Visual Question Answering for Pathology}
\label{sec:rl_experiment}
In Table~\ref{tab:fixed_encoder_rl} we compare \method with general-purpose, pathology, and medical VLMs on the image-only PathCLS subset, the full test set of Path-MMU, and balanced accuracy when the answer options are reordered.

\noindent \textbf{{\method answers from the image and performs well on challenging settings.}}
On the original evaluation cohort, \method (2.1B) achieves balanced accuracy on PathCLS of \res{ours/r2-perc/pathmmu/pathcls/balacc}\%, \res{dtxt/r2-perc-vs-patho-r1-3b/pathmmu/pathcls/balacc} points above Patho-R1-3B. Such scores can, however, reflect positional preference rather than knowledge, so we re-evaluate every model under six option orders. Under the worst order, \method reaches \res{oo/ours/r2-perc/worst}\% balanced accuracy (\res{oo/ours/r2-perc/mean}\% on average over the six orders), against \res{oo/zs/patho-r1-3b/worst}\% (\res{oo/zs/patho-r1-3b/mean}\%) for Patho-R1-3B. On the added local cohort, InternVL SFT and RL use the same brief-reasoning prompt: RL improves PathMMU balanced accuracy from \resp{added/sft_start/internvl4b/pathmmu/balacc} to \resp{added/rl_final/internvl4b/pathmmu/balacc}\% and macro F1 from \resp{added/sft_start/internvl4b/pathmmu/macrof1} to \resp{added/rl_final/internvl4b/pathmmu/macrof1}\%.
\newline

\noindent{\textbf{Letter bias inflates accuracy but does not explain every lead.}}
To probe letter bias, we compare per-option recall on PathMMU~\cite{pathmmu} for the dominant letters A--D against the rare letters E--P (\figpanel{fig:insights_c}{}) and raw with balanced accuracy. Patho-R1-3B keeps only \res{lb/patho-r1-3b/kept}\% of its A--D recall on E--P questions, against \res{lb/r2-perc/kept}\% for \method, so its raw accuracy is twice its balanced accuracy. Letter bias does not explain every lead: the four caption-derived subsets contain no E--P answers, and Patho-R1-3B's advantage there persists under balanced accuracy. Where rare letters do occur, in PathCLS, \method recalls them far better and leads in accuracy. As in previous experiments, perception-based rewards condition the reward on visual evidence, making \method more reliable for pathology tasks. We also ablate the stages on VQA. Stage~I: adapting the encoder gives \res{best/sq-sft/pathmmu/balacc}\% balanced accuracy on PathMMU, against \res{ours/novis/pathmmu/balacc}\% when it is frozen. Stage~II: the letter-balanced reward and perception queries give \res{ours/r2-perc/pathmmu/balacc}\% balanced accuracy and \res{ours/r2-perc/pathmmu/macrof1}\% macro F1, \res{ours/r2-perc/pathmmu/pathcls/balacc}\% on PathCLS, and \res{oo/ours/r2-perc/worst}\% (\res{oo/ours/r2-perc/mean}\% on average) over six option orders.

\subsection{Localizing Pathology Evidence In and Out of Distribution}
\label{sec:grounding_results}
In Table~\ref{tab:main_grounding}, we evaluate the model's grounding performance on both in-distribution and out-of-distribution data on PathVG and BCSS.\\

\noindent{\textbf{Pathology VLMs cannot localize the regions they describe.}}
Patho-R1-3B localizes almost none of the referred regions (\res{zs/patho-r1-3b/refpath/acc50}\% Acc@0.5), although it answers PathMMU questions well. General VLMs, trained with boxes on natural images, do better but remain low, especially on small targets. These models can name a structure without finding it, which is what a pathologist needs to verify an answer.
\newline

\noindent{\textbf{Out of distribution, \method does not return the whole image as box.}}
BCSS ground-truth boxes are large, diffuse regions, so a whole-image box already overlaps many of them. Grounding DINO and Qwen3-VL-8B return one for \res{bt/zs/gdino/nwt}\% and \res{bt/zs/qwen3-vl-8b/nwt}\% of the expressions, against \res{bt/ours/g1-d4/nwt}\% for \method 2.1B, which still reaches \res{bt/ours/g1-d4/acc50nwt}\% Acc@0.5 when such boxes count as misses. Diffuse classes remain harder than the compact structures of PathVG, and the Fig.~\ref{fig:qual_side}b illustrates the difference: released models return the whole image, \method boxes the tissue. As no out-of-distribution pathology grounding benchmark exists, we derive one from BCSS~\cite{bcss} masks. In each 512 px tile, each of the six tissue classes yields the box of its largest connected region, kept if the class covers 3--70\% of the tile and the box at most 80\%. Expressions follow a fixed template (\eg, ``the tumor region''); targets are automatic, not expert-validated. This conversion is strict: any over- or under-extent of the predicted box lowers IoU, even when it covers the intended tissue. We treat these scores as a conservative estimate of our grounding ability and provide additional qualitative results in the appendix.
\newline

\noindent{\textbf{Each stage of \method improves grounding.}}
\method 2.1B reaches \res{ours/g1-d4/refpath/acc50}\% Acc@0.5 on PathVG, \res{dtxt/g1-d4-vs-qwen2.5-vl-3b/refpath/acc50} points above the strongest general VLM of its size. Stage~I contributes most of this gain: grounding supervision adapts the vision encoder to the evidence a query refers to (\figpanel{fig:insights_grounding}{}). The IoU reward of Stage~II then teaches the decoder where that evidence lies, and test-time view consensus over the eight D4 views (Stage~III) refines the box further, without labels or parameter updates. Each stage has its own benefit: the encoder learns to see the evidence, the decoder to point to it, and consensus corrects the rest, so grounding emerges from perception rather than scale. \\
\label{sec:insights}

\noindent{\textbf{The gain comes from the vision side and lands on small structures.}}
\figpanel{fig:insights_grounding}{} reports Acc@0.5 by target size after each stage. Stage~I contributes most of the gain, and nearly all of it comes from the visual pathway: full-rate encoder training, a higher LoRA rank, more visual tokens, and orientation-consistent augmentation account for \res{share/vision+aug/pct}\% of it, whereas a four times larger decoder adapter changes accuracy by \res{dtxt/abl-dec16/refpath/acc50}. Stage~II improves small targets, and Stage~III refines mostly large ones. Small-target Acc@0.5 rises from \res{abl/g0/refpath/acc50S}\% to \res{ours/g1-d4/refpath/acc50S}\%, far above general VLMs. Grounding is thus limited by the visual representation, which our encoder-side techniques improve.

\section{Conclusion}
\label{sec:conclusion}

We established that visual perception remains a critical bottleneck and a key reason why existing pathology VLMs underperform. Even when they answer correctly, they are unreliable because they often depend on language priors rather than the image. To address this, we propose perception-centric SFT and RL for smaller VLMs, trained on limited pathology data. Our approach achieves stronger qualitative and quantitative results for clinically meaningful pathology downstream tasks. Moreover, our perception-focused evaluation on real-world datasets shows that accuracy and similar metrics can fail to reveal whether a VLM would work reliably in practice.

Our evaluation is limited to patch-level multiple-choice questions and box-level grounding, as public pathology datasets offer little beyond these. Whole-slide reasoning and free-form reports remain unexplored, though we expect our findings to extend to them and treat it as future work. Notably, with improved perception, the language decoder draws on more visual information when making a decision. Our findings also suggest that this training paradigm can make smaller models competitive with larger alternatives. By adapting the vision encoder to localized evidence and rewarding the model for using it, our approach offers a practical route to VLMs that answer from the image, and we hope it serves as a foundation for building more reliable VLMs.

\section*{Acknowledgments}
This work is supported by DAAD programme Konrad Zuse Schools of Excellence in Artificial Intelligence, Munich Center for Machine Learning, both sponsored by the Federal Ministry of Research, Technology, Bavaria California Technology Center (BaCaTeC) under BaCaTeC-F\"orderprojekt Nr.~20 [2026-1], Deutsche Forschungsgemeinschaft (DFG, German Research Foundation) -- 515279324 / SPP 2177, and the German Federal Ministry of Research, Technology and Space (DECIPHER-M, 01KD2420G). Additionally, this work is also supported, in part, by the Natural Sciences and Engineering Research Council of Canada (NSERC) through the Discovery Grant (RGPIN-2022-05316) and Alliance Grant (ALLRP 60263324); the IITP grants (RS-2024-00445087, RS-2025-25464461); the Canada CIFAR AI Chairs program; and the Canada Research Chair program. DML and JAS received funding from HELMHOLTZ IMAGING, a platform of the Helmholtz Information and Data Science Incubator.

\nocite{noroozi2016jigsaw,zheng2024mcq,giou,nwd,wsoleval,zuo2025ttrl,veeling2018rotation}
\nocite{gao2026thinking,song2026pivot,peng2026reground,tang2026sivarl,li2026prpo,lin2026dycorl,jin2026vepo}
\nocite{hu2026ease,liu2026roma,jiang2026srpo,wang2026vgpo,kancheti2026faithful}
\nocite{miao2026prco,li2026pepo,ou2026sayo,rezaei2026cppo,yang2025learning,yu2025saei,tian2025vapo,ding2025vtperceptionr1}
\nocite{tu2025cappo,guo2025copo,yang2025lookback,wang2025vicrit,li2025visionmatters,xia2025visionaryr1,liu2025noisyrollout,zhang2026visually}
\nocite{nielen2026entropy}
\FloatBarrier
{\small
\bibliographystyle{ieeenat_fullname}
\bibliography{references}
}

\clearpage
\onecolumn
\setcounter{figure}{0}
\setcounter{table}{0}
\setcounter{equation}{0}
\renewcommand{\thefigure}{S\arabic{figure}}
\renewcommand{\thetable}{S\arabic{table}}
\renewcommand{\theequation}{S\arabic{equation}}
\renewcommand{\theHfigure}{S\arabic{figure}}
\renewcommand{\theHtable}{S\arabic{table}}
\renewcommand{\theHequation}{S\arabic{equation}}
\makeatletter
\renewcommand\table{\@dblfloat{table}}\renewcommand\endtable{\end@dblfloat}
\renewcommand\figure{\@dblfloat{figure}}\renewcommand\endfigure{\end@dblfloat}
\renewcommand{\dbltopfraction}{0.92}\renewcommand{\dblfloatpagefraction}{0.55}\setcounter{dbltopnumber}{4}
\setlength{\dblfloatsep}{8pt plus 2pt minus 2pt}\setlength{\dbltextfloatsep}{9pt plus 2pt minus 3pt}
\makeatother

\begin{center}
{\Large\bfseries \method: Learning and Using Visual Evidence\\
for Generalizable Pathology Reasoning\par}
\vspace{4pt}
{\large Supplementary Material\par}
\end{center}
\vspace{6pt}

\appendix
\addtocontents{toc}{\protect\setcounter{tocdepth}{2}}
\begingroup
\small
\setlength{\parskip}{0pt}
\tableofcontents
\endgroup
\clearpage
\section{Rationales}
\label{sec:app_rationales}

\textbf{Visual information for Pathology VLM tasks. }Pathology questions about a tissue image require evidence from cellular morphology, the arrangement of cells within tissue and the relationships between a lesion and adjacent structures. Answering these questions requires identifying the relevant findings in the image and using them to support a decision while none of them are solely contained in the question text. Benchmarks nevertheless contain regularities that enable correct answers without examining the relevant tissue, such as unequal answer frequencies, linguistically implausible distractors, and question wording that hints at the answer~\cite{zhang2026contamination,pathbind}. A model can therefore score well without examining the
tissue, so benchmark accuracy alone is insufficient to establish its ability to use case-specific visual evidence for pathological assessment. We therefore treat the image as the explicit focus of both learning and evaluation: we add perception queries whose reward labels are derived from the image itself and therefore cannot be inferred from the question text. We also evaluate models with blank and swapped images in addition to the real ones, which makes the contribution of the image measurable.\\

\noindent \textbf{Training the vision encoder more than the language decoder.}
Pathological assessment depends on fine-grained morphology and its spatial location, and this information must therefore be encoded
in the visual tokens before the decoder can use it. Reinforcement learning of VLMs, despite operating on large amounts of data,
typically keeps the vision encoder frozen and adapts only the language model~\cite{wu2026visual}. Encoders pretrained on natural images, however, lack the
representations that pathology requires and do not transfer well to tasks that depend on such detail~\cite{uni}. Increasing decoder capacity
primarily adds linguistic capacity rather than visual capacity; we therefore place the adaptation on the encoder, where the improvement in grounding originates.\\

\noindent \textbf{Balanced accuracy as the primary metric.}
Answer distributions in benchmarks are seldom balanced, so accuracy favors models that preferentially predict the frequent
answers and can be inflated by answer priors without any use of the image. In a multiple-choice benchmark, the label that a model
outputs is the option letter, and the correct letters are far from uniform: on PathMMU~\cite{pathmmu}, most answers are A--D, while PathCLS uses
letters up to P. We therefore compute balanced accuracy over option letters (Eq.~(\ref{eq:app_balacc})): it averages the recall of
each letter that occurs as a correct answer. Each ground-truth letter contributes equally to the score, regardless of its frequency. Letters are the one
label space shared by all subsets, whereas the tissue classes behind them differ between questions. Balanced accuracy is widely
used for imbalanced evaluation in computational pathology~\cite{vorontsov2026end}; we additionally report macro F1 and accuracy.\\

\noindent \textbf{Orientation consistency in training and at inference.}
The morphological identity of histological structures generally does not depend on their orientation in the image plane~\cite{graham2020dense}. Rotations by multiples of $90^\circ$ and reflections preserve cellular morphology and tissue architecture, providing alternative views of the same visual evidence.
During training, we jointly transform the image, the target box, and image-relative spatial terms in the expression, preserving reference to the same tissue region. This encourages localization based on tissue evidence across orientations and discourages reliance on fixed image positions. At inference, we use this property: a model that perceives the evidence should produce consistent predictions across views, where they should identify the same tissue region. We take the consensus over views to refine the box, without labels or parameter updates.\\

\noindent \textbf{Rewarding perception beyond answer correctness.}
A reward based on correctness alone can reinforce answer priors and a preference for frequent answer positions. We balance the reward across answer letters to remove this incentive, and we add perception queries, whose labels are derived from the image itself and cannot be answered from the text. Together, these terms encourage the decoder to rely on the visual tokens provided by the encoder before producing an
answer. For grounding, we use an overlap-based reward that credits every improvement in localization, which is particularly important for small structures.\\

\noindent \textbf{Evaluation protocols that measure image dependence.}
We use questions that can be answered only from the image to distinguish visual recognition from guessing, and permuted answer options to reveal a preference for particular answer positions~\cite{zheng2024mcq}. We evaluate with blank and swapped images to quantify the portion of a score that does not depend on the image. Finally, we use BCSS~\cite{bcss}, with an organ, institutions and scanners unseen in training, to assess whether grounding generalizes beyond the training distribution.\\

\section{Algorithm}
\label{sec:app_algorithm}
We summarize \method in Algorithm~\ref{alg:pathovera} (Sec.~3 of the main paper): perception SFT (Stage~I), perception-based RL (Stage~II), and test-time inference (Stage~III). We train a separate model for grounding and for VQA, each through Stages~I and~II on its own data, and run the algorithm once per task, branching where they differ.

\begin{algorithm}[t]
\small
\caption{\textbf{\method}}
\label{alg:pathovera}
\textbf{Input:} VLM $p_{\Theta}$ with vision encoder $E_\theta$; task data $\mathcal{D}_{\mathrm{g}}$ (grounding) or $\mathcal{D}_{\mathrm{qa}}$ (VQA);
perception queries $\mathcal{D}_{\mathrm{p}}$ (VQA); dihedral group $\mathcal{G}=D_4$ of the eight views; $G$ rollouts per query (GRPO~\cite{grpo}); KL weight $\beta$ \\
\textbf{Output:} two models, one per task, trained separately with their own data: grounding returns a box $\hat{\mathbf{b}}$, VQA returns an option letter $\hat{y}$
\begin{algorithmic}[1]
\STATE \textit{Stage I: perception SFT} \hfill $\triangleright$ Sec.~3.2
\STATE Encoder LoRA~\cite{hu2021lora} of rank $r_E$, decoder LoRA of rank $r_D<r_E$ (64 vs.\ 4 for grounding, 32 vs.\ 16 for VQA)
\FOR{each minibatch of $\mathcal{D}_{\mathrm{g}}$ or $\mathcal{D}_{\mathrm{qa}}$}
    \STATE \textbf{if} grounding: apply a random $g\in\mathcal{G}$ to $(x,r,\mathbf{b}^{\star})$ and rewrite the spatial words by $\pi_g$ \hfill $\triangleright$ Eq.~(4)
    \STATE $\Theta \gets \Theta-\eta\nabla_{\Theta}\mathcal{L}_{\mathrm{I}}$ on the serialized target $s^{\star}$ (box or answer) \hfill $\triangleright$ Eq.~(3)
\ENDFOR
\STATE \textit{Stage II: perception-based RL}, with $\Theta_{\mathrm{ref}}\gets\Theta$ \hfill $\triangleright$ Sec.~3.3
\FOR{each query $(x,q)$; for VQA, part of the queries are drawn from $\mathcal{D}_{\mathrm{p}}$}
    \STATE Sample $G$ rollouts $\{s_i\}\sim p_{\Theta_{\mathrm{old}}}(\cdot\mid x,q)$
    \IF{grounding}
        \STATE $R_i \gets \mathrm{IoU}(\hat{\mathbf{b}}(s_i),\mathbf{b}^{\star})$, and $0$ without a parsed box \hfill $\triangleright$ Eq.~(6)
    \ELSIF{VQA}
        \STATE $R_i \gets w(\hat{y}(s_i))$ if $s_i$ is well formatted and $\hat{y}(s_i)=y^{\star}$; $-\tfrac14$ if $s_i$ is well formatted and chooses no listed option; $0$ otherwise. For a perception query, $y^{\star}$ is the label computed from the image \hfill $\triangleright$ Eq.~(7)
    \ENDIF
    \STATE \textbf{if} all $R_i$ are equal: drop the group and sample another query
    \STATE $A_i \gets R_i-\bar{R}$; update $\Theta$ with the objective $\mathcal{J}$ \hfill $\triangleright$ Eq.~(5)
\ENDFOR
\STATE \textit{Stage III: test-time inference}, without labels or parameter updates \hfill $\triangleright$ Sec.~3.4
\IF{grounding}
    \STATE $\hat{\mathbf{b}}_g \gets g^{-1}\!\cdot\hat{\mathbf{b}}(g\cdot x,\pi_g(r))$ for every $g\in\mathcal{G}$
    \STATE \textbf{return} the medoid $\hat{\mathbf{b}}=\arg\max_{\hat{\mathbf{b}}_g}\frac{1}{|\mathcal{G}|-1}\sum_{g'\neq g}\mathrm{IoU}(\hat{\mathbf{b}}_g,\hat{\mathbf{b}}_{g'})$
\ELSIF{VQA}
    \STATE Generate the reasoning in \texttt{<think>}$\ldots$\texttt{</think>}; \textbf{return} the option letter after \texttt{</think>}
\ENDIF
\end{algorithmic}
\end{algorithm}

\section{Training Data and Stages}
\label{sec:appendix_data}
In Fig.~2 of the main paper we show how each stage of \method{} trains perception (Sec.~3) and on which data (Sec.~4.1). In Stage~I, we teach the model where the evidence is: we train the vision encoder, connector and decoder to output the box for a referring expression from PathVG~\cite{pathvg} (grounding) or the answer to a pathology question (VQA). In Stage~II, we teach it to use that evidence with GRPO. For grounding, the reward is the IoU of the predicted box with the target box (Eq.~(6)). For VQA, a well-formatted response receives the letter weight $w(\ell)$ of Eq.~(7) if its option is correct, $-\tfrac14$ if it chooses no listed option, and $0$ otherwise; in addition, 25\% of the training questions are perception queries whose labels we compute from the image (Sec.~3.3). In Stage~III, we check the evidence at inference time across views of the tissue, without labels or parameter updates.

Together, these stages add three perception signals: box supervision of the encoder, a reward on the predicted region, and a cross-view check. The training strategy follows the same principle. In Stage~I, we adapt the vision encoder with LoRA~\cite{hu2021lora} at a higher rank than the decoder (rank 64 vs.\ 4 for grounding, trained at the full learning rate with image and expression augmentation; rank 32 vs.\ 16 for VQA), so that most of the update goes to perception. In Stage~II, we train all parameters with GRPO on the rewards above.

\section{Experimental Details}
\subsection{Datasets}
\label{sec:app_datasets}
We give the dataset details here.
\emph{Question answering.} We merge PathInstruct~\cite{pathinstruct} and Quilt-LLaVA-Instruct-107K~\cite{quiltllava} after removing exact duplicates and every record that overlaps PathMMU~\cite{pathmmu}. We split Scale-VQA~\cite{scalevqa} by patient (3,230/450/1,005); each question becomes one 2$\times$2 composite with the 10$\times$ view at the top left, the 40$\times$ view at the top right and the 200$\times$ view at the bottom left; the bottom-right cell is white, as is the cell of a magnification that a question does not provide. No image is shared with PathMMU. We never train on PathMMU and never use its test set for any choice.
\emph{Grounding.} We use the PathVG~\cite{pathvg} test set, with 1,342 expressions at 40$\times$ and 1,706 at 20$\times$ (3,048 in total), and the BCSS~\cite{bcss} test set, with 946 expressions at 40$\times$ and 378 at 20$\times$ on 512-px tiles, split by case. Each BCSS target is the box of the largest connected region of a tissue class; we keep it only when the tile lies at least 90\% inside the annotated region of interest, the class covers 3--70\% of the tile, its largest region holds at least 75\% of the class and 2\% of the tile, and the box covers at most 80\% of the tile; the expressions follow six templates (tumor, stroma, lymphocytic infiltrate, necrosis, adipose tissue, blood vessel).

\emph{PathMMU~\cite{pathmmu} subsets.} The five subsets differ in how much the question text reveals. PathCLS questions are fixed templates over tissue-classification
datasets whose options are the tissue classes, so they can be answered only from the image; we therefore report PathCLS separately in the tables and use it to measure how much of a score depends on the image. The PubMed, SocialPath, educational-content and atlas subsets pair an image with a caption-like
question, and part of their answers can be reached from the wording, which a blank image makes visible (Sec.~\ref{sec:appendix_diag}).

\emph{Perception queries.} We build the queries of Stage~II (Sec.~3.3 of the main paper) from 512-px PathVG~\cite{pathvg} training tiles, never from test tiles, and compute each label from the image. There are five types, each shown as one image of 336-px panels: \emph{rotation}, where the right panel is the left one unchanged, rotated by $90^{\circ}$ or $180^{\circ}$, or mirrored; \emph{zoom}, where the right panel is a magnified crop from one quarter of the left panel and the model names the quarter; \emph{nuclear density} and \emph{stain}, where two crops from different tiles are compared by their mean hematoxylin or eosin optical density over tissue pixels after color deconvolution with the standard H\&E stain matrix; and \emph{crop matching}, where one of four labeled crops is cut from the large tile above them and the other three from three other randomly drawn training tiles. To avoid ambiguous labels, we keep a density pair only if the larger mean exceeds the smaller one by at least 35\% (hematoxylin) or 30\% (eosin), and we reject crops with less than 60\% tissue. For the default model, the 1,785 queries (357 per type) make up 25\% of the 7,139 Stage~II training questions and are mixed into the curriculum order of the other questions.

\subsection{Implementation Details}
\label{sec:app_impl}
We provide the settings beyond those of Sec.~4 of the main paper. Each run uses one 80\,GB GPU, and we evaluate with vLLM~\cite{vllm} in bf16 with greedy decoding.
\emph{Stage I, grounding:} we use vision LoRA~\cite{hu2021lora} of rank 64 at the full learning rate, 1,024 visual tokens, decoder LoRA of rank 4 on the query
and value projections, AdamW with learning rate $3\cdot10^{-4}$ and cosine decay to 0.1$\times$, weight decay 0.01, batch 32, a two-epoch connector-only warm-up and 50 epochs; we keep the last epoch.
\emph{Stage I, question answering:} we use vision LoRA~\cite{hu2021lora} of rank 32 at 0.1$\times$ the learning rate, 256 visual tokens, decoder LoRA of rank 16
on the attention and MLP projections, and add medical reasoning traces from m23k~\cite{m1}.
\emph{Stage II:} we use GRPO~\cite{grpo} in verl~\cite{verl} with eight rollouts per query at temperature 1.0, learning rate $10^{-6}$, KL weight $\beta=0.01$ (low-variance KL estimator), asymmetric clipping with $\epsilon_{\text{low}}=0.2$ and $\epsilon_{\text{high}}=0.28$, advantages $R_i-\bar R$ without division by the standard deviation, and a loss averaged over all response tokens of the batch. Groups with equal rewards have zero advantage; we drop them from both the policy and the KL term and sample new queries. Grounding uses batch 64,  question answering uses batch 32. The question-answering reward reads the option after a closed \texttt{<think>} block of at least five words, with a thinking budget of 400 words, and the letter frequencies $m_k$ of Eq.~(7) are an exponential moving average with decay 0.995, starting from a uniform distribution.

\emph{Baselines:} we prompt every public model zero-shot through its own chat template with the same task instruction, and reasoning models such as Patho-R1~\cite{pathor1} with their provided reasoning prompt. For question answering, all models are scored by the same letter parser; an unparseable answer is wrong. For grounding, we take the first box of the reply and read it in four coordinate conventions (normalized to 1,000, normalized to 1, pixels of the resized input, original pixels); for each model we keep the convention with the highest mIoU on 200 PathVG~\cite{pathvg} validation expressions, so no baseline is penalized for its coordinate format.
\emph{Seeds:}
We trained each configuration for a single run with a fixed random seed (42), and use greedy decoding for deterministic evaluation. As a result, we did not report error bars across multiple training runs.

\subsection{Metrics}
\label{sec:app_metrics}
In this section, we detail the metrics used in the main paper.
\paragraph{Question answering.} For $N$ questions with ground-truth option letters $y_i$ and parsed answers $\hat y_i$ (an unparseable answer is wrong), and
$\mathcal{L}$ the letters that occur as ground truth, balanced accuracy is the mean recall over letters,
\begin{equation}
\mathrm{BalAcc}=\frac{1}{|\mathcal{L}|}\sum_{l\in\mathcal{L}}\frac{\sum_i \mathbf{1}[y_i=l,\ \hat y_i=l]}{\sum_i \mathbf{1}[y_i=l]},\qquad
\mathrm{F1}_l=\frac{2P_lR_l}{P_l+R_l},
\label{eq:app_balacc}
\end{equation}
and macro F1 averages $\mathrm{F1}_l$ over letters that occur as ground truth or prediction; an unparseable answer counts as a miss for its ground-truth letter and never a false positive. We score each model under six option orders: original, reversed, three cyclic rotations, and one fixed random shuffle. Questions whose options reference other options (\eg ``both A and B'') keep their original order. Worst and Mean are the minimum and mean $\mathrm{BalAcc}$ over the six orders.
\paragraph{Grounding.} With predicted box $\hat{\mathbf{b}}_i$ (the first box of the answer; $0$ if none is parsed) and target $\mathbf{b}_i^{\star}$,
\begin{equation}
\mathrm{Acc@}0.5=\frac{1}{N}\sum_i \mathbf{1}\big[\mathrm{IoU}(\hat{\mathbf{b}}_i,\mathbf{b}_i^{\star})\ge0.5\big],
\end{equation}
over all expressions (All) and by target size, in COCO area bins at 512\,px (small $\leq$32$^2$, medium 32$^2$--96$^2$, large $>$96$^2$); Avg.\ is the mean of the three bins, and mIoU the mean IoU. We use the threshold 0.5 at both magnifications so that 40$\times$ and 20$\times$ are scored alike.
\paragraph{BCSS~\cite{bcss} grounding dataset.} We call a box \emph{whole-image} if it covers at least 80\% of the tile, and Acc@0.5 counts such boxes as misses. Pointing accuracy is the share of
expressions whose box center lies inside the asked tissue.

\paragraph{Image-dependence controls.} A blank image is a uniform gray image (RGB 200, 200, 200) of the original size. A swapped image comes from another PathMMU test question: we shuffle the questions once with a fixed seed and give each question the image of the next one, so no question keeps its own image and every image is used once. The prompt, options, and greedy decoding are unchanged, and all models see the same blank and swapped images.

\subsection{Efficiency}
\label{sec:app_efficiency}
\method is efficient in data, model size and compute, and each task trains on a single GPU. We train question answering on \res{data/ours-vqa} public samples and grounding on 24,757 images from PathVG~\cite{pathvg}, whereas some of the public pathology VLMs are trained on millions of image--text pairs. The default model has 2.1B parameters (a SigLIP2~\cite{siglip2} encoder and a 1.7B Qwen3~\cite{qwen3} decoder). On a single 80\,GB GPU (A100 or H100), question answering trains in about 29~hours and grounding in about 34~hours, and inference is fast: about 9~minutes for the full PathMMU~\cite{pathmmu} test and about 4~minutes for the PathVG test. The code and trained models will be publicly released.

\section{Ablations and Failure Analysis}
\label{sec:appendix_figures_sec}
\subsection{Image Dependence and Grounding Behavior}
\label{sec:appendix_figures}

\begin{figure*}[!tbp]
\centering
\includegraphics[width=\textwidth]{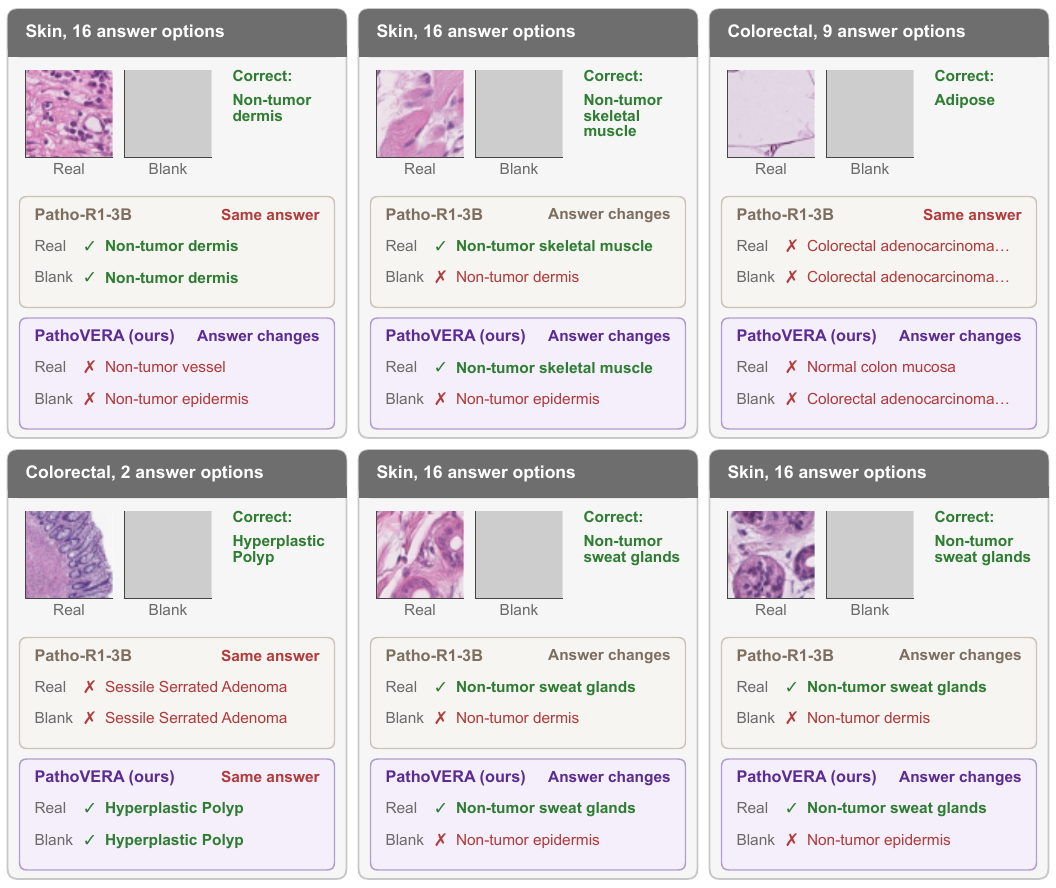}
\caption{\textbf{\method changes its answer when the image is blank; a pathology VLM often repeats it.} The same six PathCLS~\cite{pathmmu} questions asked with the real and with a blank image (the first six of a seeded pool). Both models fall back on one class for skin tissue.}
\label{fig:blank_cards}
\end{figure*}

In Fig.~\ref{fig:blank_cards}, we ask six PathCLS~\cite{pathmmu} questions, whose answers have to come from the image, once with the real image and once with a blank one, as in Fig.~1 of the main paper. \method usually changes its answer when the image is blank, whereas Patho-R1-3B~\cite{pathor1} often repeats it.

\subsection{Benefits of Using Visual Evidence}
\label{sec:app_visual_benefit}
\begin{figure*}[!tbp]
\centering
\includegraphics[width=\textwidth]{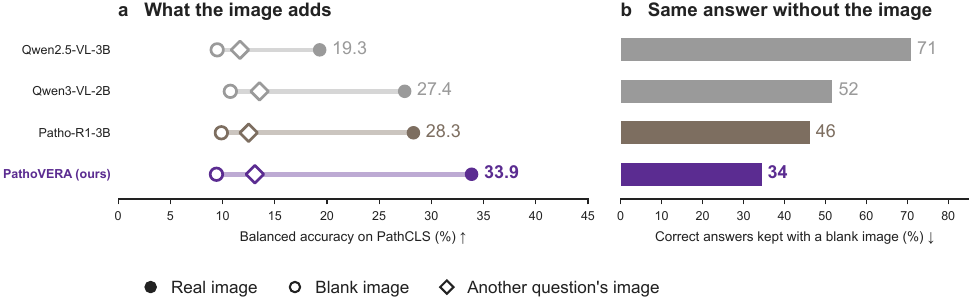}
\caption{\textbf{Impact of using an image compared to without an image on PathCLS~\cite{pathmmu} questions.} A fixed sample of 600 PathCLS test questions; \method is the final model of Table~1. (a) Balanced accuracy with the real, a blank and another question's image. (b) Share of the correct real-image answers that stay the same with a blank image: \res{fig1/patho-r1-3b/correctkept}\% for a pathology VLM and \res{fig1/r2-perc/correctkept}\% for \method.}
\label{fig:blank_models}
\end{figure*}

We train \method so that its answers cannot be inferred from the question text. We therefore ask a fixed sample of 600 PathCLS~\cite{pathmmu} test questions,
which only ask which tissue class an image shows, with the real image, with a blank one and with the image of another question, and compare the final \method model of Table~1 with three models of similar size. Because this is a sample and each model uses its own prompt (Sec.~\ref{sec:app_impl}), the real-image values differ from the full PathCLS column of Table~1. Without the real image, all
models fall to a similar low level, so what matters is how much the image adds (Fig.~\ref{fig:blank_models}a).

It adds the most for \method, \res{fig1/r2-perc/gain} points of balanced accuracy, the value of Fig.~1c of the main paper, against \res{fig1/patho-r1-3b/gain} for Patho-R1-3B~\cite{pathor1}
and \res{fig1/qwen3-vl-2b/gain} for Qwen3-VL-2B~\cite{qwen3vl}. The same holds for the answers themselves: with a blank image, fewer of the correct answers of \method stay unchanged than of the baselines (Fig.~\ref{fig:blank_models}b),
which means that more of its correct answers depend on the image. The test covers one task, but the full PathMMU~\cite{pathmmu} test points the same way (Sec.~\ref{sec:appendix_diag}).

\subsection{Rewards and Perception Queries}
\label{sec:app_reward_figs}
\begin{figure*}[!tbp]
\centering
\includegraphics[width=0.92\textwidth]{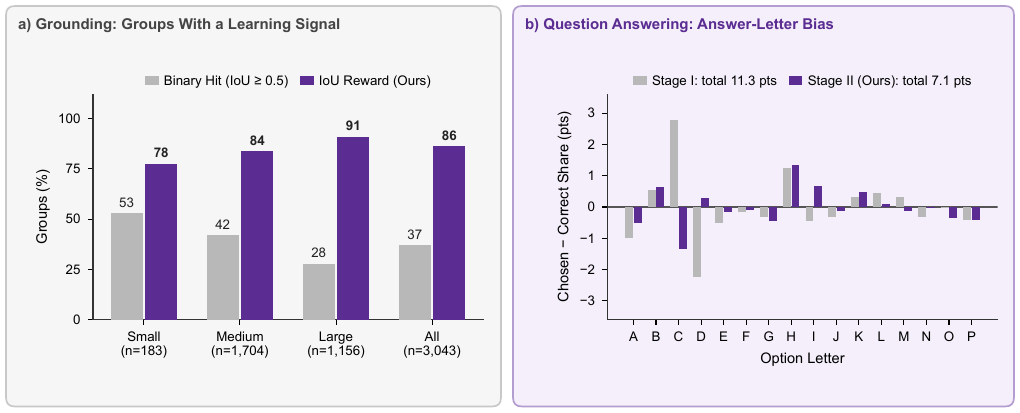}
\caption{\textbf{The Stage~II rewards give GRPO a learning signal where a binary reward gives none.} (a)~Share of groups of eight predictions whose reward varies, by target size, for a binary hit (IoU~$\geq$~0.5) and the IoU reward of Eq.~(6); the eight D4 views of the Stage~I model stand in for sampled rollouts. We use 3,043 of the 3,048 PathVG test expressions; the other 5 contain words such as `above' that we do not rotate (Sec.~\ref{sec:app_datasets}). (b)~Share of answers per option letter minus its correct share on PathMMU~\cite{pathmmu}: the letter-balanced reward of Eq.~(7) brings the chosen shares closer to the correct ones.}
\label{fig:reward_signal}
\end{figure*}
\begin{figure*}[!tbp]
\centering
\includegraphics[width=\textwidth]{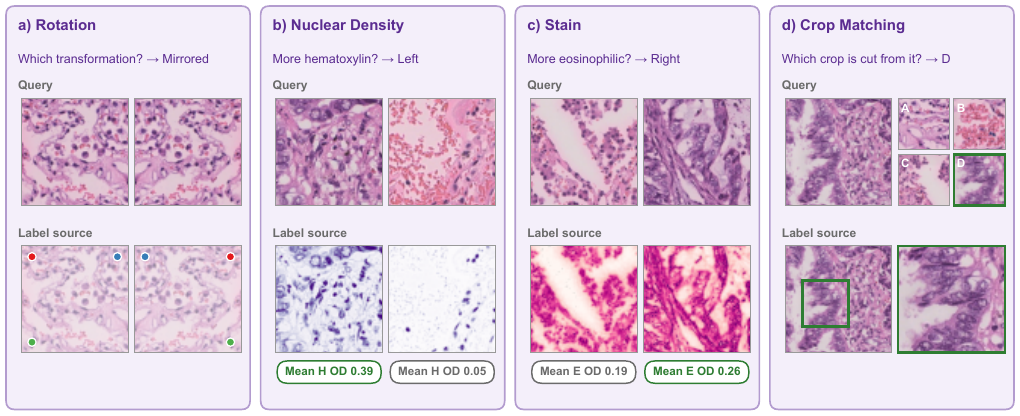}
\caption{\textbf{Perception rewards are labeled from the image, not from the question.} Top: one query from several types as the policy sees it. Bottom: the image content the label is computed from (marker positions, hematoxylin (H) and eosin (E) optical density, location of the correct crop). Green: correct answer. PathVG~\cite{pathvg} tiles.}
\label{fig:perception_queries}
\end{figure*}
\begin{figure*}[!tbp]
\centering
\includegraphics[width=0.62\textwidth]{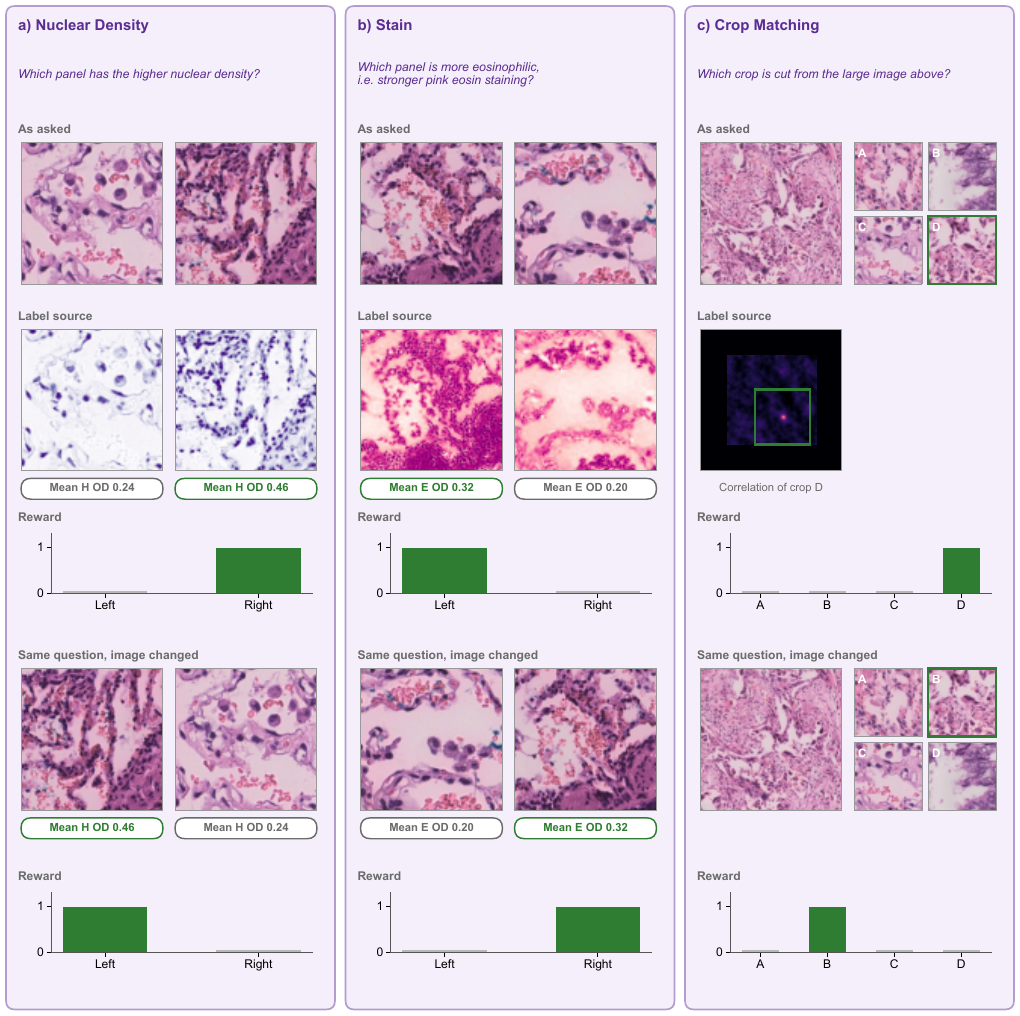}
\caption{\textbf{Changing the image changes the rewarded option.} Three of the five perception queries (Sec.~\ref{sec:app_datasets}), built from PathVG~\cite{pathvg} tiles, shown as asked (top) and after swapping the two panels or moving the correct crop to another letter (bottom); the question text is unchanged. Green marks the option that the Stage~II reward accepts, computed from the image. H/E OD: mean hematoxylin/eosin optical density over tissue pixels.}

\label{fig:perception_insight}
\end{figure*}
\begin{figure*}[!tbp]
\centering
\includegraphics[width=0.78\textwidth]{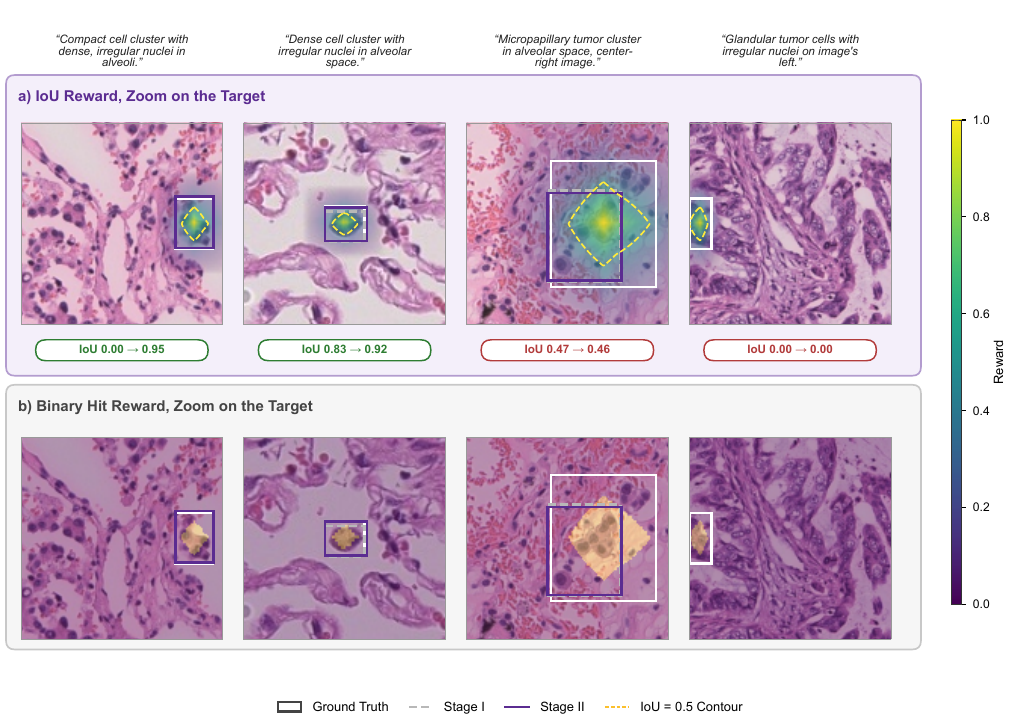}
\caption{\textbf{The IoU reward increases as a box approaches the target, whereas a binary hit reward stays zero below IoU~0.5.} Reward of Eq.~(6) for a target-sized box centered at each position: (a)~IoU reward, zoomed on the target, with the IoU~=~0.5 contour; (b)~binary hit reward, zero outside that contour. White: target; gray dashed: Stage~I; purple: Stage~II (single view). Numbers: IoU of Stage~I $\rightarrow$ Stage~II. PathVG~\cite{pathvg} test.}
\label{fig:reward_landscape}
\end{figure*}

\emph{Grounding.} Stage~II (perception-based RL) updates the policy only on groups of responses whose rewards differ. We measure this on groups of eight predictions for the same expression, with the eight D4 views of
the Stage~I model standing in for sampled responses: the reward varies within \res{rs/all/hit}\% of the groups for a binary hit at IoU~0.5, against \res{rs/all/iou}\% for the IoU reward of Eq.~(6), and the IoU reward gives more such groups at every target size (Fig.~\ref{fig:reward_signal}a); overlap rewards of this kind are also used for grounding in general-domain VLMs~\cite{vlmr1,visualrft}. We show why in Fig.~\ref{fig:reward_landscape}: the IoU reward grows as a box moves towards the target, whereas a binary hit is zero outside the region where IoU~$\geq$~0.5.

\emph{Question answering.} We find that the letter-balanced reward of Eq.~(7) brings the share of answers per option letter closer to the share of correct answers on PathMMU~\cite{pathmmu} (Fig.~\ref{fig:reward_signal}b). We compute the labels of the five verifiable perception queries (rotation, zoom, nuclear density, stain and crop matching; Sec.~\ref{sec:app_datasets}) from the image itself: from the applied transformation, the quarter that was magnified, the hematoxylin or eosin optical density, or the location of the correct crop (Fig.~\ref{fig:perception_queries}). When only the image changes and the question stays word for word the same, the rewarded option changes with it (Fig.~\ref{fig:perception_insight}).

\section{Decoder Capacity and Additional Experiments}
\label{sec:appendix_nice}
\paragraph{A larger decoder does not replace a better encoder.}
\label{sec:decoder_size}
\begin{figure*}[!tbp]
\centering
\includegraphics[width=0.92\textwidth]{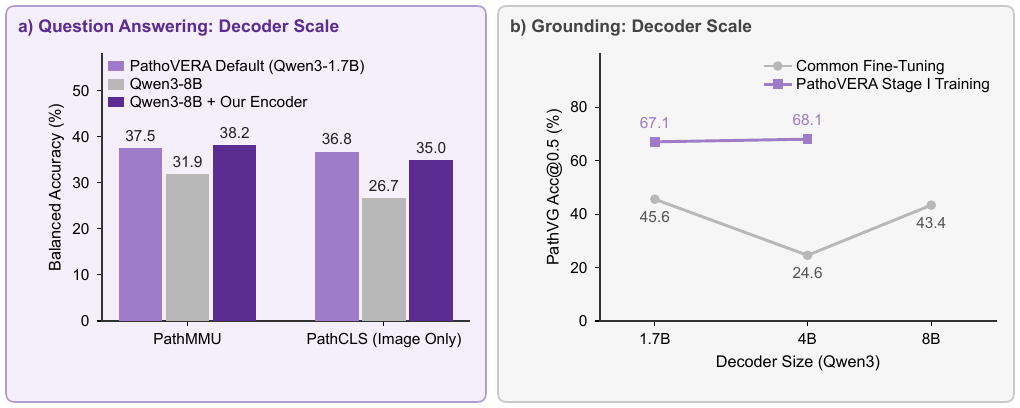}
\caption{\textbf{A larger decoder adds language, not vision.} (a)~For VQA, with SFT, an 8B decoder scores below the default 1.7B decoder of \method on PathMMU~\cite{pathmmu} and PathCLS unless it starts from our adapted encoder. (b) For grounding, PathVG~\cite{pathvg} Acc@0.5 against decoder size: common fine-tuning (vision LoRA~\cite{hu2021lora} rank 32, 256 tokens) against the Stage~I training of \method (rank 64, 1,024 tokens). }
\label{fig:decoder_size}
\end{figure*}

We first ask whether a larger language decoder can make up for a weaker visual representation. Keeping our Stage~I SFT method, we replace the default Qwen3-1.7B decoder of \method with Qwen3-8B (Fig.~\ref{fig:decoder_size}a). Balanced accuracy drops by \res{dabs/decb-size/pathmmu/balacc} points on PathMMU~\cite{pathmmu} and by \res{dabs/decb-size/pathmmu/pathcls/balacc} on PathCLS, and lower learning rates do not recover the loss. Once we start the 8B decoder from our adapted encoder, however, it matches the default model (\res{decb/q8b-enc/pathmmu/balacc}\% vs.\ \res{decb/q17b/pathmmu/balacc}\%). Grounding shows the same pattern (Fig.~\ref{fig:decoder_size}b): with standard fine-tuning of the vision encoder, the 8B decoder stays below the 1.7B one (\res{decg/g0-8b/refpath/acc50}\% vs.\ \res{decg/g0-1.7b/refpath/acc50}\% Acc@0.5), whereas our Stage~I training lifts the 1.7B decoder to \res{decg/vr-1.7b/refpath/acc50}\%. A larger decoder thus helps only where language can infer the answer; in pathology, the visual evidence has to come from the encoder.

We then trace where this Stage~I gain of \res{share/total/pts} points comes from (Sec.~4.4 and Fig.~1c of the main paper). Most of it lies on the vision side: training the encoder at the full learning rate adds \res{dabs/abl-vlr/refpath/acc50} points (to \res{abl/g1-vlr/refpath/acc50}\%), a higher encoder LoRA rank \res{dabs/abl-vis/refpath/acc50}, and more visual tokens \res{dabs/abl-vr-vs-vis/refpath/acc50}. Together these give \res{share/vision/pct}\% of the gain, and \res{share/vision+aug/pct}\% with orientation-consistent augmentation (\res{dtxt/abl-d4/refpath/acc50}); a longer schedule accounts for the rest. By contrast, a four times larger decoder adapter changes accuracy by only \res{dtxt/abl-dec16/refpath/acc50} points (\res{abl/g2-dec16/refpath/acc50}\%).

\section{Visual-Evidence Diagnostics}
\label{sec:app_visual_evidence}

In this section, we provide additional diagnostics for whether models localize the evidence correctly.

\subsection{Additional Insights into PathoVERA}
\label{sec:app_prediction_examples}
The main paper shows a VQA response from \method and a BCSS~\cite{bcss} box comparison (Fig.~4), plus a regional intervention on one PathVG~\cite{pathvg} case (Fig.~3a). The additional figures below show how \method and the baselines perceive the image:
\begin{itemize}\setlength{\itemsep}{0pt}
\item Figs.~\ref{fig:blank_cards} and~\ref{fig:blank_models}: answers with a real and a blank image on PathCLS~\cite{pathmmu} (Sec.~\ref{sec:appendix_figures_sec});
\item Figs.~\ref{fig:reward_signal}--\ref{fig:reward_landscape}: what the Stage~II rewards and perception queries are computed from (Sec.~\ref{sec:app_reward_figs});
\item Figs.~\ref{fig:qual_vqa_cases} and~\ref{fig:qual_ground_cases}: question-answering and grounding cases next to the baselines of Tables~1 and~2 (Sec.~\ref{sec:appendix_qual});
\item Figs.~\ref{fig:suppv6_causal01}--\ref{fig:suppv6_causal05}: regional intervention and feature PCA on PathVG and PathCLS, with the protocol and full-region controls in Sec.~\ref{sec:app_regional_diagnostics_v6};
\item Figs.~\ref{fig:suppv6_prediction01}--\ref{fig:suppv6_comparison03}: paired PathCLS answers and PathVG boxes of \method and the baselines;
\item Fig.~\ref{fig:ground_think}: grounding with thinking text (Sec.~\ref{sec:app_think_ground}).
\end{itemize}

\subsection{Image-Removal Protocol}
\label{sec:appendix_diag}

A VLM that reads the tissue should see its score drop substantially when the image is removed. We therefore evaluate every model on all PathMMU~\cite{pathmmu} test questions and on the image-only PathCLS subset, once with the real image and once with a uniform gray image of the same size, keeping the prompt and greedy decoding unchanged. We report plain accuracy on PathMMU, since the share of questions still answered correctly without the image reveals answer priors, and balanced accuracy on the PathCLS questions, as in Table~1.

We compare Patho-R1-3B and PathoVERA here: both lose accuracy, but not in the same way. Patho-R1-3B~\cite{pathor1} still answers many questions correctly without seeing anything: \res{lp/zs/patho-r1-3b/blank/acc}\% on PathMMU~\cite{pathmmu} vs.\ \res{lp/zs/patho-r1-3b/real/acc}\% with the real image (chance is \res{lp/chance}\%), and \res{lp/zs/patho-r1-3b/kept}\% of its correct answers are unchanged. \method starts lower but depends more on the image: its accuracy drops from \res{lp/ours/r2-perc/real/acc}\% to \res{lp/ours/r2-perc/blank/acc}\%, and only \res{lp/ours/r2-perc/kept}\% of its correct answers are unchanged. On PathCLS, where the image is the only evidence, the balanced accuracy of \method falls from \res{ours/r2-perc/pathmmu/pathcls/balacc}\% to \res{lp/ours/r2-perc/blank/clsbal}\%, matching Patho-R1-3B without the image (\res{lp/zs/patho-r1-3b/blank/clsbal}\%), so its advantage on this subset comes from the image. Thus, the score of \method rests on the tissue it sees, a property that benchmark accuracy alone cannot show and that matters most when the image is the only evidence.

\subsection{Regional Intervention and Visual Feature PCA}
\label{sec:app_regional_diagnostics_v6}

\paragraph{Purpose and experimental setting.}
In the case studies of Figs.~\ref{fig:suppv6_causal01}--\ref{fig:suppv6_causal05}, we examine two complementary questions: which image regions affect support for a task-specific reference response, and how visual features vary across the image. We use held-out PathVG~\cite{pathvg} grounding examples and PathCLS questions from PathMMU~\cite{pathmmu}. For all of the case studies in this section, we used InternVL3.5-4B-Instruct~\cite{internvl35} as the backbone for our \method, distinct from the 2.1B model used elsewhere in the paper. For comparison, we use the public Qwen3-VL-2B-Instruct~\cite{qwen3vl}, Patho-R1-3B~\cite{pathor1}, and MedGemma-4B-it~\cite{medgemma} VLMs, which we prompt without demonstrations or further task-specific training.

\paragraph{Regional causal intervention.}
We divide the original image $x$ into an $8\times8$ grid and intervene on one cell $r$ at a time. We replace its pixels by the corresponding region of a globally Gaussian-blurred copy of the image, with blur radius $0.06\max(H,W)$; the question and all other pixels remain fixed. For a reference response $y^*$, we compute
\begin{align}
 s(x,q,y^*) &= \frac{1}{|y^*|}\sum_{t=1}^{|y^*|}
 \log p(y_t^*\mid x,q,y_{<t}^*),\label{eq:app_reference_score}\\
 \Delta_r &= s(x,q,y^*)-s(x^{\mathrm{blur}(r)},q,y^*).
 \label{eq:app_regional_effect}
\end{align}
The target is the annotated box serialized as a fenced, nested JSON coordinate list in the requested $0$--$1000$ system for PathVG~\cite{pathvg}, and the correct option letter for PathCLS~\cite{pathmmu}. Scores are teacher-forced mean token log probabilities, excluding EOS. All models receive a common direct task instruction through their native chat templates. The spatial diagnostic uses one whole-image $448\times448$ tile for InternVL, a native patch-aligned resize bounded near 512 pixels for Qwen3-VL~\cite{qwen3vl} and Patho-R1~\cite{pathor1}, and a $896\times896$ image for MedGemma~\cite{medgemma} without pan-and-scan.

\paragraph{Reading the intervention maps.} For each dataset example, each map displays the intervention change $\Delta_r$, wherein red means that blurring the cell reduces support for the reference response while blue means that it increases support. A cyan dashed box marks the PathVG~\cite{pathvg} ground-truth region; PathCLS~\cite{pathmmu} has no region annotation. A signed symmetric-log color scale is shared across models within each example, with its numerical range shown alongside the maps. Mean-RGB cell replacements, whole-image and whole-GT-region replacements, gray-image and text-only controls, and repeated/no-op inputs provide additional checks. The no-op effects are numerically zero within $10^{-5}$ nats/token.

\paragraph{Full-region controls.} Table~\ref{tab:app_region_controls} gives the controls for the PathVG~\cite{pathvg} case of Fig.~3a of the main paper and for PathCLS~\cite{pathmmu} question 308 (Fig.~\ref{fig:suppv6_causal05}), in the sign convention of Eq.~(\ref{eq:app_regional_effect}): a positive value means that the intervention lowers support for the reference response. On PathVG, blurring the whole annotated region lowers the support of \method for the reference box by \res{rc/ours4b/pathvg/gtblur} nats/token, and replacing it by its mean color by \res{rc/ours4b/pathvg/gtmean}, whereas the support of the three baselines barely changes. On the PathCLS case, the reference letter has low support for \method (the grounding model of this 4B study was not trained for question answering), and removing the image raises it; this case therefore does not show better VQA behavior, and we use the image-removal test of Sec.~\ref{sec:appendix_diag} for that.

\begin{table}[!htbp]
\centering

\caption{\textbf{Full-region controls for the regional intervention.} We report the clean minus intervened mean token log probability of the reference response (nats/token); positive values mean the intervention lowers the model's support for the response. Results are for the PathVG~\cite{pathvg} case in Fig.~3a of the main paper and one PathCLS~\cite{pathmmu} case. GT is the annotated target region, and -- marks entries not defined for PathCLS.}
\label{tab:app_region_controls}
\footnotesize
\setlength{\tabcolsep}{5pt}
\begin{tabular}{@{}llccccc@{}}
\toprule
\textbf{Case} & \textbf{Model} & \textbf{GT blur} & \textbf{GT mean color} & \textbf{Whole-image blur} & \textbf{Gray image} & \textbf{Text only} \\
\midrule
PathVG~\cite{pathvg} & Qwen3-VL-2B~\cite{qwen3vl} & \res{rc/qwen3-vl-2b/pathvg/gtblur} & \res{rc/qwen3-vl-2b/pathvg/gtmean} & \res{rc/qwen3-vl-2b/pathvg/wholeblur} & \res{rc/qwen3-vl-2b/pathvg/gray} & \res{rc/qwen3-vl-2b/pathvg/textonly} \\
 & Patho-R1-3B~\cite{pathor1} & \res{rc/patho-r1-3b/pathvg/gtblur} & \res{rc/patho-r1-3b/pathvg/gtmean} & \res{rc/patho-r1-3b/pathvg/wholeblur} & \res{rc/patho-r1-3b/pathvg/gray} & \res{rc/patho-r1-3b/pathvg/textonly} \\
 & MedGemma-4B~\cite{medgemma} & \res{rc/medgemma-4b/pathvg/gtblur} & \res{rc/medgemma-4b/pathvg/gtmean} & \res{rc/medgemma-4b/pathvg/wholeblur} & \res{rc/medgemma-4b/pathvg/gray} & \res{rc/medgemma-4b/pathvg/textonly} \\
\rowcolor{oursrow} & \method (4B) & \textbf{\res{rc/ours4b/pathvg/gtblur}} & \textbf{\res{rc/ours4b/pathvg/gtmean}} & \res{rc/ours4b/pathvg/wholeblur} & \res{rc/ours4b/pathvg/gray} & \res{rc/ours4b/pathvg/textonly} \\
\midrule
PathCLS~\cite{pathmmu} & Qwen3-VL-2B & -- & -- & \res{rc/qwen3-vl-2b/pathcls/wholeblur} & \res{rc/qwen3-vl-2b/pathcls/gray} & \res{rc/qwen3-vl-2b/pathcls/textonly} \\
 & Patho-R1-3B & -- & -- & \res{rc/patho-r1-3b/pathcls/wholeblur} & \res{rc/patho-r1-3b/pathcls/gray} & \res{rc/patho-r1-3b/pathcls/textonly} \\
 & MedGemma-4B & -- & -- & \res{rc/medgemma-4b/pathcls/wholeblur} & \res{rc/medgemma-4b/pathcls/gray} & \res{rc/medgemma-4b/pathcls/textonly} \\
\rowcolor{oursrow} & \method (4B) & -- & -- & \res{rc/ours4b/pathcls/wholeblur} & \res{rc/ours4b/pathcls/gray} & \res{rc/ours4b/pathcls/textonly} \\
\bottomrule
\end{tabular}
\end{table}
 Cell effects need not add to the effect of removing an entire region. The readout measures sensitivity to a specified image intervention and reference target; it does not attribute a freely generated reasoning trace or isolate the vision encoder's causal contribution. Model-specific tokenization and preprocessing also preclude interpreting effect magnitude as an accuracy ranking.

\paragraph{Visual feature PCA.} To examine the spatial organization of visual representations, we extract spatial embeddings from the final block of the vision encoder, before the connector or merger. For each model, we independently fit PCA to the extracted embeddings using scikit-learn~\cite{pedregosa2011scikit}. We retain the first three whitened principal components, computed using randomized SVD with random seed zero, and fix their signs deterministically. We then map the projected coordinates $z_1$, $z_2$, and $z_3$ to the red, green, and blue channels, respectively, using $\sigma(2z_k)$, where $\sigma$ denotes the sigmoid function. Similar colors indicate similar projected features within a model's map. These colors do not represent pathology categories and are not semantically aligned across models. Because whitening can amplify low-variance components, spatial smoothness or fragmentation alone should not be interpreted as evidence of representation quality.

\FloatBarrier
\section{Additional Qualitative Insights}
\label{sec:appendix_qual}
\subsection{Qualitative Insights for Grounding and VQA tasks}
\begin{figure*}[t]
\centering
\includegraphics[width=0.9\textwidth]{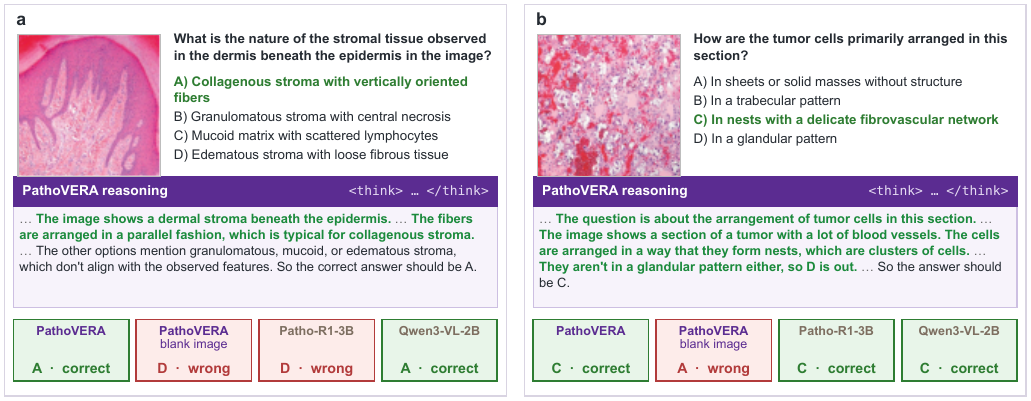}\\[4pt]
\includegraphics[width=0.9\textwidth]{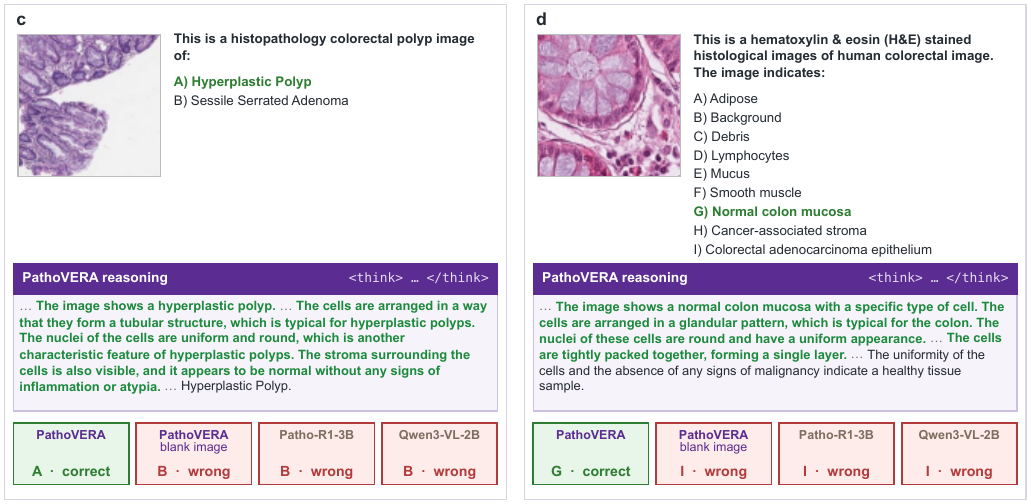}
\caption{\textbf{\method{} reasons about what the tissue shows, and its answer changes with a blank image.} (a,\,b)~Two PathMMU~\cite{pathmmu} Atlas questions and (c,\,d)~two PathCLS questions that \method{} answers correctly; its reasoning is shortened to the sentences that refer to what it sees (green), the other options and the conclusion. With a blank image it answers all four wrongly. The correct option is green. The reasoning is model output shown verbatim and has not been verified by a pathologist.}
\label{fig:qual_vqa_cases}
\end{figure*}

\begin{figure*}[!tbp]
\centering
\includegraphics[width=\textwidth]{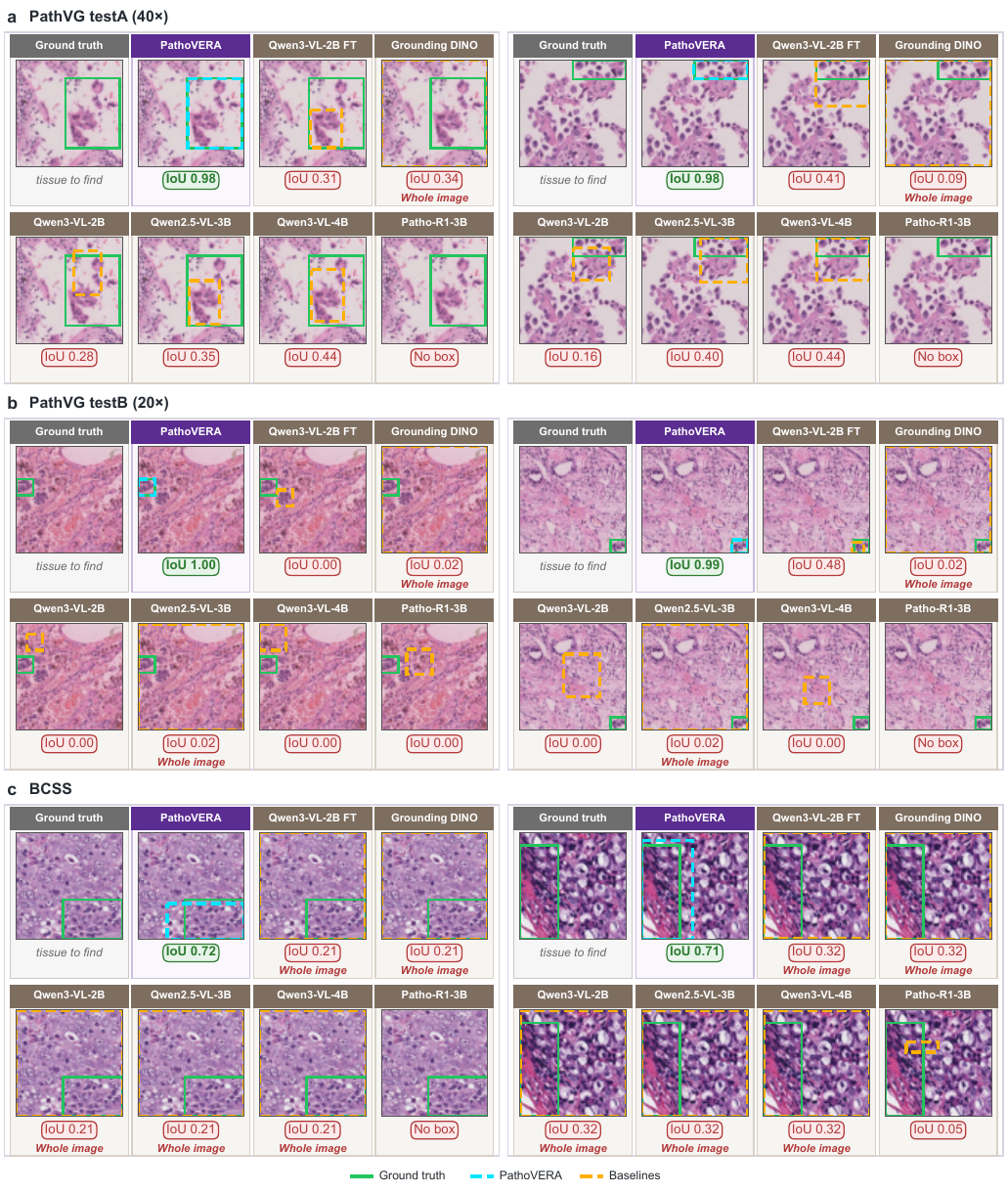}
\caption{\textbf{\method{} boxes the target where the baselines miss it, box the whole tile or return no box.} Two cases for each of (a)~PathVG~\cite{pathvg} testA at 40$\times$, (b)~testB at 20$\times$ and (c)~BCSS~\cite{bcss}. Ground truth green, \method{} (Table~2 model) cyan, the baselines of Table~2 amber; IoU in each card.}
\label{fig:qual_ground_cases}
\end{figure*}

We provide more VQA cases in Fig.~\ref{fig:qual_vqa_cases} and two cases from each grounding set in Fig.~\ref{fig:qual_ground_cases}, with \method{} and the baselines of Table~2 on the same expressions. In question answering, \method{} reasons about the tissue and changes its answer when the image is blank. In grounding, it boxes the structure, while the baselines miss it, box the whole tile, or return no box.
\newpage
\subsection{Qualitative Diagnostics: Interventions, Predictions, and Case Studies}
\begin{figure*}[!tbp]
\centering
\includegraphics[width=0.66\textwidth]{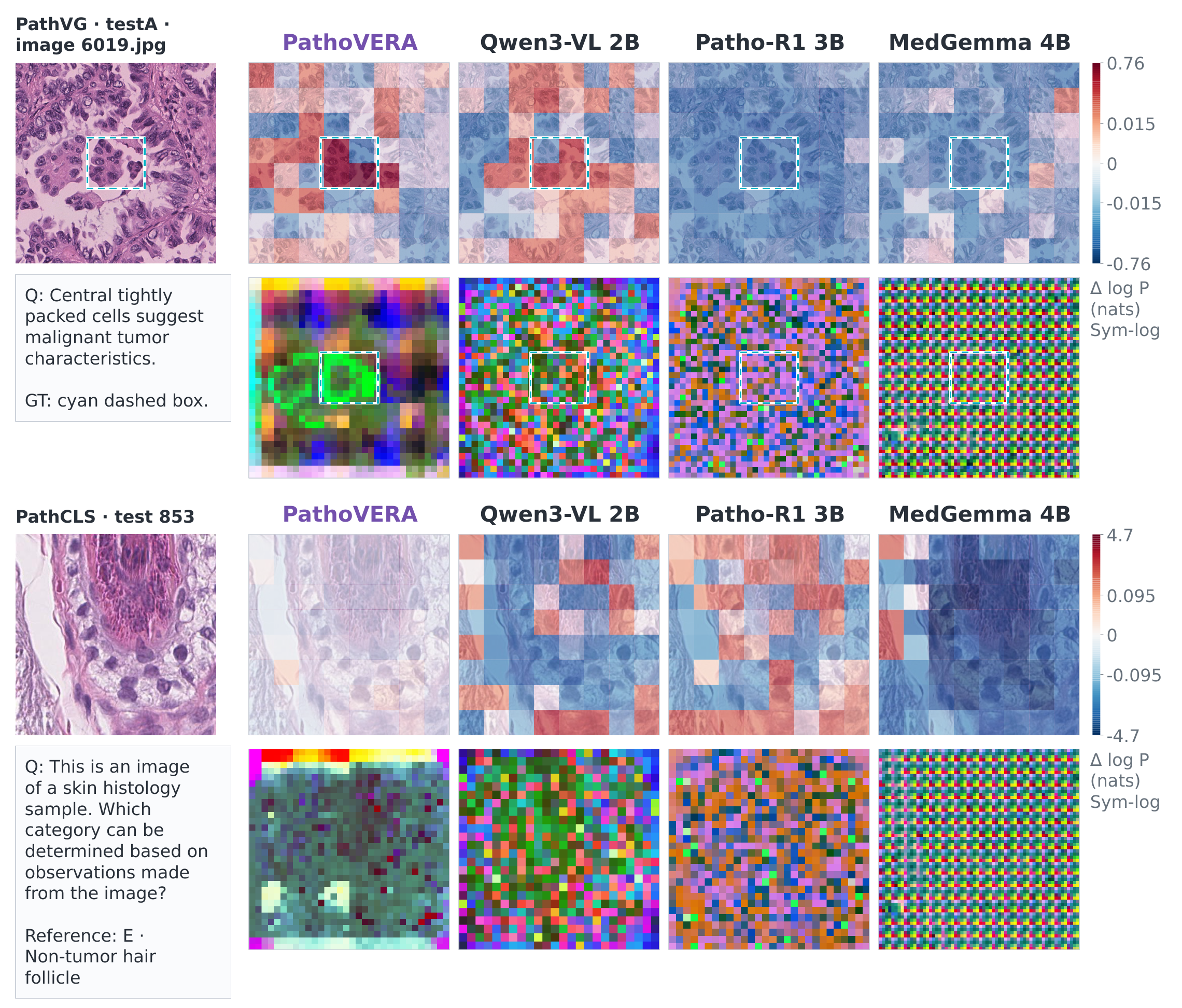}
\caption{\footnotesize \textbf{Regional intervention and feature PCA: tumor localization and hair-follicle recognition.} PathVG~\cite{pathvg} testA image \texttt{6019.jpg} paired with PathCLS~\cite{pathmmu} question 853. Upper maps: effect of blurring each cell on the reference target (red: decreased, blue: increased support); lower maps: visual-feature PCA; cyan dashed: PathVG ground-truth target (unlike Figs.~\ref{fig:qual_ground_cases} and~\ref{fig:ground_think}, where cyan marks the \method{} box). Scales are shared across models.}
\label{fig:suppv6_causal01}
\end{figure*}

\begin{figure*}[!tbp]
\centering
\includegraphics[width=0.66\textwidth]{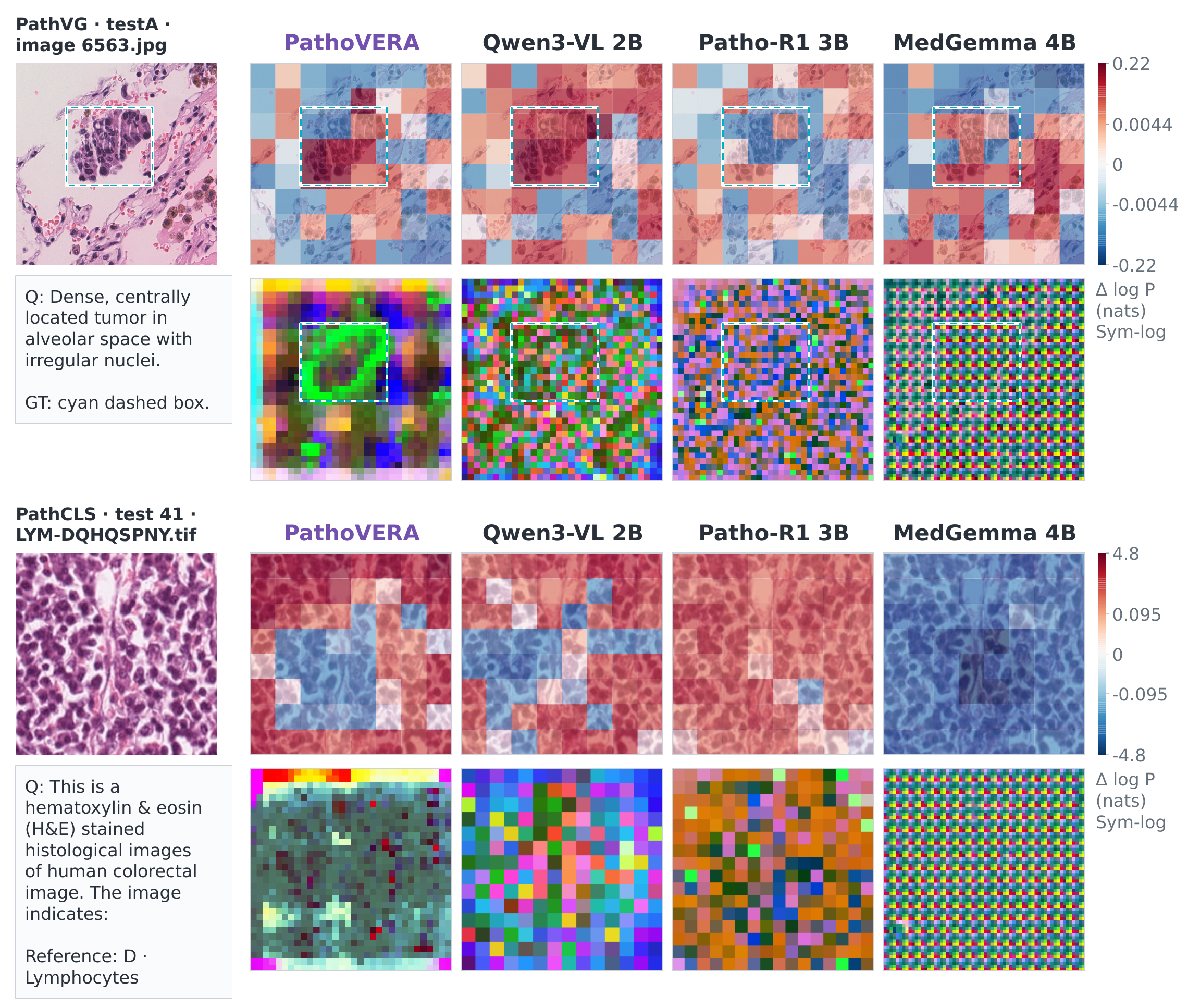}
\caption{\footnotesize \textbf{Regional intervention and feature PCA: alveolar tumor region and lymphocyte recognition.} PathVG~\cite{pathvg} testA image \texttt{6563.jpg} paired with PathCLS~\cite{pathmmu} question 41; maps as in Fig.~\ref{fig:suppv6_causal01}. Both positive and negative effects are retained.}
\label{fig:suppv6_causal02}
\end{figure*}

\begin{figure*}[!tbp]
\centering
\includegraphics[width=0.66\textwidth]{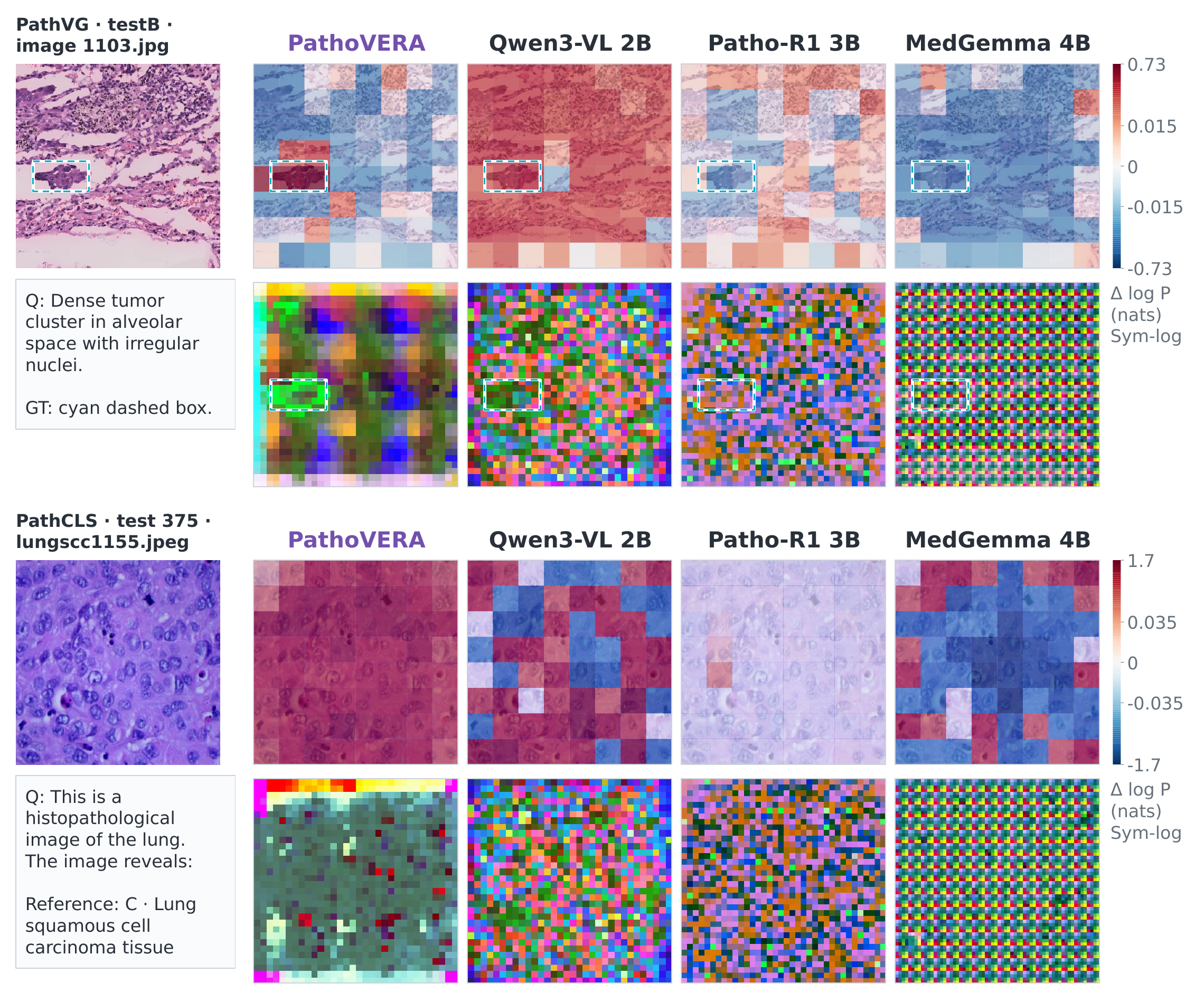}
\caption{\footnotesize \textbf{Regional intervention and feature PCA: tumor localization and lung-tissue recognition.} PathVG~\cite{pathvg} testB image \texttt{1103.jpg} paired with PathCLS~\cite{pathmmu} question 375 (lung squamous cell carcinoma); maps as in Fig.~\ref{fig:suppv6_causal01}. The score measures support for a fixed reference target, independent of the model's own prediction.}
\label{fig:suppv6_causal03}
\end{figure*}

\begin{figure*}[!tbp]
\centering
\begin{subfigure}[t]{\textwidth}\centering\textbf{(a)}\\[1pt]\includegraphics[width=0.66\textwidth]{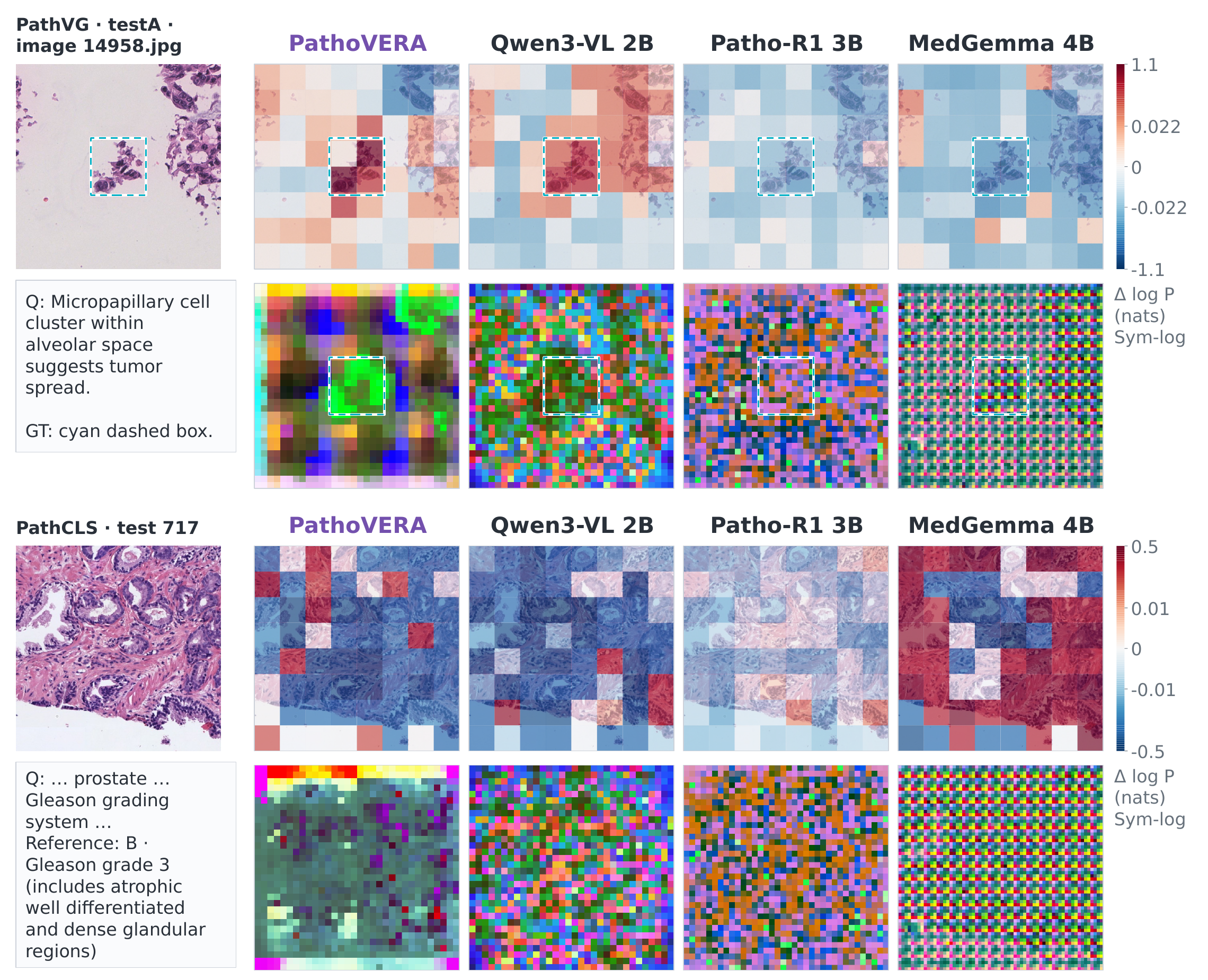}\end{subfigure}\\[4pt]
\begin{subfigure}[t]{\textwidth}\centering\textbf{(b)}\\[1pt]\includegraphics[width=0.66\textwidth]{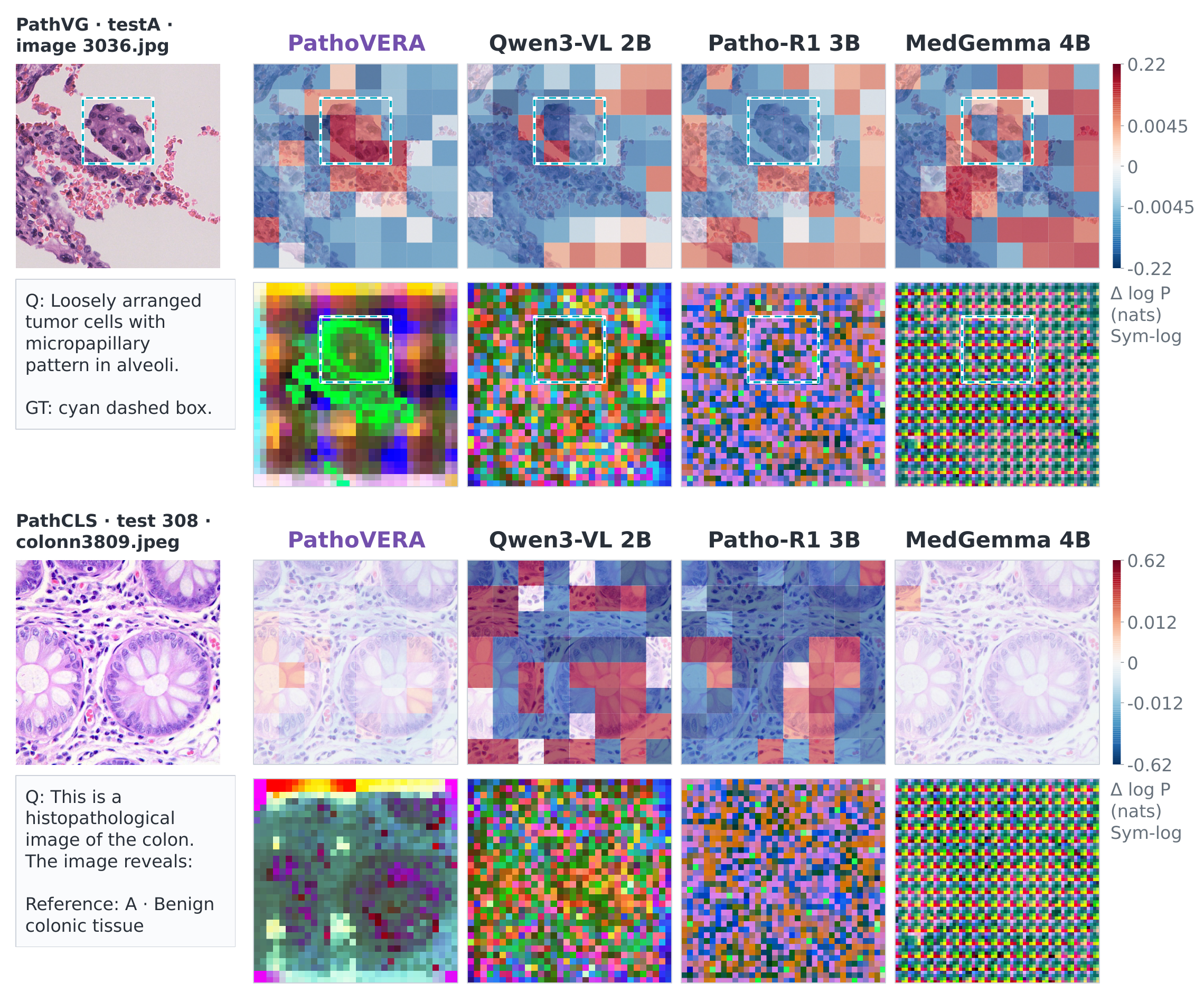}\end{subfigure}
\caption{\footnotesize \textbf{Regional intervention and feature PCA: micropapillary cluster and prostate-tissue recognition (a), additional tumor region and benign-colon recognition (b).} (a)~PathVG~\cite{pathvg} testA image \texttt{14958.jpg}, PathCLS~\cite{pathmmu} question 717 (Gleason grade 3). (b)~testA image \texttt{3036.jpg}, PathCLS question 308; each task uses its corresponding \method model. Maps as in Fig.~\ref{fig:suppv6_causal01}; PCA colors show feature variation, not diagnostic categories. Weak single-cell effects should be read together with whole-image perturbation controls.}
\label{fig:suppv6_causal04}
\label{fig:suppv6_causal05}
\end{figure*}

\noindent\textbf{Regional intervention and feature organization.}
In Figs.~\ref{fig:suppv6_causal01}--\ref{fig:suppv6_causal05}, we observe inconsistent correspondence between baseline readouts and the queried tissue. On PathVG~\cite{pathvg}, Patho-R1~\cite{pathor1} and MedGemma~\cite{medgemma} often exhibit negative effects within the GT box, with positive effects elsewhere. Qwen3-VL~\cite{qwen3vl} sometimes overlaps the target, but its responses can extend broadly across the image, as in Fig.~\ref{fig:suppv6_causal03}. Across PathVG and PathCLS~\cite{pathmmu}, baseline PCA maps appear fragmented or repetitive, with limited visible correspondence to tissue structures under this projection. In contrast, \method shows more localized positive effects around the selected PathVG targets and more contiguous PCA regions.

\begin{figure*}[!tbp]
\centering
\begin{subfigure}[t]{\textwidth}\centering\textbf{(a)}\\[1pt]\includegraphics[width=0.60\textwidth]{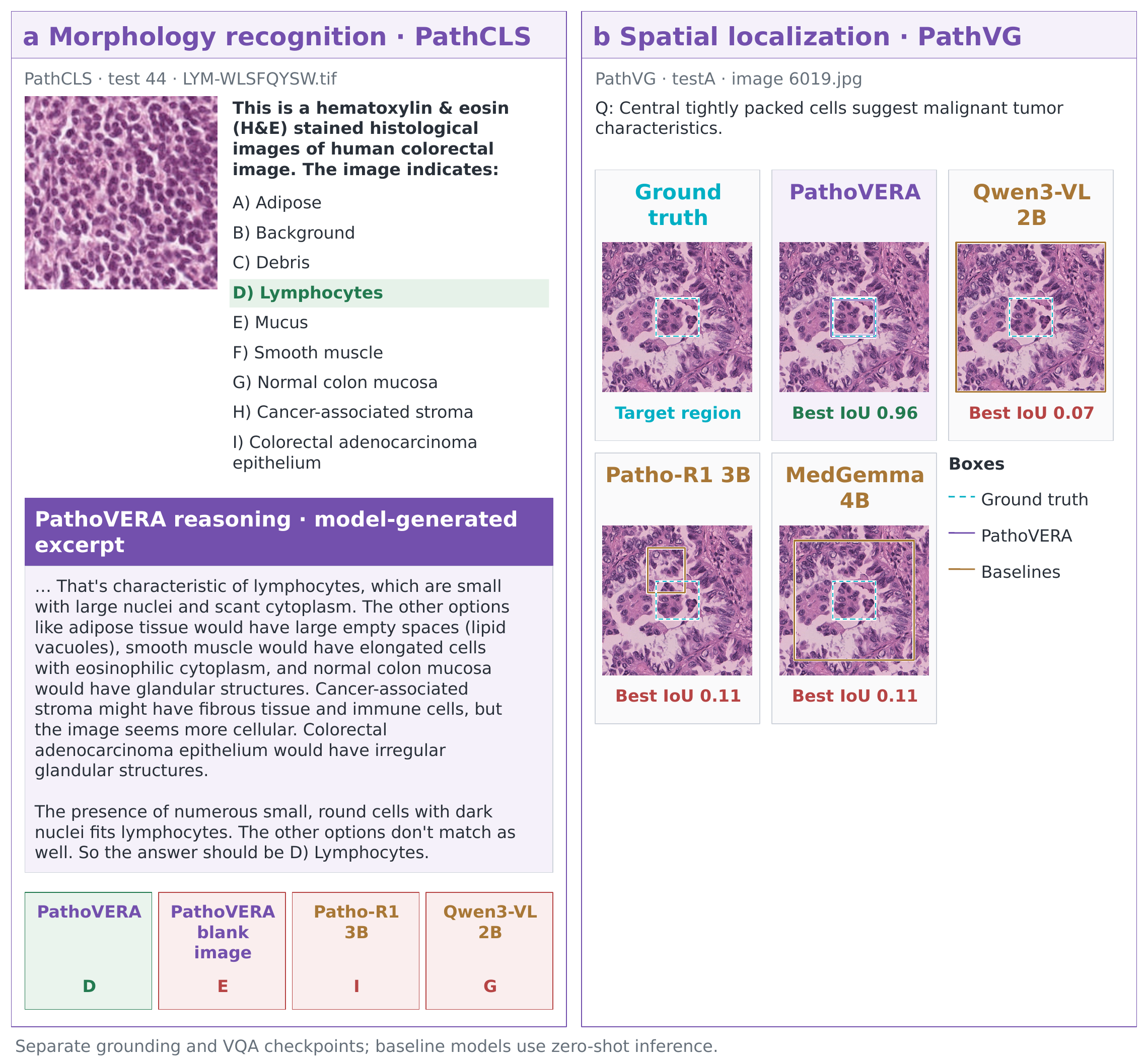}\end{subfigure}\\[4pt]
\begin{subfigure}[t]{\textwidth}\centering\textbf{(b)}\\[1pt]\includegraphics[width=0.72\textwidth]{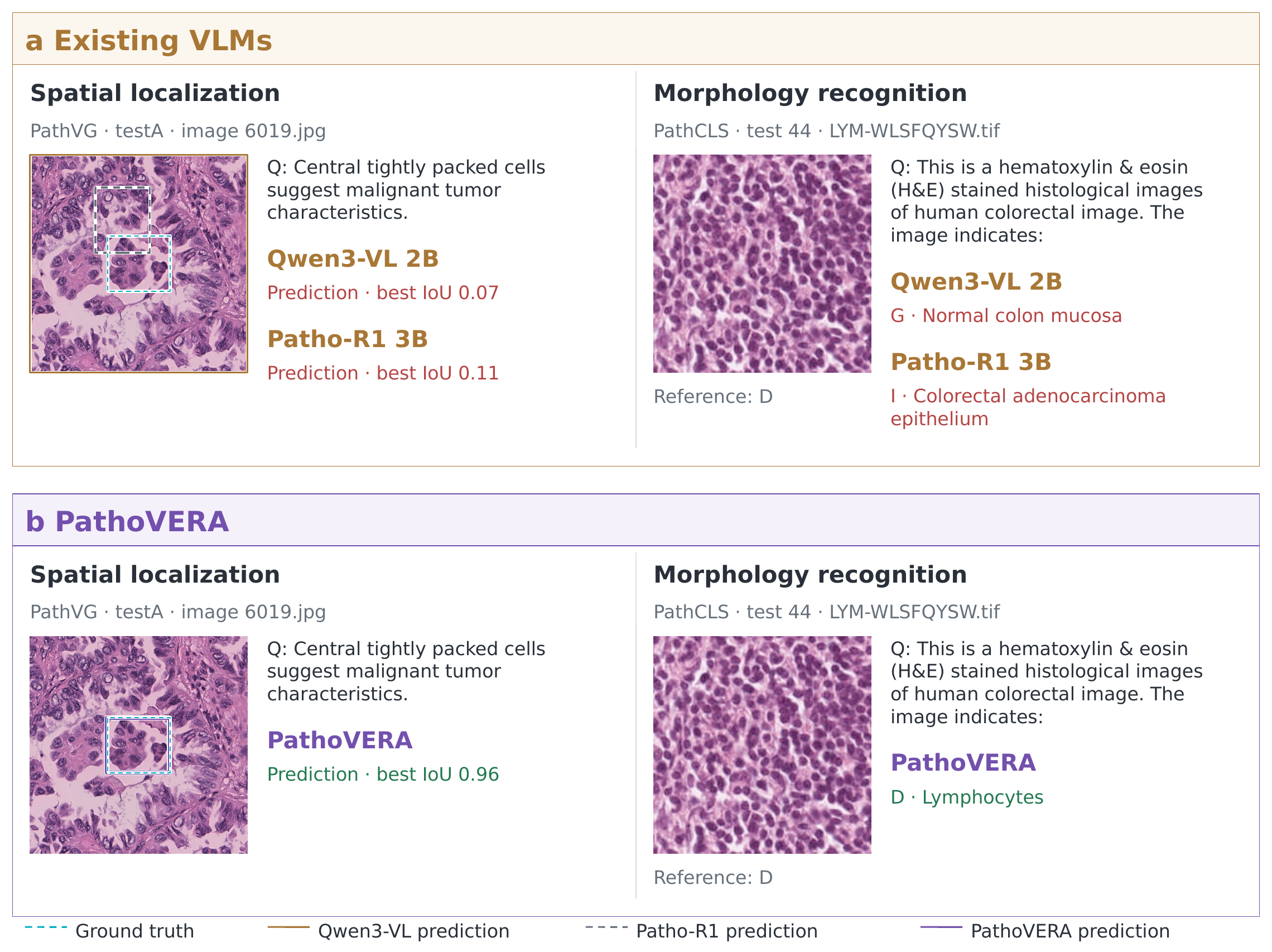}\end{subfigure}
\caption{\footnotesize \textbf{Question answering and grounding on one image pair (PathVG~\cite{pathvg} testA image \texttt{6019.jpg}, PathCLS~\cite{pathmmu} question 44).} (a)~Predictions: \method identifies lymphocytes, while its blank-image answer and the answers of the general and pathology VLMs are incorrect; boxes show GT, \method and the baselines with best IoU. (b)~The same pair as a case study: both comparators miss the target and choose an incorrect tissue, whereas \method localizes it and identifies lymphocytes.}
\label{fig:suppv6_prediction01}
\label{fig:suppv6_comparison01}
\end{figure*}

\begin{figure*}[!tbp]
\centering
\begin{subfigure}[t]{\textwidth}\centering\textbf{(a)}\\[1pt]\includegraphics[width=0.54\textwidth]{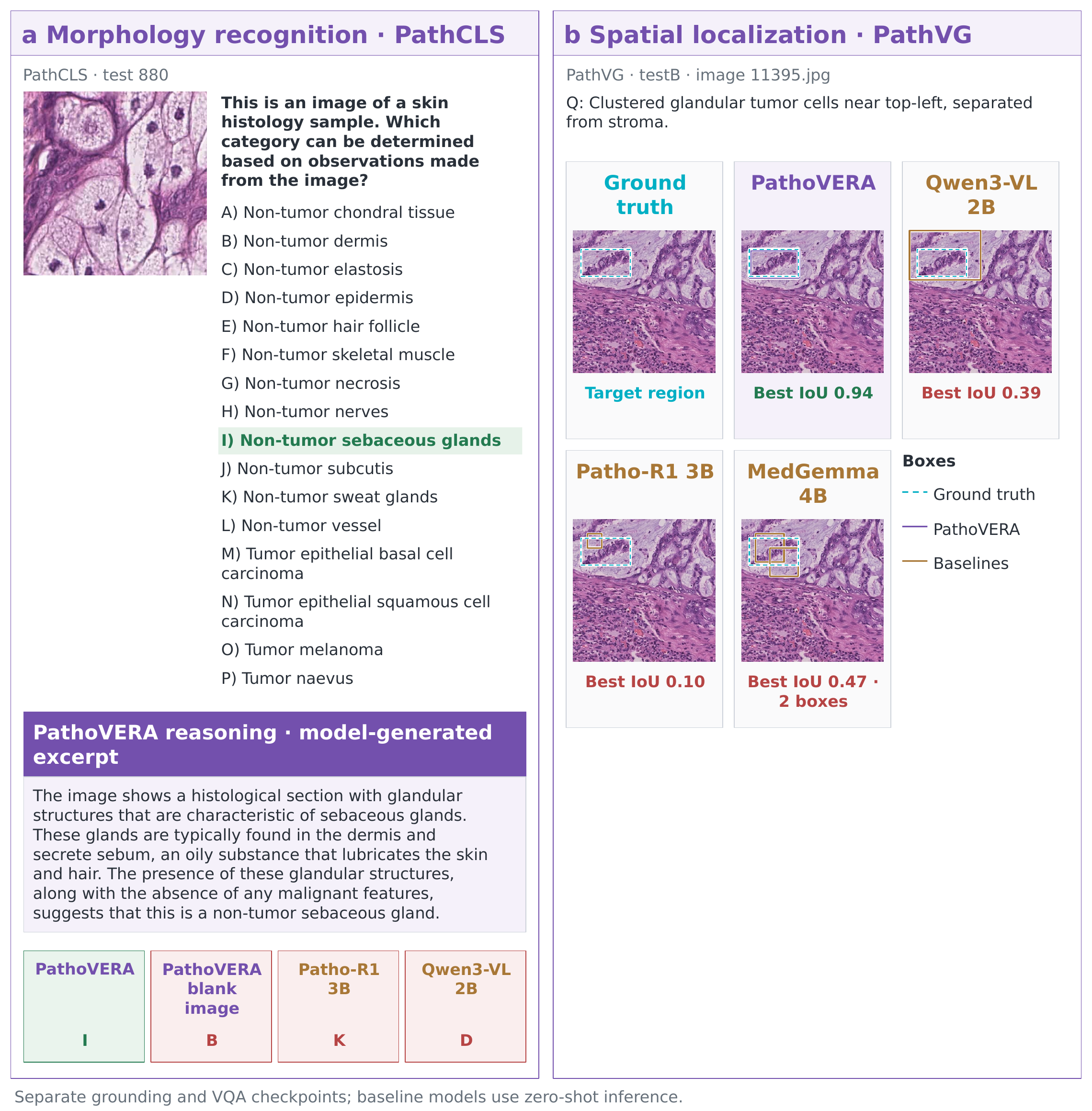}\end{subfigure}\\[4pt]
\begin{subfigure}[t]{\textwidth}\centering\textbf{(b)}\\[1pt]\includegraphics[width=0.70\textwidth]{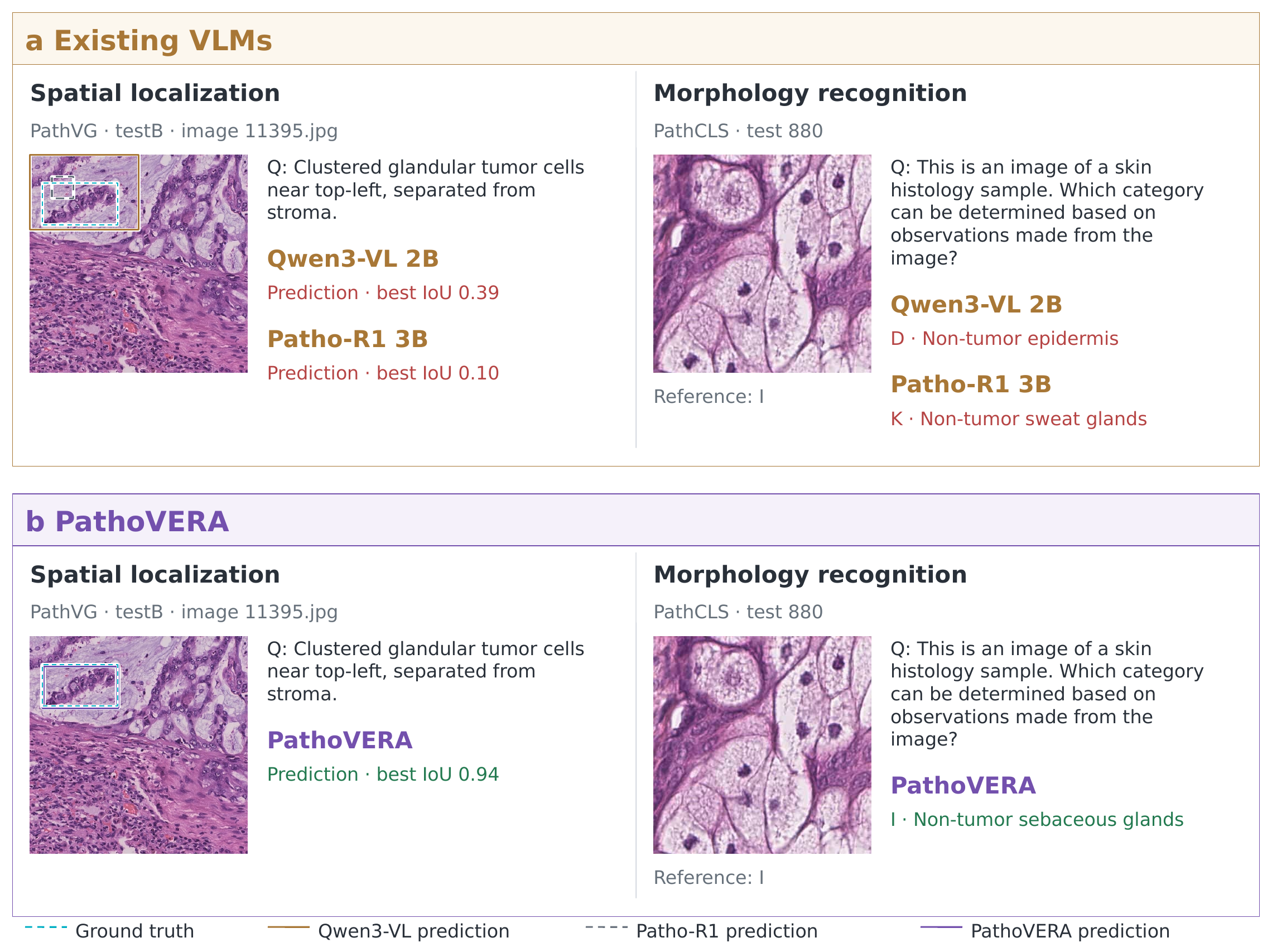}\end{subfigure}
\caption{\footnotesize \textbf{Question answering and grounding on one image pair (PathVG~\cite{pathvg} testB image \texttt{11395.jpg}, PathCLS~\cite{pathmmu} question 880).} (a)~Predictions: \method selects sebaceous glands and changes to an incorrect answer with a blank image, and it localizes the target while the baselines return less-overlapping boxes (best IoU; extra detections are not penalized). (b)~The same pair as a case study: the general and pathology VLMs receive the same images and instructions; the displayed boxes and answers are their actual predictions.}
\label{fig:suppv6_prediction02}
\label{fig:suppv6_comparison02}
\end{figure*}

\begin{figure*}[!tbp]
\centering
\begin{subfigure}[t]{\textwidth}\centering\textbf{(a)}\\[1pt]\includegraphics[width=0.58\textwidth]{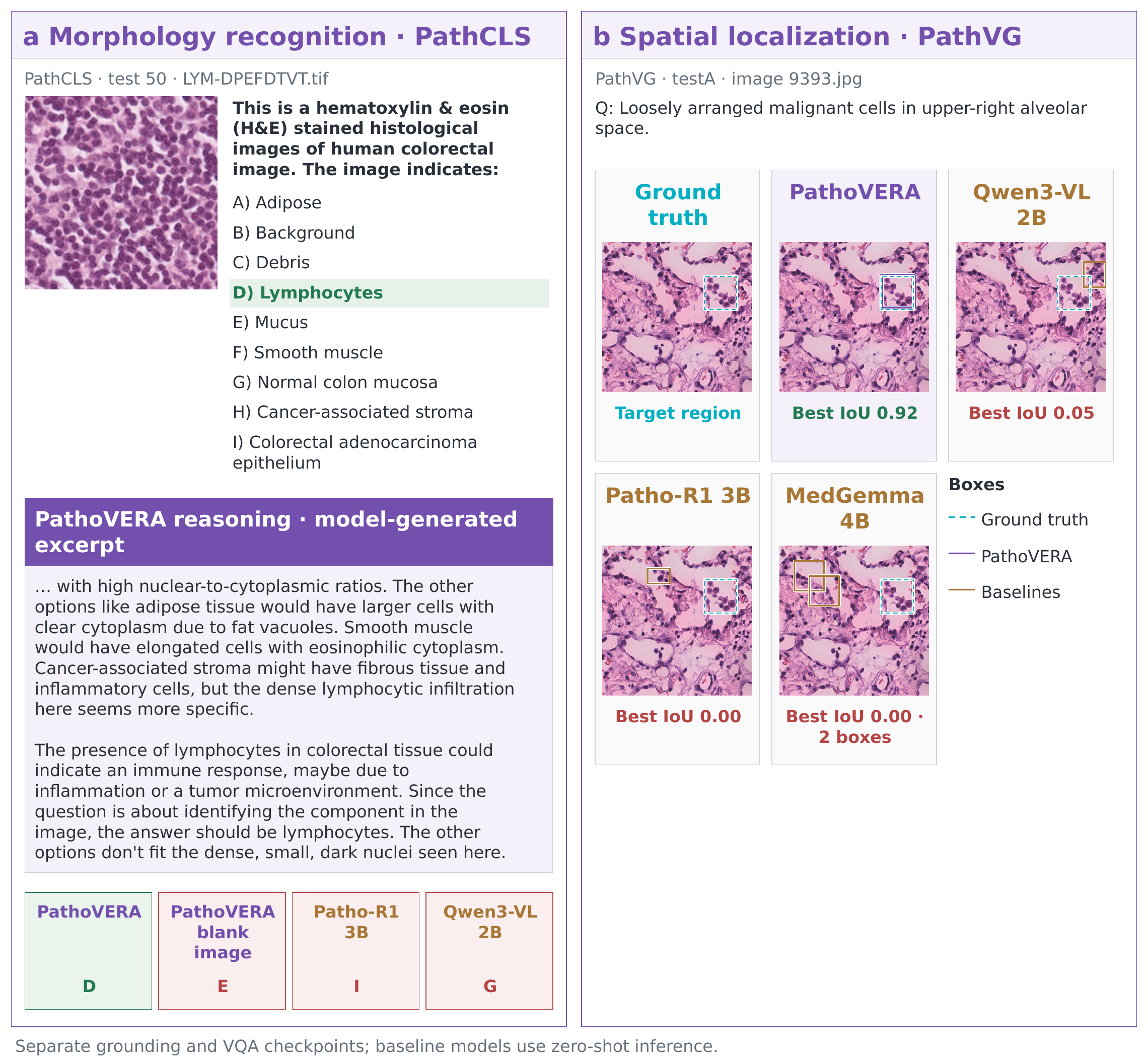}\end{subfigure}\\[4pt]
\begin{subfigure}[t]{\textwidth}\centering\textbf{(b)}\\[1pt]\includegraphics[width=0.72\textwidth]{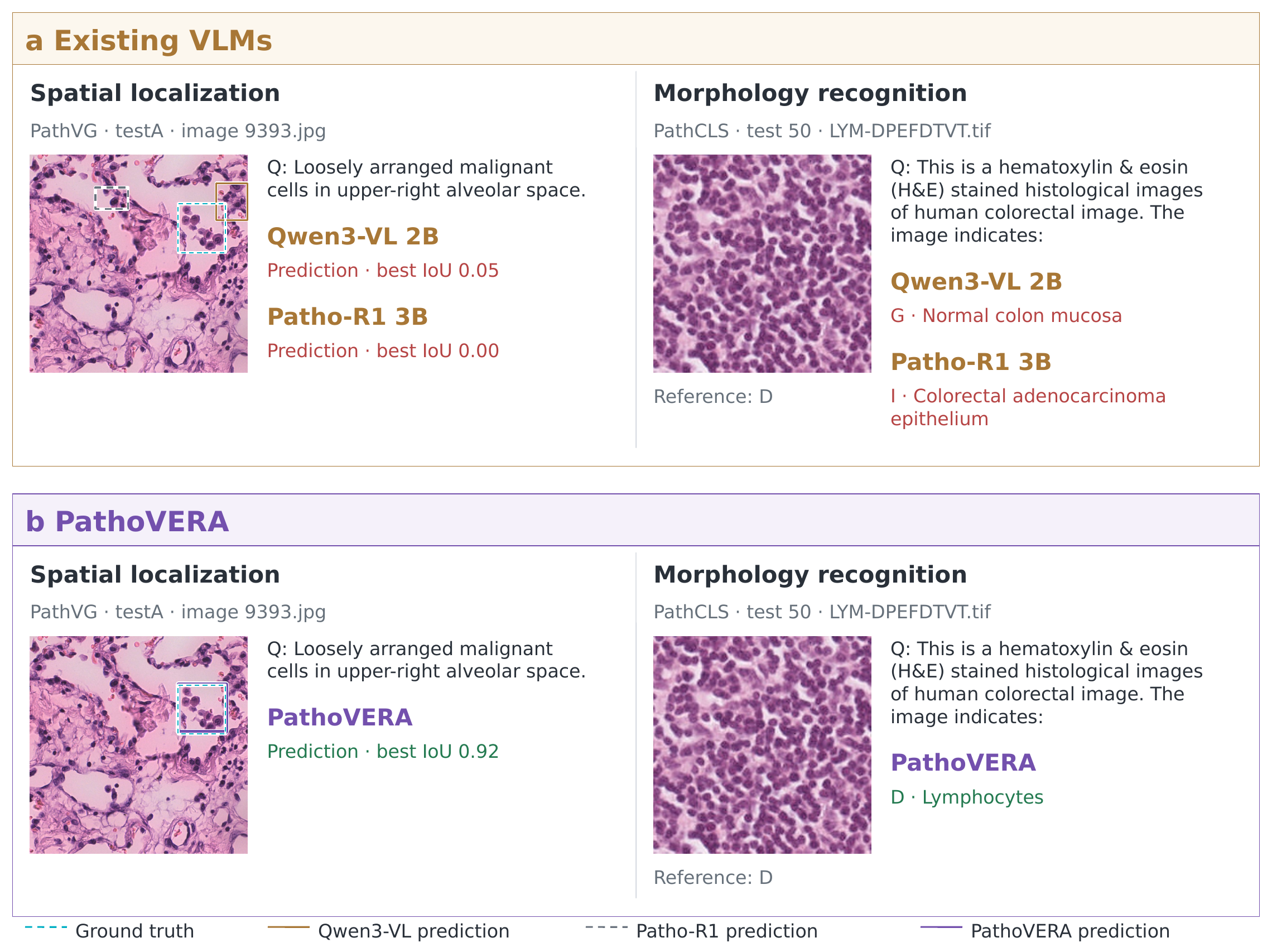}\end{subfigure}
\caption{\footnotesize \textbf{Question answering and grounding on one image pair (PathVG~\cite{pathvg} testA image \texttt{9393.jpg}, PathCLS~\cite{pathmmu} question 50).} (a)~Predictions: \method answers correctly, while its blank-image answer and the baseline answers are incorrect; GT is compared with the predictions of \method and the baselines using the protocol of Fig.~\ref{fig:suppv6_prediction01}. (b)~The same pair as a case study: the errors of the general and pathology VLMs and the corresponding \method predictions, the same outputs as in~(a).}
\label{fig:suppv6_prediction03}
\label{fig:suppv6_comparison03}
\end{figure*}

\noindent\textbf{Question answering and grounding predictions.}
Figs.~\ref{fig:suppv6_prediction01}--\ref{fig:suppv6_prediction03} show three paired PathCLS~\cite{pathmmu}/PathVG comparisons. Across these selected pairs, \method identifies lymphocytes or sebaceous glands correctly, while replacing the image with a blank input leads to an incorrect answer. Qwen3-VL~\cite{qwen3vl} and Patho-R1~\cite{pathor1} answer the real-image questions incorrectly. The grounding panels show \method localizations with IoUs of 0.96, 0.94, and 0.92, alongside every box returned by the public VLM baselines. Figs.~\ref{fig:suppv6_prediction02} and~\ref{fig:suppv6_prediction03} show both MedGemma~\cite{medgemma} boxes.

\noindent\textbf{Case studies against general and pathology VLMs.}
In Figs.~\ref{fig:suppv6_comparison01}--\ref{fig:suppv6_comparison03}, we compare \method with general-purpose Qwen3-VL~\cite{qwen3vl} and pathology-specific Patho-R1~\cite{pathor1} on the same three image pairs. The upper panels show the baselines' localization and recognition errors; the lower panels show \method correctly localizing the target and identifying the tissue category for the identical images and queries. These panels reorganize the predictions in Figs.~\ref{fig:suppv6_prediction01}--\ref{fig:suppv6_prediction03} to compare the two tasks directly.

\FloatBarrier

\FloatBarrier

\FloatBarrier

\subsection{PathoVERA with Thinking Text for Grounding}
\label{sec:app_think_ground}
\begin{figure*}[!htbp]
\centering
\includegraphics[width=0.9\textwidth]{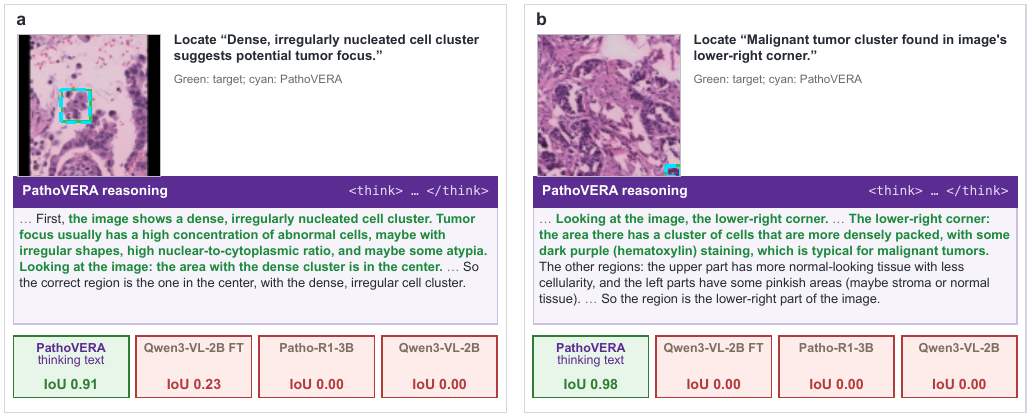}\\[4pt]
\includegraphics[width=0.446\textwidth]{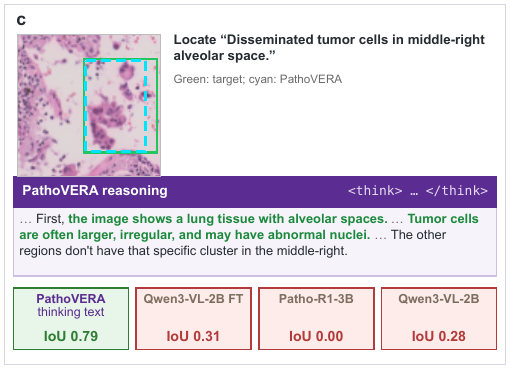}
\caption{\textbf{\method with thinking text writes out its reasoning and localizes the target.} Three PathVG~\cite{pathvg} test expressions, (a,\,c) from testA and (b) from testB: target (green), box of \method with thinking text (cyan), its \texttt{<think>} text shortened to the sentences that refer to what it sees (green), and its IoU next to general and pathology VLMs (Table~2).}
\label{fig:ground_think}
\end{figure*}

For the task of grounding, we also provide the results of the thinking-based model at inference qualitatively in Fig.~\ref{fig:ground_think}. On PathVG~\cite{pathvg} it reaches \res{ours/g2-d4/refpath/acc50} Acc@0.5 against \res{ours/g1-d4/refpath/acc50} for our default model (Table~2). The drop per target is largest on small targets (\res{ours/g2-d4/refpath/acc50S} against \res{ours/g1-d4/refpath/acc50S}), where an IoU of 0.5 needs sub-tile precision that words such as ``upper left'' cannot carry, so the reasoning does not improve the box. Small targets are only 183 of the 3,048 expressions, however, so they explain about a third of the gap; most of the rest comes from the far more numerous medium targets (\res{ours/g2-d4/refpath/acc50M} against \res{ours/g1-d4/refpath/acc50M}), while large targets are nearly unchanged (\res{ours/g2-d4/refpath/acc50L} against \res{ours/g1-d4/refpath/acc50L}). On BCSS~\cite{bcss} the two are comparable (Acc@0.5 of 15.0 with thinking text against 13.3 without).

\FloatBarrier
\end{document}